\documentclass{article}
\usepackage{iclr2027_conference,times}

\usepackage{amsmath,amsfonts,bm}

\def\eqref#1{equation~\ref{#1}}

\def\1{\bm{1}}

\DeclareMathAlphabet{\mathsfit}{\encodingdefault}{\sfdefault}{m}{sl}
\SetMathAlphabet{\mathsfit}{bold}{\encodingdefault}{\sfdefault}{bx}{n}

\usepackage{amsmath}
\usepackage{amssymb}
\usepackage{hyperref}
\usepackage{url}
\usepackage{graphicx}
\usepackage{subcaption}
\usepackage{color}

\usepackage{wrapfig}
\usepackage{booktabs}
\usepackage{algorithm}
\usepackage{algpseudocode}
\usepackage{multirow}
\usepackage{array}
\usepackage{tabularx}
\usepackage{flafter}
\usepackage{placeins}

\usepackage{bm}

\title{FLASHLight: Preserving Accepted Prefixes in Low-Bit Speculative Decoding}

\author{Taehyun An, Dongkun Shin\thanks{Corresponding author.} \\
Department of Electrical and Computer Engineering, Sungkyunkwan University \\
\texttt{taehyun.sys@gmail.com, dongkun@skku.edu}
}

\iclrfinalcopy
\begin{document}

\maketitle

\begin{abstract}
\vspace{-5pt}
Target quantization accelerates speculative verification, making draft execution
cost increasingly important. W4A4 drafting reduces this cost, but lower verifier
agreement can offset the gain. On DFlash and DSpark, the conditional-acceptance
gap to a 16-bit draft widens toward later positions even under basis-consistent
rotation-based PTQ (Aligned PTQ). We call this phenomenon
quantization-induced suffix decay. We propose \textbf{FLASHLight}, which
reframes W4A4 draft quantization as selecting a low-bit representation for the
deployed verifier rather than relying solely on reconstruction of the
high-precision draft. With target and draft weights frozen, FLASHLight calibrates
the quantization-sensitive interface, then selects an independent draft basis
using verifier guidance and a prefix-coupled overlap objective for accepted-prefix
preservation.
Across six datasets on DFlash and DSpark, FLASHLight reaches
99.0--100.2\% of the greedy-decoding acceptance length (AL) of the
16-bit draft paired with the same W4A4 target, improving average AL
over Aligned PTQ by 16.1--23.8\%.
Under greedy decoding, measurements on a single RTX 4090 show
36.2--36.7\% higher mean end-to-end throughput at batch size 1 than
that reference.
Under $T=1$ stochastic sampling, FLASHLight improves average AL
over Aligned PTQ by 7.7--14.6\% and achieves 2.9--28.4\% higher
end-to-end throughput than W4A16 drafts across batch sizes 1--16. 
Code is available at \href{https://github.com/sungsomi/FLASHLight}
{\texttt{github.com/FLASHLight}}
\end{abstract}

\section{Introduction}
\begin{figure}[t]
\centering
\newcommand{\panelheight}{3.05cm}
\newcommand{\captionheight}{0.52cm}
\begin{subfigure}[t]{0.31\linewidth}
\centering
\vspace{0pt}
\begin{minipage}[t][\panelheight][c]{\linewidth}
\centering
\includegraphics[
    width=\linewidth,
    height=2.90cm,
    keepaspectratio,
    trim=0 0 0 0,
    clip
]{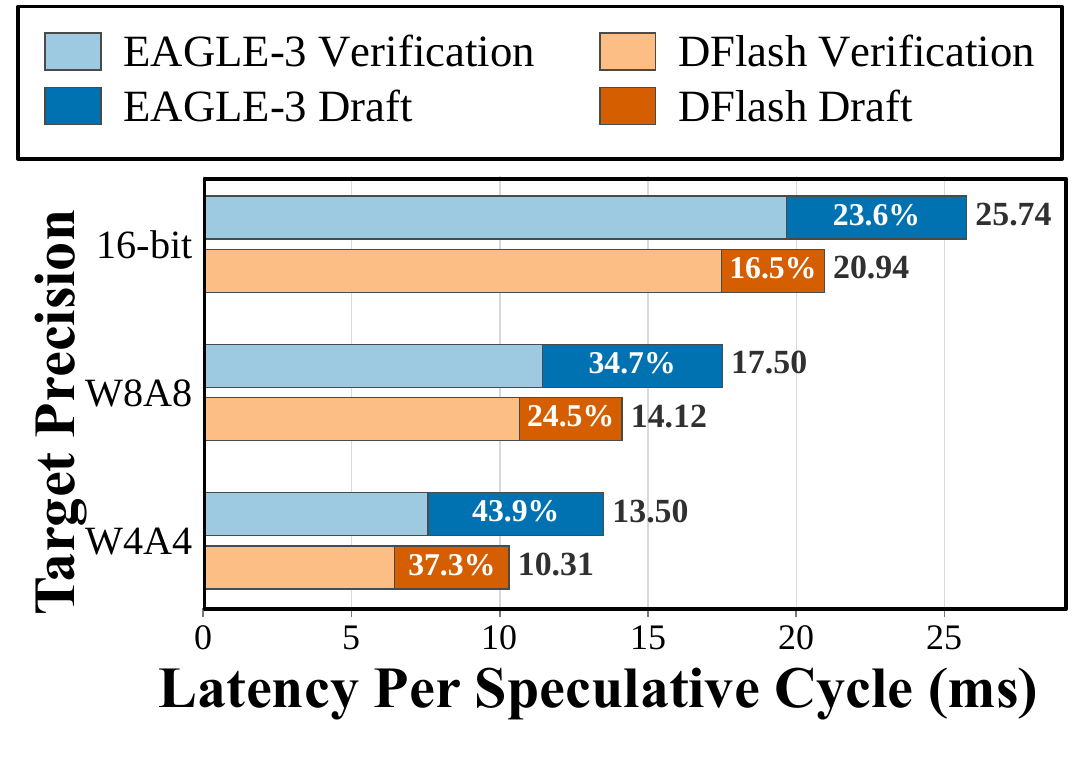}
\end{minipage}
\begin{minipage}[t][\captionheight][t]{\linewidth}
\vspace{0pt}
\centering
\caption{Core latency and draft share.}
\label{fig:draft_latency_breakdown}
\end{minipage}
\end{subfigure}
\hfill
\begin{subfigure}[t]{0.27\linewidth}
\centering
\vspace{0pt}
\begin{minipage}[t][\panelheight][c]{\linewidth}
\centering
\includegraphics[
    width=\linewidth,
    height=2.90cm,
    keepaspectratio,
    trim=0 0 0 0,
    clip
]{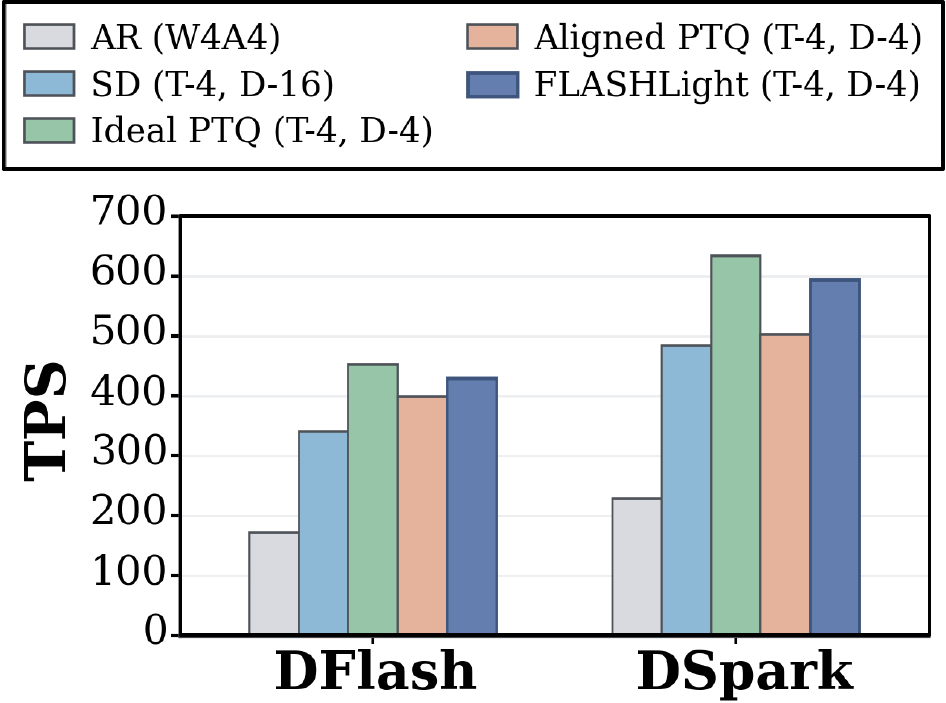}
\end{minipage}
\begin{minipage}[t][\captionheight][t]{\linewidth}
\vspace{0pt}
\centering
\caption{Throughput potential.}
\label{fig:ideal_ptq_throughput}
\end{minipage}
\end{subfigure}
\hfill
\begin{subfigure}[t]{0.38\linewidth}
\centering
\vspace{0pt}
\begin{minipage}[t][\panelheight][c]{\linewidth}
\centering
\scriptsize
\setlength{\tabcolsep}{1.5pt}
\renewcommand{\arraystretch}{1.08}
\begin{tabular*}{\linewidth}
{@{\extracolsep{\fill}}lrrrr@{}}
\toprule
&
\multicolumn{2}{c}{\shortstack{Top-1\\agreement $\uparrow$}}
&
\multicolumn{2}{c}{\shortstack{Sign\\flip $\downarrow$}}
\\
\cmidrule(lr){2-3}
\cmidrule(lr){4-5}
Draft
& $d{=}1$
& $d{=}9$
& $d{=}1$
& $d{=}9$
\\
\midrule
16-bit
& .837 & .254 & --   & --   \\
Aligned PTQ
& .815 & .170 & .048 & .467 \\
Range-only
& .825 & .222 & .035 & .291 \\
FLASHLight
& .831 & .235 & .031 & .254 \\
\bottomrule
\end{tabular*}
\end{minipage}
\begin{minipage}[t][\captionheight][t]{\linewidth}
\vspace{0pt}
\centering
\caption{Same-prefix probe.}
\label{fig:sameprefix_summary}
\end{minipage}
\end{subfigure}
\caption{
\textbf{Draft cost, throughput potential, and controlled acceptance loss.}
(a) Core latency and 16-bit draft share across target precisions.
(b) Batch-1 throughput; Ideal PTQ is an estimate that combines W4A4 draft
execution cost with the 16-bit draft's AL.
T/D denote target/draft precision (4 means W4A4); AR/SD denote
autoregressive/speculative decoding, and TPS denotes output tokens/s.
Panel (b) uses a different workload from
Table~\ref{tab:tps_main_summary}
(Appendix~\ref{app:throughput_summary}).
(c) DFlash predictions on identical W4A4 target features and prefixes
(24{,}799 anchors), without rollout survivor selection.
Agreement is with the target's greedy token; sign flip is
$\Pr(m_X<0\mid m_{\text{16-bit draft}}>0)$,
with $m_X$ its draft-logit margin over the strongest competitor.
Values are dataset-macro means; FLASHLight also averages three training seeds.
The same-prefix protocol is detailed in
Appendix~\ref{app:sameprefix_protocol}.
}
\vspace{-7pt}
\label{fig:draft_cost_and_throughput}
\end{figure}

\vspace{-5pt}
Post-training quantization (PTQ) and speculative decoding reduce complementary
costs in autoregressive (AR) decoding of large language models (LLMs).
PTQ lowers the \emph{cost per target call} through low-bit
execution~\citep{frantar2023gptq}, while speculative decoding reduces the
\emph{number of target calls} per output token by verifying multiple
candidates proposed by a lightweight draft in a single
pass~\citep{leviathan2023fast,chen2023accelerating}.
When these techniques are combined but only the target uses low-bit
precision, the draft accounts for a larger share of execution cost.
With a W4A4 target, the 16-bit drafts of
EAGLE-3~\citep{li2025eagle3} and DFlash~\citep{chen2026dflash} account for
43.9\% and 37.3\% of the draft--verification core latency, respectively
(Figure~\ref{fig:draft_latency_breakdown}).

However, the time per output token is approximately the cycle time divided
by the effective acceptance length (AL).
AL is the average number of output tokens committed per speculative cycle.
Draft quantization yields acceleration only when the relative reduction in
cycle time exceeds the relative reduction in AL
(Section~\ref{sec:acceptance_cost}).
A quantized draft should therefore be evaluated by verifier-facing decoding
efficiency, which depends critically on the prefixes accepted by the deployed
verifier---the target that decides candidate acceptance---rather than by tensor
reconstruction error alone.

Feature-sharing drafts such as DFlash and DSpark reuse hidden states
from multiple target layers. A projection maps these features into
the draft input, forming the target--draft interface.
Prior work combines quantization with speculative decoding in several ways,
but separate feature-sharing drafts are often kept at higher precision or
quantized only in weights (Section~\ref{sec:related_work}).
Here we focus on W4A4 draft execution, where activation quantization makes
preserving verifier-accepted prefixes substantially harder.

\begin{wrapfigure}{r}{0.3\textwidth}
\centering
\vspace{-10pt}

\begin{subfigure}{\linewidth}
    \centering
    \includegraphics[width=\linewidth]
    {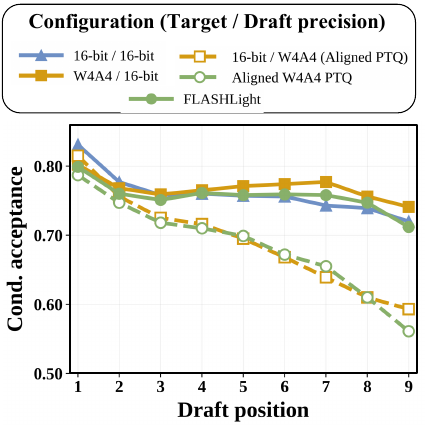}
    \caption{DFlash}
    \label{fig:dflash_conditional_acceptance}
\end{subfigure}

\vspace{2pt}

\begin{subfigure}{\linewidth}
    \centering
    \includegraphics[width=\linewidth]
    {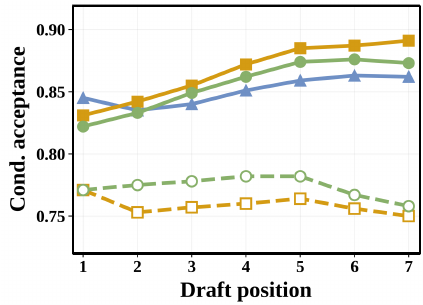}
    \caption{DSpark}
    \label{fig:dspark_conditional_acceptance}
\end{subfigure}
\caption{Conditional acceptance across draft positions under greedy decoding
for (a) DFlash (Llama-3.1-8B-Instruct, $K=9$) and
(b) DSpark (Qwen3-4B, $K=7$).}
\label{fig:conditional_acceptance}

\vspace{-17pt}
\end{wrapfigure}

Our measurements show that this acceptance loss is position dependent.
For DFlash~\citep{chen2026dflash} and DSpark~\citep{cheng2026dspark},
our measured conditional-acceptance gap to a 16-bit draft under the same W4A4
target grows from 1.5 to 18.0 and from 6.1 to 13.3 percentage points,
respectively, even under basis-consistent rotation-based quantization (Aligned PTQ)
(Figure~\ref{fig:conditional_acceptance}).
Aligned PTQ accounts for the target's feature rotation in the draft projection.
We call this widening quantization penalty---rather than a generic decline in later-position acceptance---\emph{quantization-induced suffix decay}.
A DFlash same-prefix probe evaluates all configurations on identical target
features and input text prefixes; the late-position loss remains under
this control. Because long accepted prefixes
require consecutive acceptance, this degradation limits their survival
(Section~\ref{sec:position_motivation}).
We therefore formulate low-bit draft quantization as accepted-prefix
preservation under a fixed deployed verifier.
Our goal is not to rely on reconstruction alone, but to optimize the low-bit
draft representation for that verifier while retaining the shared W4A4
target--draft interface.

Two choices affect acceptance in these feature-sharing drafts.
First, features from different target layers share a four-bit activation
range: a large-range source can leave smaller-range sources poorly resolved.
Second, the draft's channel rotation changes its quantization error and
therefore its agreement with the verifier. We optimize the interface
range and the draft rotation separately while preserving the underlying
full-precision computation (Section~\ref{sec:interface_failure}).

We address these constraints with \textbf{FLASHLight}, a range-first,
verifier-guided W4A4 quantization method for pretrained feature-sharing
drafts.
FLASHLight first calibrates source scaling and activation clipping using a
tensor-level reconstruction objective.
Source scaling rescales the target-layer features before they share
the four-bit activation range; we call this calibration-only configuration
\emph{Range-only}.
With these calibrated scales and clipping settings fixed, it
then optimizes an independent draft rotation using W4A4 forward passes.
We use the quantization-induced suffix decay (QSD) loss, which combines
position-wise draft--verifier distribution overlaps through prefix
products, as a soft surrogate for accepted-prefix preservation.
The deployed verifier's distributions provide the learning signal.
The original target and draft weights remain frozen, and the optimized
transformations are fused into existing weights and quantization kernels
for deployment without a separate basis-conversion operator.

Across six datasets, FLASHLight reaches 99.0--100.2\% of the
greedy-decoding AL of the 16-bit draft paired with the same W4A4 target
on DFlash and DSpark, improving average AL over Aligned PTQ by
16.1--23.8\% (Table~\ref{tab:acceptance_six}).
With the optimized native INT4 backend, mean end-to-end throughput
at batch size 1 is 36.2--36.7\% higher than that reference on a single
RTX 4090 (Figure~\ref{fig:throughput_ref16}).
To further test accepted-prefix preservation, we also evaluate standard
stochastic verification, where single-token acceptance depends directly
on distribution overlap. Position-wise total variation (TV) therefore
provides an acceptance-aligned baseline for testing QSD's prefix coupling
\citep{leviathan2023fast,flashlight_zhou2024distillspec}.
Matched comparisons and W4A16 deployment baselines are reported in
Section~\ref{sec:understanding} and Appendix~\ref{app:qsd_tv_comparison}.

Our contributions are as follows.
\begin{itemize}
    \setlength{\topsep}{0pt}
    \setlength{\itemsep}{1pt}
    \setlength{\parsep}{0pt}
    \setlength{\parskip}{0pt}
\item \textbf{Quantization-induced suffix decay.}
We identify a widening conditional-acceptance gap in feature-sharing W4A4
drafts and use same-prefix and interface analyses to diagnose the loss.
\item \textbf{Verifier-aware low-bit representation optimization.}
After range-first interface calibration, we select among full-precision-equivalent
draft bases using verifier guidance to better preserve verifier-accepted
predictions, with pretrained weights frozen and transformations fused for
deployment. QSD guides this selection with a prefix-coupled overlap surrogate.
\item \textbf{Acceptance recovery and acceleration.}
We evaluate DFlash and DSpark across six datasets and multiple batch
sizes, with controlled comparisons examining the roles of range calibration
and verifier supervision. Additional matched comparisons test prefix
coupling under greedy and stochastic decoding.
\end{itemize}

\vspace{-5pt}
\section{Background and Motivation}
\label{sec:background}
\vspace{-5pt}
\subsection{Draft Quantization Must Preserve Acceptance}
\label{sec:draft_latency}
\label{sec:acceptance_cost}
\label{sec:hardware_motivation}

Speculative decoding alternates between draft proposal and target verification.
We refer to the target in its role of deciding candidate acceptance as the
verifier.
We use effective acceptance length (AL) to denote the average number of output
tokens committed per speculative cycle, including accepted draft tokens and any
correction or bonus token actually emitted.
Including drafting, verification, and other overheads, the time per output
token is approximated by
\begin{equation}
T_{\mathrm{token}}\approx
\frac{T_{\mathrm{cycle}}}{\mathrm{AL}}
=\frac{T_{\mathrm{draft}}+T_{\mathrm{verification}}+T_{\mathrm{other}}}{\mathrm{AL}}.
\label{eq:motivation_token_latency}
\end{equation}
Draft quantization therefore yields acceleration only when the relative
reduction in cycle time exceeds the relative reduction in AL
(Appendix~\ref{app:amdahl_analysis}).

\begin{wrapfigure}{r}{0.42\textwidth}
\centering
\vspace{-10pt}
\includegraphics[width=\linewidth]{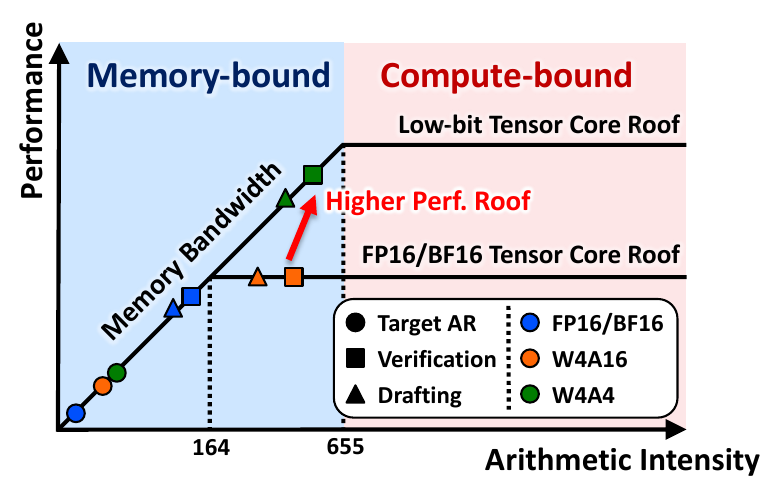}
\caption{Theoretical roofline for DFlash (Llama-3.1-8B-Instruct)
on an RTX 4090 (batch size 16, prompt length 512, verification budget 10;
Appendix~\ref{app:roofline_interpretation}).}
\label{fig:hardware_roofline}
\vspace{-20pt}
\end{wrapfigure}

With a W4A4 target, the 16-bit draft accounts for 43.9\% and 37.3\% of the
draft--verification core latency in EAGLE-3 and DFlash, respectively
(Figure~\ref{fig:draft_latency_breakdown}).
We use \emph{Aligned PTQ} to denote a rotation-based W4A4 draft
configuration that consistently accounts for the target-feature basis
transformations in its computation
(Section~\ref{sec:basis_prerequisite}).
Aligned PTQ reduces draft execution cost but falls short of Ideal PTQ,
which combines that same execution cost with the 16-bit draft's AL
(Figure~\ref{fig:ideal_ptq_throughput}).
Under this fixed-cost comparison, the throughput gap reflects the AL lost
to draft quantization.

Weight-only quantization primarily reduces weight traffic, whereas W4A4
can also exploit the compute throughput of low-bit GEMMs.
Reusing weights across multiple candidates increases arithmetic intensity
in drafting and verification, potentially making 16-bit compute throughput
a limiting factor (Figure~\ref{fig:hardware_roofline}).
This hardware opportunity comes with a larger acceptance loss: in a
separate DFlash precision-decomposition run, the AL reductions relative to
that run's 16-bit draft are 1.4\% for W4A16 and 15.1\% for W4A4
(Appendix~\ref{app:precision_decomposition}).
Further acceleration therefore requires preserving accepted prefixes while
retaining low draft execution cost.

\subsection{Aligned PTQ Still Exhibits Quantization-Induced Suffix Decay}
\label{sec:position_motivation}
\label{sec:sameprefix_probe}
\vspace{-5pt}

Conditional acceptance $A_k$ is the acceptance rate at position $k$ among
cycles that accept the preceding $k-1$ draft tokens and verify position $k$.
With the W4A4 target fixed, we define
\begin{equation}
\Delta A_k=A_k^{\mathrm{16\text{-}bit\ draft}}-A_k^{\mathrm{W4A4\ draft}}.
\label{eq:suffix_decay_gap}
\end{equation}
Quantization-induced suffix decay refers to the growth of the
quantization-induced gap $\Delta A_k$ toward later positions; it does not
require the raw conditional acceptance
$A_k^{\mathrm{W4A4\ draft}}$ itself to decrease monotonically.
The widening gap in Figure~\ref{fig:conditional_acceptance} persists under
Aligned PTQ. Because $A_k$ also depends on the prefixes reaching each
position, we use additional controls to interpret this trend.

Target-only quantization does not show the same additional suffix-biased
loss, whereas pairing the Aligned PTQ draft with a 16-bit target still
yields a widening gap (Appendix~\ref{app:conditional_acceptance}).

\noindent\textbf{Controlling prefix selection.}
We give all DFlash configurations identical W4A4 target features and
prefixes from the target's fixed greedy continuations (up to 512 tokens).
All nine draft slots are evaluated without conditioning on earlier proposals
or acceptance. Figure~\ref{fig:sameprefix_summary} reports top-1 agreement
and sign flips at the first and final draft positions.
Prompt selection, anchor construction, and sign-flip definitions are
given in Appendix~\ref{app:sameprefix_protocol}.
Thus, greater late-position degradation persists without rollout survivor
selection in this controlled DFlash probe.
A controlled precision-site intervention further shows that Range-only nearly
matches the counterfactual with a 16-bit interface in final-position sign flips
(Appendix~\ref{app:qsd_precision_site}).

\begin{wrapfigure}{r}{0.3\textwidth}
\centering
\vspace{-10pt}

\begin{subfigure}{\linewidth}
    \centering
    \includegraphics[width=\linewidth]
    {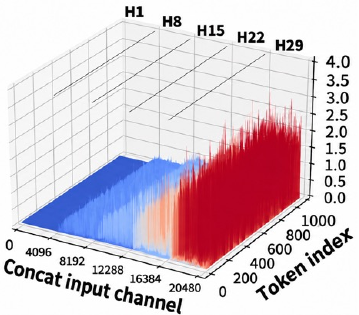}
    \caption{Llama-3.1-8B-Instruct}
    \label{fig:concat_hidden_features}
\end{subfigure}

\vspace{4pt}

\begin{subfigure}{\linewidth}
    \centering
    \includegraphics[width=\linewidth]
    {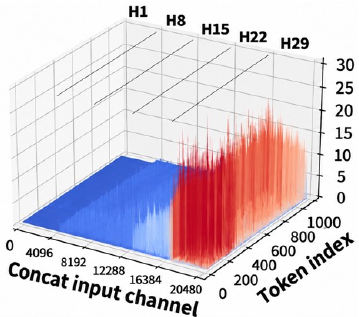}
    \caption{Qwen3-4B}
    \label{fig:concat_quant_sensitivity}
\end{subfigure}

\caption{
Per-source range differences in the concatenated target features of
(a) DFlash/Llama-3.1-8B-Instruct and (b) DSpark/Qwen3-4B.
The number following H identifies the target layer from which the feature
is extracted.
}
\label{fig:concatenated_feature_sensitivity}

\vspace{-30pt}
\end{wrapfigure}

Long accepted prefixes require consecutive acceptance. Among DFlash cycles
with an untruncated verification horizon, the dataset-average fraction
accepting all nine draft tokens falls from 10.30\% with the 16-bit draft
to 3.49\% with Aligned PTQ
(Table~\ref{tab:objective_positions}). Recovering first-position accuracy
or average tensor fidelity alone therefore does not ensure prefix survival.
We next examine the interface range and draft-basis choices available to
address this loss.

\subsection{Two Interface Constraints: Range and Basis}
\label{sec:interface_failure}
\label{sec:basis_prerequisite}
\label{sec:independent_rotation}
\vspace{-5pt}
EAGLE-3, DFlash, and DSpark concatenate hidden features from
multiple target layers, referred to as sources, to form the draft input.
DFlash and DSpark predict a block of candidate tokens in parallel for
verification by the target, while EAGLE-3 extends a proposal tree.
Let $\mathbf H=[\mathbf H_1\,|\,\cdots\,|\,\mathbf H_m]$ denote the
concatenated features from $m$ sources and $W_c$ the original feature
projection.
Let $\overline R_T$ be the block-diagonal matrix containing the W4A4
target's per-source orthogonal rotations.
The draft receives $\widetilde{\mathbf H}=\mathbf H\overline R_T$.
We refer to the path that quantizes these features to A4 and passes them
through the feature projection as the \emph{target--draft interface}
(Appendix~\ref{app:architectures}).

\noindent\textbf{Shared range.}
Heterogeneous sources (Figure~\ref{fig:concatenated_feature_sensitivity})
share one per-token A4 grid (Appendix~\ref{app:interface_grid}); a
large-range source can reduce smaller-range sources' effective resolution.
Draft rotation follows input quantization and cannot change this grid or
directly recover discarded information. Weight retraining can absorb basis
changes but leaves the shared grid unchanged (Appendix~\ref{app:retraining}).
Range calibration alone reduces the final-position sign-flip rate from
0.467 to 0.291 in the DFlash same-prefix probe
(Figure~\ref{fig:sameprefix_summary}).
Group-wise quantization and fine-grained mixed precision require
scale- or precision-aware execution~\citep{lin2025qserve,liu2025comet}.
FLASHLight instead retains per-token A4 and per-output-channel W4
(Appendix~\ref{app:quantization_alternatives}).

\begin{figure}[!t]
\centering
\vspace{4pt}
\includegraphics[width=\linewidth]{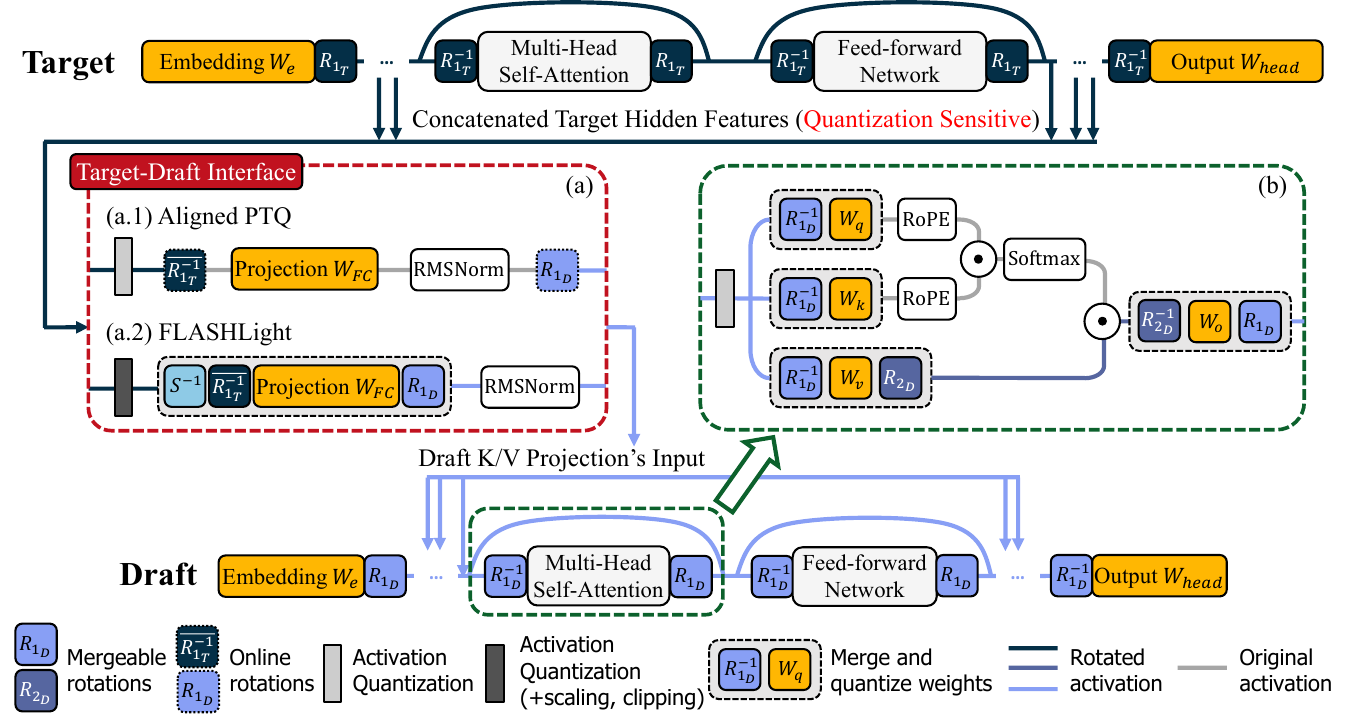}
\caption{\textbf{FLASHLight implementation for DFlash.}
(a.1) Aligned PTQ and (a.2) FLASHLight at the target--draft interface;
(b) fused transformations within draft attention.
The figure uses $W_{FC}=W_c$ and $R_{1_D}=R_D$;
$R_{2_D}$ is the attention-head V/O rotation included in $\mathcal R_D$.
$\overline R_T$ contains one block of the target rotation $R_{1_T}$
per source. Orthogonality gives $R^{-1}=R^\top$.}
\label{fig:flashlight_overview}
\end{figure}

\noindent\textbf{Independent draft basis.}
For an orthogonal $R$, rotation-based PTQ exploits
$xW=(xR)(R^\top W)$ to redistribute activations concentrated in individual
channels while preserving the pre-quantization computation
\citep{ashkboos2024quarot,liu2024spinquant}.
Draft activations also contain outliers
(Appendix~\ref{app:draft_outliers}), motivating the use of rotations for
W4A4 draft quantization.
When the target uses rotation, its inverse must be incorporated into the
projection weight so that
$\widetilde{\mathbf H}\,\overline R_T^\top W_c=\mathbf HW_c$.
This is the basis alignment required by Aligned PTQ.
However, incorporating an independent draft rotation $R_D$ gives
\begin{equation}
W_c'=\overline R_T^\top W_cR_D,
\label{eq:independent_draft_fusion}
\end{equation}
which satisfies $\widetilde{\mathbf H}W_c'=\mathbf HW_cR_D$.
With corresponding transformations applied to the remaining draft paths,
this permits a draft basis independent of the target without changing the
projection shape or GEMM count
(Appendix~\ref{app:rotation_fusion}).

\noindent\textbf{Design requirements.}
Bases representing the same full-precision computation can yield different
predictions after quantization (Appendix~\ref{app:fused_path}).
Aligned PTQ's initial draft basis is not selected according to verifier
acceptance (Table~\ref{tab:model_setup}); related rotation-based PTQ methods
are discussed in Section~\ref{sec:related_work}.
Two design requirements follow.
First, draft-basis selection cannot substitute for interface range
calibration; we calibrate the range-control parameters separately and fix them
before basis optimization to match the input conditions used during training
and deployment.
Second, among full-precision-equivalent draft bases, we select a basis
using verifier guidance toward the accepted-prefix preservation objective.

\section{FLASHLight}
\label{sec:flashlight}
\vspace{-5pt}
The two constraints require different remedies: range calibration reduces
shared-grid resolution loss, then verifier guidance selects among
full-precision-equivalent draft bases (Figure~\ref{fig:flashlight_overview}).
The deployed verifier and original target and draft weights remain fixed,
and the resulting transformations are fused for deployment.

\subsection{Low-Bit Interface Reparameterization}
\label{sec:reparameterization}
\vspace{-5pt}
Let $X=\widetilde{\mathbf H}$.
The source scale
$S=\operatorname{blkdiag}(\alpha_1 I_{d_1},\ldots,\alpha_m I_{d_m})$,
where $\alpha_i>0$ and $d_i$ is the dimension of source $i$, and the clipping
ratio $c$ are determined during calibration and then fixed.
Only the set of orthogonal draft rotations
$\mathcal R_D=\{R_r\}_{r\in\mathcal I}$, including the residual draft rotation $R_D$ and
architecture-specific additional rotations, is optimized.
Let $Q_A^{(c)}$ and $Q_W$ denote the activation and weight
quantize--dequantize operators, respectively.
The FLASHLight feature projection is
\begin{equation}
\widehat{\mathbf Y}(R_D,S,c)
=
Q_A^{(c)}(XS)
Q_W(S^{-1}\overline R_T^\top W_cR_D).
\label{eq:flashlight_interface}
\end{equation}
Here, $S$ controls how the shared A4 range is allocated across sources,
$\overline R_T^\top$ accounts for the target-side basis rotation in the
feature projection, and $R_D$ selects the draft basis.
Before quantization,
$(XS)(S^{-1}\overline R_T^\top W_cR_D)=\mathbf H W_cR_D$.
Applying the corresponding transformations to the remaining draft paths
(Appendix~\ref{app:rotation_fusion}) therefore preserves the full-precision
function for any choice of $S$ and $R_D$, while different choices generally
produce different low-bit representations.
FLASHLight exploits this representation space by determining the range-control
parameters $(S,c)$ and the draft basis $R_D$ in two separate stages.

\subsection{Range-First Interface Calibration}
\label{sec:interface_range}
\vspace{-5pt}
The range parameters affect both the features received by the draft and the
operations that consume them, such as the context K/V path in DFlash.
FLASHLight therefore calibrates these parameters at the initial Aligned-PTQ
draft rotation $R_{D,0}$ and keeps them fixed throughout subsequent rotation
optimization and deployment.
Source scaling applies equivalent activation/weight scaling
\citep{xiao2023smoothquant,sun2025flatquant} at the source-block level,
while the range parameters are calibrated without verifier supervision by
minimizing a tensor-level reconstruction error.
With
$W_{b,0}=\overline R_T^\top W_cR_{D,0}$,
the objective for DFlash and DSpark is
\begin{equation}
\mathcal J_{\mathrm{proj}}(S,c\mid R_{D,0})
=
\frac{
\left\|
Q_A^{(c)}(XS)Q_W(S^{-1}W_{b,0})-XW_{b,0}
\right\|_F^2
}{
\left\|XW_{b,0}\right\|_F^2+\epsilon_{\mathrm{cal}}
}.
\label{eq:range_reconstruction}
\end{equation}
We first select
$S^\star=\arg\min_S\mathcal J_{\mathrm{proj}}(S,1\mid R_{D,0})$
with $c=1$, and then select
$c^\star=\arg\min_c\mathcal J_{\mathrm{proj}}(S^\star,c\mid R_{D,0})$.
The search spaces and architecture-specific settings---EAGLE-3 uses a
different tensor-level objective---are detailed in
Appendices~\ref{app:scaling}, \ref{app:clipping}, and
\ref{app:eagle3_results}.

We exclude the initial attention-sink positions from these calibration
diagnostics: positions 0--1 for DFlash and position 0 for DSpark
(zero-based).
These few positions can dominate reconstruction error; the sink-excluded
criterion instead reflects the remaining feature positions
(Appendix~\ref{app:scaling_distributions}).
On DFlash's sink-excluded calibration inputs, source scaling achieves
reconstruction error comparable to SmoothQuant-style per-channel scaling
while using 5 rather than 20{,}480 scalars; this comparison does not measure
acceptance (Appendix~\ref{app:scaling_comparison}).
At fixed source scales, initial draft basis, and W4 weights, clipping fewer
than 1\% of interface activation values produces more uniform A4 code usage and
lowers activation-induced projection NMSE on sink-excluded diagnostic
inputs (Appendices~\ref{app:code_efficiency}--\ref{app:clipping_error}).

\subsection{Verifier-Guided Draft-Basis Optimization}
\label{sec:verifier_basis}
\vspace{-5pt}
With the calibrated interface parameters $S^\star,c^\star$ fixed, the remaining task is
to select a draft basis that preserves prefixes accepted by the deployed
verifier.
We search among full-precision-equivalent bases using the quantized
verifier's distributions as supervision.
An \emph{anchor} is a context-token position at which a draft prediction
block begins. Let $i$ index prediction blocks anchored at context-token
positions, and $d$ the position within each block.
Let $p_{i,d}$ be the frozen quantized-verifier distribution and
$q_{i,d}(\cdot;\mathcal R_D)$ the W4A4 draft distribution.
Their overlap over the shared vocabulary $\mathcal V$ is
\begin{equation}
a_{i,d}
=
\sum_{v\in\mathcal V}
\min\!\left(p_{i,d}(v),q_{i,d}(v)\right)
=
1-\operatorname{TV}(p_{i,d},q_{i,d}),
\label{eq:rotation_training_overlap}
\end{equation}
where TV denotes total variation distance. We use this verifier--draft
overlap as a position-wise signal for selecting among full-precision-equivalent
draft bases.
At a common context, normalized verifier and actual proposal
distributions satisfy
$\Pr(\mathrm{accept})=\sum_v q(v)\min(1,p(v)/q(v))=1-\operatorname{TV}(p,q)$
under standard speculative sampling~\citep{leviathan2023fast,flashlight_zhou2024distillspec}.
Position-wise TV therefore directly targets single-token sampling
acceptance; QSD couples the same signal across prefixes.

A later draft token extends the accepted prefix only if preceding
tokens are accepted.
To couple these position-wise signals across prefixes, we combine the
overlaps through prefix products.
The valid positions for each anchor form a contiguous prefix of length $K_i$.
Let $\mathcal I_+$ denote the set of anchors with $K_i>0$ and
$N=|\mathcal I_+|$.
The QSD loss is
\begin{equation}
\mathcal L_{\mathrm{QSD}}
=
-\frac{1}{N}
\sum_{i\in\mathcal I_+}
\frac{1}{K_i}
\sum_{k=1}^{K_i}
\prod_{d=1}^{k} a_{i,d}.
\label{eq:qsd_loss}
\end{equation}
The QSD loss neither estimates the position-wise quantization gap nor assigns
uniformly larger weights to later positions.
Instead, an improvement at a later position is rewarded together with the
overlap of the prefix required to reach that position.

The prefix-product form follows prior acceptance-aware objectives;
our distinction is its use for verifier-guided basis optimization with
frozen pretrained weights
(Section~\ref{sec:related_work}; Appendix~\ref{app:prefix_survival_objective}).
Because training overlaps are evaluated at training contexts, their
products are a \emph{prefix-survival surrogate}, not an unbiased estimator
of decoding AL (Appendix~\ref{app:prefix_survival_objective}).
Appendix~\ref{app:qsd_tv_comparison} defines the matched position-wise
TV baseline. Tables~\ref{tab:sampl_al} and \ref{tab:al_seed_ci} report the
matched AL values and five-training-seed confidence intervals, respectively.
We maintain orthogonality through a Cayley parameterization
\citep{wen2013feasible} and backpropagate through quantization using a
straight-through estimator \citep{bengio2013estimating}.
Implementation details are provided in
Appendix~\ref{app:rotation_learning} and
Algorithm~\ref{alg:app_rotation_learning}.

\subsection{Fused Deployment}
\label{sec:deployment}
\vspace{-5pt}
We form $W_c^{\mathrm{FL}}=(S^\star)^{-1}\overline R_T^\top W_cR_D^\star$
by offline fusion and apply activation-side scaling and clipping within
the existing A4 quantization kernel, without a separate basis-conversion
operator. DFlash and EAGLE-3 retain the same kernel-launch counts as
Aligned PTQ (Appendix~\ref{app:fusion_audit}).

\section{Experiments}
\label{sec:experiments}
\vspace{-5pt}
\subsection{Experimental Setup}
\label{sec:experimental_setup}
\vspace{-5pt}
We evaluate DFlash with Llama-3.1-8B-Instruct
\citep{chen2026dflash,grattafiori2024llama3} and DSpark with Qwen3-4B
\citep{cheng2026dspark,yang2025qwen3}. Both targets use W4A4 quantization
with SpinQuant rotations~\citep{liu2024spinquant}. DFlash proposes $K=9$
tokens; DSpark proposes $K=7$, with threshold 0 and no pruning.

\noindent\textbf{Evaluation suites and decoding.}
Our acceptance overview covers MT-Bench, GSM8K, ShareGPT, HumanEval,
MATH-500~\citep{flashlight_lightman2023lets}, and
MBPP~\citep{flashlight_austin2021program} under greedy ($T=0$) and
stochastic ($T=1$) decoding. A proposed token $x\sim q$ is accepted
with probability $\min(1,p(x)/q(x))$ under standard speculative sampling.
Throughput comparisons cover the same six datasets and both modes at
batch sizes $B\in\{1,2,4,8,16\}$, with methods matched within each
condition.
The six-dataset evaluation and the separate diagnostic controls are
specified in Appendix~\ref{app:setup}.

\noindent\textbf{Matched methods and metrics.}
We compare a 16-bit draft, Aligned PTQ, Range-only, W4A16 GPTQ
(Marlin)~\citep{frantar2024marlin}, FLASHLight-TV, and FLASHLight-QSD.
FLASHLight-TV and FLASHLight-QSD use verifier-guided rotation learning
with position-wise TV and QSD, respectively.
All methods within an architecture share the W4A4 verifier and proposal
configuration. TV and QSD share range calibration, trainable rotations,
training data and budget, and the inference backend.
AL counts emitted tokens per speculative cycle
(Section~\ref{sec:acceptance_cost}); TPS measures end-to-end throughput.
The matched objective comparison increases replication from three to
five training seeds per objective and evaluates both decoding modes.
TV and QSD are paired by training seed. Uncertainty is reported
for their relative AL gain at batch size one with up to 1024 new tokens;
absolute TPS is reported at all five batch sizes
(Appendix~\ref{app:qsd_tv_comparison}).

\subsection{Acceptance Recovery across Workloads}
\label{sec:acceptance_results}
\vspace{-5pt}
\begin{table}[t]
\centering
\caption{AL@1024 at batch size one. MTB: MT-Bench; GSM: GSM8K; HE: HumanEval; SG: ShareGPT; M500: MATH-500; MBPP: Mostly Basic Python Problems. Avg. is the unweighted six-dataset mean. The 16-bit draft reference uses the same W4A4 target; bold marks the best W4A4 draft result shown. Paired relative AL gains and 95\% intervals across five training seeds appear in Table~\ref{tab:al_seed_ci}.}
\label{tab:acceptance_six}
\small
\setlength{\tabcolsep}{3pt}
\renewcommand{\arraystretch}{1.08}
\begin{tabularx}{\linewidth}{@{}l*{7}{>{\centering\arraybackslash}X}@{}}
\toprule
Method & MTB & GSM & HE & SG & M500 & MBPP & Avg. \\
\midrule
\multicolumn{8}{@{}l}{\textbf{DFlash --- Greedy ($T=0$)}} \\
16-bit draft & 3.86 & 4.19 & 5.06 & 3.91 & 4.66 & 4.83 & 4.42 \\
Aligned PTQ & 3.42 & 3.67 & 4.29 & 3.48 & 3.80 & 4.23 & 3.81 \\
Range-only & 3.62 & 3.93 & 4.71 & 3.68 & 4.34 & 4.53 & 4.14 \\
FLASHLight-TV & 3.83 & 4.26 & 4.96 & 3.85 & 4.64 & 4.82 & 4.39 \\
\textbf{FLASHLight-QSD} & \textbf{3.85} & \textbf{4.31} & \textbf{5.00} & \textbf{3.89} & \textbf{4.68} & \textbf{4.84} & \textbf{4.43} \\
\midrule
\multicolumn{8}{@{}l}{\textbf{DFlash --- Stochastic sampling ($T=1$)}} \\
16-bit draft & 1.80 & 2.03 & 2.55 & 1.72 & 2.00 & 2.46 & 2.09 \\
Aligned PTQ & 1.69 & 1.89 & 2.42 & 1.61 & 1.84 & 2.30 & 1.96 \\
Range-only & 1.70 & 1.93 & 2.46 & 1.63 & 1.89 & 2.37 & 2.00 \\
FLASHLight-TV & 1.72 & 1.98 & 2.61 & 1.66 & 1.90 & 2.44 & 2.05 \\
\textbf{FLASHLight-QSD} & \textbf{1.75} & \textbf{2.03} & \textbf{2.74} & \textbf{1.68} & \textbf{1.96} & \textbf{2.49} & \textbf{2.11} \\
\midrule
\multicolumn{8}{@{}l}{\textbf{DSpark --- Greedy ($T=0$)}} \\
16-bit draft & 4.87 & 5.04 & 4.81 & 4.64 & 5.12 & 4.63 & 4.85 \\
Aligned PTQ & 3.84 & 4.11 & 3.82 & 3.61 & 4.18 & 3.72 & 3.88 \\
Range-only & 4.53 & 4.70 & 4.49 & 4.31 & 4.80 & 4.23 & 4.51 \\
FLASHLight-TV & 4.76 & 5.01 & 4.74 & 4.55 & 5.08 & 4.53 & 4.78 \\
\textbf{FLASHLight-QSD} & \textbf{4.76} & \textbf{5.06} & \textbf{4.78} & \textbf{4.56} & \textbf{5.11} & \textbf{4.55} & \textbf{4.80} \\
\midrule
\multicolumn{8}{@{}l}{\textbf{DSpark --- Stochastic sampling ($T=1$)}} \\
16-bit draft & 1.84 & 2.27 & 2.57 & 1.71 & 2.32 & 2.28 & 2.16 \\
Aligned PTQ & 1.67 & 2.05 & 2.21 & 1.52 & 2.11 & 2.05 & 1.94 \\
Range-only & 1.73 & 2.18 & 2.40 & 1.62 & 2.22 & 2.11 & 2.04 \\
FLASHLight-TV & 1.82 & 2.26 & 2.49 & 1.67 & 2.29 & 2.29 & 2.14 \\
\textbf{FLASHLight-QSD} & \textbf{1.86} & \textbf{2.33} & \textbf{2.57} & \textbf{1.73} & \textbf{2.35} & \textbf{2.48} & \textbf{2.22} \\
\bottomrule
\end{tabularx}
\end{table}

FLASHLight improves AL over both Aligned PTQ and Range-only in all
24 architecture--dataset--decoding-mode conditions
(Table~\ref{tab:acceptance_six}). Under greedy decoding, its six-dataset
mean AL reaches 100.2\% and 99.0\% of the 16-bit draft for DFlash and DSpark.
The 16-bit draft is a reference configuration, not an upper bound on AL:
optimizing a low-bit draft for the deployed verifier can improve their agreement.
Under stochastic decoding, mean AL improves over Aligned PTQ by
7.7\% and 14.6\%, and over Range-only by 5.7\% and 8.6\%, respectively.
The additional recovery after range calibration shows the value of
learning the low-bit draft basis for the deployed verifier.

\subsection{End-to-End Performance}
\label{sec:end_to_end_latency}
\vspace{-5pt}
We measure end-to-end throughput on an RTX 4090.
The native INT4 backend uses split-K optimization;
all W4A4 variants use the same optimized backend, and Marlin receives
the common target-side optimization.
The W4A16 comparison evaluates complete deployment configurations;
comparisons among W4A4 variants isolate acceptance-side gains under
a common backend.

\begin{figure}[!h]
\centering
\includegraphics[width=\linewidth]{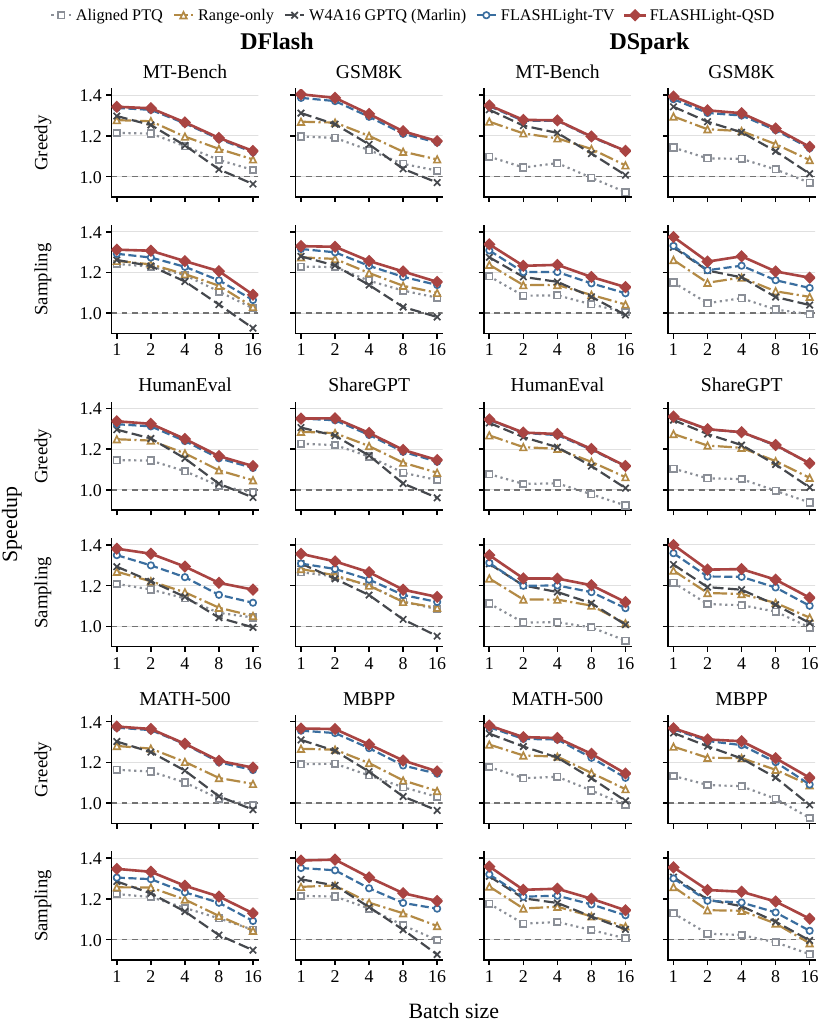}
\caption{End-to-end throughput relative to the 16-bit draft paired with the same W4A4 target. The left and right column pairs show DFlash and DSpark, respectively. Each two-row block covers two datasets, with greedy ($T=0$) above stochastic sampling ($T=1$). Each panel uses the matching 16-bit draft throughput at each batch size. Absolute TPS is reported in Appendix~\ref{app:complete_throughput}.}
\label{fig:throughput_ref16}
\end{figure}

Across the six workloads, FLASHLight-QSD reaches
$1.09$--$1.40\times$ the 16-bit draft throughput and exceeds W4A16 GPTQ (Marlin)
in both decoding modes at every evaluated batch size
(Figure~\ref{fig:throughput_ref16}). Under stochastic sampling,
the gain over W4A16 is 2.9--28.4\%, including 3.3--7.4\% at B1.
Building on range calibration, FLASHLight-QSD further improves
stochastic-sampling throughput by 4.3--12.3\% over Range-only,
showing the additional end-to-end benefit of verifier-guided draft optimization.

DFlash's Marlin throughput at B16 ranges from 0.93 to 1.00$\times$
that of the 16-bit draft after rounding. This pattern is consistent with the roofline
accounting: weight-only execution reduces weight traffic but retains
higher-precision arithmetic, whereas lower-precision computation can
become more useful at larger batches
(Appendix~\ref{app:roofline_interpretation}).
W4A4 and W4A16 both store four-bit weights. In the DFlash
comparison, peak allocated memory differs by only 0.03--0.04 GiB
across B1--B16 (Table~\ref{tab:dflash_marlin_memory}); the measured
advantage is higher throughput at essentially the same peak memory.
Target verification and other pipeline work limit the end-to-end
benefit of faster draft kernels. Appendix~\ref{app:complete_throughput}
reports absolute TPS, and Appendix~\ref{app:splitk_update} isolates
the split-K optimization.

\subsection{Understanding FLASHLight}
\label{sec:understanding}
\vspace{-5pt}
Matched DFlash controls show that supervising draft rotations with the
deployed W4A4 verifier and calibrating the interface before rotation
learning improve acceptance (Tables~\ref{tab:teacher_divergence} and
\ref{tab:rotation_order_contrasts}); same-prefix agreement can improve
even when 16-bit-draft reconstruction worsens
(Figure~\ref{fig:sameprefix_summary}).

\noindent\textbf{QSD beyond position-wise acceptance.}
Stochastic speculative sampling directly tests the additional value
of prefix coupling: at a shared context, $1-\mathrm{TV}(p,q)$ is
exactly the expected single-token acceptance probability
\citep{leviathan2023fast,flashlight_zhou2024distillspec}.
Matched TV is therefore an acceptance-aligned comparator. We use the
matched setup and five training seeds per objective specified in
Section~\ref{sec:experimental_setup}.

QSD's mean AL gain over TV is positive in all 12 settings under each
decoding mode: 0.05--1.21\% for greedy and 1.44--8.21\% for sampling.
Sampling gains include $+3.44\%$ $[+0.40,+6.48]$ on DFlash/MATH-500
and $+8.21\%$ $[+4.12,+12.30]$ on DSpark/MBPP
(B1 AL@1024; five-training-seed 95\% CIs).
Table~\ref{tab:al_seed_ci} reports every dataset-level interval.
Sampling gains are larger in every matched setting. This is consistent
with the acceptance rules: distribution-overlap improvements can raise
stochastic acceptance without changing the top token tested by greedy
verification. QSD couples these overlaps across prefixes, aligning
rotation learning with consecutive acceptance.
FLASHLight-QSD achieves the highest reported TPS in all 120 conditions,
including two greedy ties with TV. Under sampling, TPS increases over TV
in all 60 conditions by 1.0--5.8\%
(Appendix~\ref{app:complete_throughput}). Longer accepted prefixes
amortize verification over more emitted tokens, connecting the
acceptance improvement to practical speedup.

\section{Related Work}
\label{sec:related_work}
\vspace{-5pt}
\noindent\textbf{Draft quantization.}
QSpec uses W4A4 self-drafting with shared model weights, but retains
an FP16 EAGLE draft after observing substantial acceptance degradation
from GPTQ draft quantization~\citep{zhao2025qspec}. SpecMQuant also uses
a 16-bit EAGLE draft~\citep{zhang2025specmquant}. Other studies examine
INT4 draft feed-forward weights or quantization-aware draft training
followed by weight-only GPTQ~\citep{tang2025llamaspecdec,kim2026quantizedrafter}.
FLASHLight instead targets pretrained feature-sharing W4A4 drafts and
optimizes them for the deployed verifier with frozen weights.

\noindent\textbf{Low-bit representations.}
SmoothQuant and FlatQuant reshape ranges by equivalent scaling
\citep{xiao2023smoothquant,sun2025flatquant}, while QuaRot, SpinQuant, and
OSTQuant use fixed or learned rotations
\citep{ashkboos2024quarot,liu2024spinquant,hu2025ostquant}.
Fine-grained grouping or mixed precision is another design point; QServe,
MixLLM, and COMET provide scale- or precision-aware execution
\citep{lin2025qserve,zheng2026mixllm,liu2025comet}.
FLASHLight instead reparameterizes the interface while retaining per-token A4
and per-output-channel W4.

\noindent\textbf{Verifier-aware objectives.}
DistillSpec connects TV to speculative acceptance and finds that the
preferred distillation divergence depends on the task and decoding
regime~\citep{flashlight_zhou2024distillspec}. LK losses and end-to-end TV
optimize draft or prediction-head weights toward acceptance
\citep{samarin2026lklosses,li2026breakingentropy}.
These findings motivate evaluating an acceptance-oriented objective
under its deployment acceptance rule, alongside greedy agreement.
FLASHLight instead freezes pretrained weights and uses the deployed
quantized verifier to select a function-preserving low-bit basis;
verifier agreement can improve even when 16-bit-draft reconstruction
worsens (Section~\ref{sec:understanding}). Matched TV isolates the practical contribution of prefix
coupling within this quantization design
(Appendix~\ref{app:qsd_tv_comparison}).

\section{Limitations and Future Work}
\label{sec:limitations}
\vspace{-5pt}
Our evaluation covers two target checkpoints and three draft
architectures on RTX 4090 GPUs; EAGLE-3 has only greedy results,
including updated optimized-backend throughput. QSD gains vary with acceptance rule and workload
and need not increase with batch size or training budget. Broader target--draft pairs, temperatures, proposal strategies, and
accelerators require evaluation.

Training-context overlap products approximate accepted-prefix
preservation. For EAGLE-3, neither QSD over LK nor range-first ordering
has an established advantage; the greedy-chain training/tree-verification
mismatch motivates tree-aware objectives. FLASHLight is limited to source
scaling, clipping, and rotations, while gains over W4A16 GPTQ depend on
batch size and backend. Future work includes richer fusible transformations
and hardware-aware precision selection.

\section{Conclusion}
\label{sec:conclusion}
\vspace{-5pt}
Quantization-induced suffix decay in DFlash and DSpark motivates treating
low-bit draft quantization as accepted-prefix preservation under the
deployed verifier. FLASHLight combines range-first interface calibration
with verifier-guided basis optimization while keeping the original target
and draft weights frozen.
Across six datasets, FLASHLight improves AL over Aligned PTQ under
both greedy and stochastic decoding. Under stochastic acceptance, QSD
also improves AL and throughput beyond matched position-wise TV.
These results support verifier-aware low-bit representation selection over
full-precision reconstruction alone.

\clearpage

\subsection*{AI use statement}
Generative AI tools were used to assist with manuscript drafting and revision, literature retrieval and discovery, mathematical reasoning and exposition, code development, experiment planning and methodology feedback, and result interpretation. All AI-assisted outputs, including technical claims, mathematical derivations, implementations, experimental configurations, and reported results, were independently reviewed and verified by the authors. The authors take full responsibility for the final content of this work.

\subsection*{Reproducibility statement}
Algorithm~\ref{alg:app_rotation_learning} specifies range calibration
followed by QSD rotation learning; Equations~\ref{eq:qsd_loss} and
\ref{eq:matched_tv_main} define QSD and its matched TV baseline.
Table~\ref{tab:acceptance_six} presents the acceptance overview, and
Figure~\ref{fig:throughput_ref16} compares greedy and stochastic
throughput. Appendix~\ref{app:complete_throughput} provides the absolute
TPS summary and per-dataset TPS at B1--B16, together with B1 AL@1024.
The matched comparison uses five training seeds for each objective
under both greedy and stochastic decoding, with TV and QSD paired
by training seed. Table~\ref{tab:al_seed_ci} reports paired relative
AL gains and their training-seed 95\% intervals at batch size one,
with up to 1024 new tokens.
Appendix~\ref{app:setup} specifies aggregation, while
Appendix~\ref{app:matched_al_intervals} provides the matched AL comparison
and intervals; Appendix~\ref{app:batch_level_results} provides the
complete batch-size results.
Appendix~\ref{app:flatquant_extension} adds matched comparisons with
FlatQuant-quantized drafts under two W4A4 verifier policies.

For the original four-dataset greedy suite, Table~\ref{tab:al_ablation}
reports macro AL with FLASHLight averaged over training seeds 0, 1, and 2
at the final step-400 checkpoints. The expanded six-dataset throughput
measurements use the optimized native INT4 backend
(Appendix~\ref{app:complete_throughput}); the matched backend optimization
control is in Appendix~\ref{app:splitk_update}.
The AL summaries across five training seeds use the paired-gain
aggregation defined in Appendix~\ref{app:additional_protocol}.
Checkpoint and optimization details for the original studies are retained
in Tables~\ref{tab:model_setup} and \ref{tab:opt_config}.
The original component, teacher, objective, and ordering comparisons remain
in Appendix~\ref{app:ablations}; same-prefix, precision-site, and position
diagnostics are retained in Appendix~\ref{app:conditional_acceptance}. EAGLE-3 results remain in
Appendix~\ref{app:eagle3_results}. Native INT4 execution and the additional
split-K optimization are described in Appendices~\ref{app:native_int4_backend}
and \ref{app:splitk_update}.

\subsection*{Acknowledgments}
This work was supported by Samsung Research Funding \& Incubation Center of Samsung Electronics under Project Number SRFC-IT2402-15.
\\
This work was supported by the Institute of Information \& Communications Technology Planning \& Evaluation(IITP) grant funded by the Korea government(MSIT) (RS-2026-25519622).

\bibliography{iclr2027_conference}
\bibliographystyle{iclr2027_conference}

\clearpage

\appendix
\renewcommand{\topfraction}{0.9}
\renewcommand{\bottomfraction}{0.8}
\renewcommand{\textfraction}{0.05}
\renewcommand{\floatpagefraction}{0.8}
\setcounter{topnumber}{4}
\setcounter{bottomnumber}{3}
\setcounter{totalnumber}{6}

\noindent\textbf{Guide to the appendix.}
Appendix~\ref{app:setup} documents the experimental protocols and
Appendix~\ref{app:complete_throughput} gives the complete AL and TPS
measurements. Appendix~\ref{app:ablations} examines the method's
components, learning objectives, and compatibility with FlatQuant W4A4
drafts under FlatQuant and SpinQuant verifiers. Appendix~\ref{app:conditional_acceptance}
analyzes accepted prefixes; the remaining appendices cover fusion, range
calibration, rotation learning, runtime, updated EAGLE-3 throughput, and
retraining alternatives.

\section{Experimental Setup and Reporting Conventions}
\label{app:setup}
This appendix specifies how the comparisons are constructed and how their
uncertainty is reported. We distinguish the five-training-seed six-dataset
evaluation from the separate three-training-seed diagnostic controls before
describing models, data, optimization, and runtime settings.
\subsection{Protocol and Interpretation}
\label{app:additional_protocol}
The expanded evaluation covers DFlash and DSpark on MT-Bench,
GSM8K, ShareGPT, HumanEval, MATH-500, and MBPP under greedy ($T=0$)
and stochastic ($T=1$) decoding. It retains the four established
benchmarks and adds mathematical reasoning and code-generation
workloads, rather than selecting a different suite for sampling.
MBPP evaluation uses the held-out test split; MBPP examples used
for calibration, rotation training, and validation come exclusively
from MBPP-train. AL is evaluated at B1 with a maximum of 1024
new tokens. The stochastic arm uses standard speculative sampling:
a token $x\sim q$ is accepted with probability
$\min(1,p(x)/q(x))$.
Within each matched TV--QSD comparison, verifier supervision,
range calibration, trainable rotations, training data and budget,
proposal configuration, and backend are held fixed.
All W4A4 arms use the same split-K-optimized native INT4 path;
W4A16 GPTQ (Marlin) also receives the common target-side optimization.

\noindent\textbf{Training seeds and AL uncertainty.}
Replication is increased from three to five training seeds per
objective, yielding five independently trained rotation checkpoints
for TV and five for QSD. TV and QSD are paired by training seed
within each architecture--dataset--decoding-mode comparison. For training seed $s$, the relative AL gain is
$g_s=100(\mathrm{AL}_{\mathrm{QSD},s}/\mathrm{AL}_{\mathrm{TV},s}-1)$.
Table~\ref{tab:al_seed_ci} reports the mean of the five paired gains
and a 95\% confidence interval across training seeds, separately for
each architecture, dataset, and decoding mode.
The independent replication unit is the training seed; prompts,
tokens, or generation repetitions within a checkpoint do not increase
that sample size. These are individual intervals, not simultaneous
confidence bounds across all benchmarks.
The mean of seed-wise relative gains can differ from the ratio of
aggregate AL values in Table~\ref{tab:sampl_al}.

\noindent\textbf{Throughput and aggregation.}
Throughput is reported in tokens/s for B1, B2, B4, B8, and B16.
Speedups divide each method's reported TPS by the baseline TPS in
the same architecture, dataset, mode, and batch-size condition.
Six-dataset averages give each benchmark equal weight and are
computed before rounding. The intervals in
Table~\ref{tab:al_seed_ci} describe B1 AL, not TPS; no throughput
confidence interval is inferred from them.
The three-seed controls below are separate diagnostic experiments;
their estimates are not pooled with the expanded five-seed comparison.

\subsection{Four-Dataset Reporting Conventions}
The settings in this section describe the original MT-Bench, GSM8K,
ShareGPT, and HumanEval experiments and their supporting diagnostics.
The expanded six-dataset evaluation is specified separately in
Appendix~\ref{app:additional_protocol}.
Unless otherwise stated within these original studies, FLASHLight refers to the range-first QSD
configuration, with $S^\star,c^\star$ selected at the initial draft basis
$R_{D,0}$ and then fixed.
FLASHLight AL is averaged over evaluations of the final step-400
checkpoints from training seeds 0, 1, and 2, whereas throughput, latency,
and memory are measured using the seed-0 checkpoint.
All rotation-optimization runs, including those for comparison objectives
and calibration-order ablations, are evaluated at the final checkpoint
after 400 updates.
Held-out validation loss is recorded only to monitor training progress,
not to select checkpoints or seeds.
Neither range calibration nor rotation optimization uses test data.

For each architecture, AL is the macro average of the four dataset-level
AL values, evaluated with the same W4A4 target on the same 604-turn test
split.
Single-seed results are marked as screening results.
AL values in Tables~\ref{tab:al_ablation} and
\ref{tab:eagle3_al} are displayed to two decimal places.
Recovery is computed from unrounded aggregates, whereas relative AL
improvements are computed from the displayed means.
ShareGPT evaluation uses revision \texttt{8b0048a} of
\url{https://huggingface.co/datasets/Aeala/ShareGPT_Vicuna_unfiltered}.
\subsection{Models, Checkpoints, and Execution Settings}
\label{app:model_setup}

Table~\ref{tab:model_setup} summarizes the model, quantization, data, and
execution settings for the original three-architecture studies.

\begin{table}[!htbp]
\centering
\small
\caption{Model, quantization, data, and execution settings for the original studies.
Layer indices follow each implementation.}
\label{tab:model_setup}
\resizebox{\linewidth}{!}{%
\begin{tabular}{p{0.17\linewidth}p{0.27\linewidth}p{0.27\linewidth}p{0.27\linewidth}}
\toprule
Item & DFlash & EAGLE-3 & DSpark\\
\midrule
Target model & Llama-3.1-8B-Instruct @0e9e39f & Llama-3.1-8B-Instruct @0e9e39f & Qwen3-4B\\
Draft checkpoint / decoding code & z-lab/LLaMA3.1-8B-Instruct-DFlash-UltraChat @d3af30d; DFlash @94e4abc + local FLASHLight modifications & yuhuili/EAGLE3-LLaMA3.1-Instruct-8B @ada412b; official EAGLE code @cb7e084 & deepseek-ai/dspark\_qwen3\_4b\_block7 @3457dff; DeepSpec @005e03b\\
Proposal configuration & Block size 10 ($K=9$) & Tree depth 5, top-$k$ 10, verification budget 60 & $K=7$; Vanilla Markov head (rank 256) + confidence head; threshold 0, no pruning\\
Target feature layer indices & $\{1,8,15,22,29\}$ ($5{\times}4096$ into $W_c$) & $\{2,16,29\}$ ($3{\times}4096$ into $W_c$) & $\{1,9,17,25,33\}$ of 36 ($5{\times}2560$ into $W_c$)\\
Target quantization & W4A4 SpinQuant, 224 linear operators; asymmetric per-token A4; online Hadamard at the down-projection input & W4A4 SpinQuant, 224 linear operators; asymmetric per-token A4; online Hadamard at the down-projection input & W4A4 SpinQuant, 252 linear operators; symmetric per-token A4\\
Initial draft basis $R_{D,0}$ (= Aligned PTQ) & SpinQuant-style draft rotation learned with a draft-local objective & Random Hadamard $R_D$; fixed Hadamard $R_2$/$R_4$ & Adapt Rotation (msModelSlim \citep{msmodelslim2026adaptrotation}), 820 calibration texts (BF16 target)\\
Draft quantizer (W4 / A4) & Symmetric per-output-channel W4 (MSE scale) / asymmetric per-token A4 (codes $0,\ldots,15$); 46 sites & Symmetric per-output-channel W4 (MSE scale) / asymmetric per-token A4 (codes $0,\ldots,15$); 8 sites & Symmetric per-output-channel W4 (MSE scale) / symmetric per-token A4 (codes $-8,\ldots,7$); 46 sites\\
16-bit components in the AL evaluation & Embedding and LM head (shared target weights, bf16); KV cache & Embedding and LM head (fp16); RMSNorm gains; KV cache & bf16: embeddings, LM head, Markov/confidence heads, RMSNorm (gains folded), q/k-norm, RoPE, SDPA, SiLU, residuals, KV cache\\
Range calibration data & $S$: 96 prompts ($2^{\nu/4}$ lattice search); $S$ re-check and $c$: 178 prompts (GSM8K-train, ShareGPT, MBPP-train) & 112-row corpus (GSM8K-train 48, ShareGPT 64): $\alpha$ on 97 rows, $c$ on 40 of them & 96 prompts\\
Rotation training / validation data & 192 / 88 prompts (GSM8K-train, ShareGPT, MBPP-train) with W4A4-target greedy continuations (max.\ 512 new tokens) & 97 / 15 rows of the 112-row corpus & 192 / 88 prompts (GSM8K-train, ShareGPT, MBPP-train) with W4A4-target greedy continuations (max.\ 512 new tokens)\\
Original test suite (all architectures) & \multicolumn{3}{p{0.83\linewidth}}{MT-Bench 80$\times$2, GSM8K 200, ShareGPT 80, HumanEval 164 (604 turns); greedy ($T=0$), max.\ 1024 new tokens}\\
AL evaluation backend & Triton W4A4 kernels (target and draft), static-KV/CUDA-graph runtime; bf16 & PyTorch fake-quant W4A4 (target and draft); fp16 & HF Transformers 4.57.3 + official DeepSpec loop, SDPA, exact INT4 GEMM (int32 acc., fp32 epilogue); bf16\\
Runtime backend (optimized results in Appendices~\ref{app:complete_throughput} and \ref{app:eagle3_results}) & native INT4 custom backend & native INT4 custom backend & static-KV + CUDA-graph runtime, native INT4 custom backend (W4A4), FlashAttention 2.8.3 \citep{dao2024flashattention2}\\
\bottomrule
\end{tabular}}
\end{table}

For DFlash, the draft-model implementation matches DFlash @94e4abc; the
speculative-decoding loop and W4A4 runtime use local FLASHLight modifications.
The trainable rotations and calibration settings are summarized in
Table~\ref{tab:opt_config} of Appendix~\ref{app:opt_config}.

\begin{table}[!htbp]
\centering
\small
\caption{QSD rotation-optimization and range-calibration settings for FLASHLight.
Source scaling and clipping are selected at the initial draft basis and
then fixed while draft rotations are optimized using the quantized
verifier's predictions.
$R_2$ is a per-layer rotation over the attention-head dimension,
$R_4$ is the fixed online Hadamard transform at the down-projection input,
and $R_C$ is folded into the output side of $W_c$.}
\label{tab:opt_config}
\resizebox{\linewidth}{!}{%
\begin{tabular}{p{0.16\linewidth}p{0.27\linewidth}p{0.27\linewidth}p{0.27\linewidth}}
\toprule
Item & DFlash & EAGLE-3 & DSpark\\
\midrule
Range during rotation learning & $S^\star,c^\star$ selected at $R_{D,0}$ (fixed) & $\alpha^\star,c^\star$ selected at $R_{D,0}$ (fixed) & $S^\star,c^\star$ selected at $R_{D,0}$ (fixed)\\
Final objective / trainable rotations & QSD vs.\ W4A4 target; $R_D$ ($4096^2$) + $5{\times}R_2$ ($128^2$); $R_C{:=}R_D$ & QSD on draft-chain/W4A4 verifier distributions (target softmax probabilities restricted to the draft vocabulary, without renormalization); $R_D$ ($4096^2$), embedding $\mathrm{blkdiag}(R_D,R_D)$; fixed Hadamard $R_2$/$R_4$ & QSD vs.\ W4A4 SpinQuant target; $R_D$ ($2560^2$) + $5{\times}R_2$ ($128^2$); $R_C{:=}R_D$\\
Optimizer / learning rate / update steps & Adam, $2{\times}10^{-3}$ (constant), 400 steps, grad-norm clip 1.0 & Adam, $2{\times}10^{-3}$ (constant), 400 steps, grad-norm clip 1.0 & Adam, $2{\times}10^{-3}$ (constant), 400 steps, grad-norm clip 1.0\\
Depth horizon / rotation parameterization & $d{=}1..9$ (block 10, slot 0 dropped), Cayley $R{=}R_{D,0}D$, $D{=}\mathrm{Cay}(A)$; $A{=}0$ ($D{=}I$) init & $d{=}1..6$ (greedy top-1 chain), Cayley $R{=}R_{D,0}D$ ($R_{D,0}$: random Hadamard), $D{=}\mathrm{Cay}(A)$; $A{=}0$ ($D{=}I$) init & $d{=}1..7$ (block 7), Cayley $R{=}R_{D,0}D$, $D{=}\mathrm{Cay}(A)$; $A{=}0$ ($D{=}I$) init; fp64 polar at export\\
Rollout / anchors / data split & Teacher-forced; 1 row$\times$32 anchors/step; 192 train / 88 val prompts ($\times$12 anchors); $S$ on 96 prompts, $S$ re-check and $c$ on 178 prompts & Self-rollout of the current quantized draft (greedy chain, target tree logits); 1 row$\times$6 anchors/step; 97 train / 15 val rows ($\times$3 anchors); $\alpha$ on 97 rows, $c$ on 40 rows & Teacher-forced (incl.\ Markov input); 1 row$\times$32 anchors/step; 192 train / 88 val prompts ($\times$12 anchors); $S,c$ on 96 prompts\\
Checkpoint / seeds & Final step 400 (val.\ loss logged every 100 steps, not used for selection); seeds 0, 1, 2 & Final step 400 (val.\ loss logged every 100 steps, not used for selection); seeds 0, 1, 2 & Final step 400 (val.\ loss logged every 25 steps, not used for selection); seeds 0, 1, 2\\
Range objective / search budget & $\mathcal J_{\mathrm{proj}}$ of $W_c$ at $R_{D,0}$ (pos$\ge$2); $S$: $2^{\nu/4}$ coordinate descent from $S{=}I$, 2 passes (81 evals, 36{,}521 rows), re-checked over 160 fixed $S$ candidates (fp64 ref., 68{,}990 rows); 10-pt $c$ grid (1.00--0.60) & At $R_{D,0}$: $\alpha$ by RMS-normalized $W_c$-output NMSE (Adam $5{\times}10^{-3}$, 300 steps, $\prod\alpha{=}1$); $c$ by final hidden-state NMSE vs.\ 16-bit draft, 11-pt grid (0.50--1.00) & $\mathcal J_{\mathrm{proj}}$ of $W_c$ at $R_{D,0}$ (39{,}754 rows, pos-0 excluded); $2^{\nu/4}$ coordinate descent, 2 passes (81 evals) + 10-pt $c$ grid (1.00--0.60)\\
Final scales / clipping / site list & $S^\star{=}(4,4,2.83,1.41,0.84)$; $c{=}0.70$ on $W_c$ input only (other 45 sites $c{=}1$) & $\alpha^\star{=}(1.52,1.12,0.59)$; $c{=}0.70$ on all 8 A4 sites & $S^\star{=}(9.51,6.73,3.36,2.83,1.00)$; $c{=}0.60$ on $W_c$ input only (other 45 sites $c{=}1$)\\
\bottomrule
\end{tabular}}
\end{table}

\subsection{Disjoint Data}
\label{app:data_split_audit}

For the original DFlash and DSpark four-dataset evaluation, the prompt
pools for range calibration, rotation optimization, validation, and
evaluation are disjoint at the text level.
The two architectures share the same rotation-training and validation
prompt pools and the same evaluation file.
DSpark calibrates the range on 96 prompts.
DFlash uses the same 96-prompt pool for the lattice search over $S$, then
re-checks $S$ and selects $c$ on a separate, disjoint set of 178 prompts.
Rotation optimization uses 192 prompts; validation for monitoring learning
curves uses 88 prompts; evaluation uses 604 turns.
For the original-study pools described above, no overlap is detected in
any of the 2{,}928 checks across predefined pool pairs and matching levels.
The checks cover exact text, normalized text, source IDs, 64-token prefixes,
and containment; token-level checks use the Llama tokenizer.

EAGLE-3 uses 97 rows of a 112-row corpus for both range calibration and
rotation optimization, with the remaining 15 rows held out for validation.
This corpus does not overlap with the evaluation prompts at the prompt
or normalized-text-hash level.

For the additional MBPP evaluation, the test split is disjoint from
MBPP-train, which supplies the MBPP examples used for range calibration,
rotation training, and validation.

\subsection{FLASHLight Optimization Settings}
\label{app:opt_config}

Table~\ref{tab:opt_config} summarizes QSD rotation optimization and range
calibration for each architecture.
Settings for matched comparisons that vary only the objective and for
calibration-order ablations are given in the corresponding tables and
subsections of Appendix~\ref{app:ablations}.

\subsection{Controlled Backend Evaluation Protocol}
\label{app:runtime_protocol}
The controlled split-K experiment in Appendix~\ref{app:splitk_update}
uses the earlier four-dataset runtime workload (MT-Bench, GSM8K,
ShareGPT, and HumanEval, comprising 604 requests including second turns
of MT-Bench) with up to 256 new tokens per request. It compares
backend implementations at a fixed checkpoint and uses repeated timing
blocks with output-equivalence checks. The six-dataset optimized-backend
throughput evaluations are reported separately in
Appendix~\ref{app:complete_throughput} and
Table~\ref{tab:eagle3_throughput}.

\FloatBarrier
\section{Complete AL and Throughput Results}
\label{app:complete_throughput}
\label{app:additional_workloads}
The main-text speedup figure emphasizes the effect of preserving
acceptance during draft quantization. This appendix supplies its absolute
measurements: a compact throughput summary followed by the complete
per-dataset AL and TPS tables. The matched-objective inference is examined
separately in Appendix~\ref{app:qsd_tv_comparison}; backend changes are
isolated in Appendix~\ref{app:splitk_update}.

\subsection{Throughput Summary}
\label{app:throughput_summary}
Table~\ref{tab:tps_main_summary} averages the six dataset-level
throughputs with equal weight within each architecture, decoding mode,
and batch size. These are arithmetic means, not pooled token counts
divided by pooled elapsed time.
\begin{table}[!htbp]
\centering
\caption{Macro-average throughput (tokens/s) over MT-Bench, GSM8K, HumanEval, ShareGPT, MATH-500, and MBPP. Each cell is the unweighted arithmetic mean of the six dataset rates at the indicated batch size. W4A16 GPTQ uses Marlin.}
\label{tab:tps_main_summary}
\footnotesize
\setlength{\tabcolsep}{3pt}
\renewcommand{\arraystretch}{0.9}
\begin{tabularx}{\linewidth}{@{}l*{5}{>{\raggedleft\arraybackslash}X}@{}}
\toprule
Method & B1 & B2 & B4 & B8 & B16 \\
\midrule
\multicolumn{6}{@{}l}{\textbf{DFlash --- Greedy ($T=0$)}} \\
16-bit draft & 401.0 & 745.7 & 1281.5 & 2043.0 & 2846.0 \\
Aligned PTQ & 476.0 & 882.5 & 1443.8 & 2158.3 & 2898.8 \\
Range-only & 509.2 & 942.0 & 1534.2 & 2285.5 & 3056.7 \\
W4A16 GPTQ & 522.8 & 936.3 & 1483.3 & 2110.7 & 2745.8 \\
FLASHLight-TV & 542.5 & 1000.5 & 1627.5 & 2423.7 & 3245.7 \\
\textbf{FLASHLight-QSD} & 546.3 & 1009.7 & 1640.7 & 2448.7 & 3271.3 \\
\midrule
\multicolumn{6}{@{}l}{\textbf{DFlash --- Stochastic sampling ($T=1$)}} \\
16-bit draft & 228.2 & 419.8 & 730.8 & 1157.3 & 1564.8 \\
Aligned PTQ & 280.2 & 509.8 & 849.7 & 1265.3 & 1633.0 \\
Range-only & 288.8 & 524.5 & 867.8 & 1296.2 & 1664.7 \\
W4A16 GPTQ & 293.8 & 519.0 & 839.3 & 1200.5 & 1496.2 \\
FLASHLight-TV & 302.0 & 546.2 & 904.2 & 1352.5 & 1746.8 \\
\textbf{FLASHLight-QSD} & 309.3 & 563.8 & 932.8 & 1399.3 & 1802.8 \\
\midrule
\multicolumn{6}{@{}l}{\textbf{DSpark --- Greedy ($T=0$)}} \\
16-bit draft & 596.3 & 1164.5 & 2072.7 & 3289.0 & 4793.7 \\
Aligned PTQ & 670.2 & 1250.3 & 2230.8 & 3342.8 & 4538.3 \\
Range-only & 762.8 & 1423.0 & 2513.3 & 3777.5 & 5129.5 \\
W4A16 GPTQ & 798.0 & 1477.3 & 2523.0 & 3687.7 & 4827.3 \\
FLASHLight-TV & 811.7 & 1511.7 & 2669.2 & 3981.7 & 5372.3 \\
\textbf{FLASHLight-QSD} & 815.3 & 1519.3 & 2686.5 & 4014.3 & 5427.0 \\
\midrule
\multicolumn{6}{@{}l}{\textbf{DSpark --- Stochastic sampling ($T=1$)}} \\
16-bit draft & 390.2 & 554.2 & 1019.0 & 1716.8 & 2590.2 \\
Aligned PTQ & 450.7 & 585.5 & 1081.2 & 1755.2 & 2520.3 \\
Range-only & 489.3 & 635.0 & 1173.0 & 1889.8 & 2686.0 \\
W4A16 GPTQ & 509.7 & 664.0 & 1192.8 & 1883.3 & 2638.3 \\
FLASHLight-TV & 514.8 & 669.2 & 1234.0 & 1993.3 & 2836.8 \\
\textbf{FLASHLight-QSD} & 531.2 & 690.8 & 1275.3 & 2059.5 & 2939.2 \\
\bottomrule
\end{tabularx}
\end{table}

\subsection{Per-Dataset Measurements}
\label{app:batch_level_results}
The following tables give all six methods for every architecture,
decoding mode, and dataset. AL is evaluated at B1 with up to 1024
new tokens; TPS is reported at all five batch sizes. The 16-bit draft reference uses the same W4A4 target, W4A16 GPTQ uses Marlin,
and the W4A4 arms share the optimized native INT4 backend.
This presentation separates absolute measurements from the paired
five-training-seed AL intervals in Table~\ref{tab:al_seed_ci}.
\begin{table}[!htbp]
\centering
\caption{DFlash, Greedy ($T=0$). AL@1024 is reported at batch size one; B1--B16 report throughput in tokens/s. W4A16 GPTQ uses Marlin.}
\label{tab:tps_full_dflash_greedy}
\label{tab:new_dflash_math500_greedy}
\label{tab:new_dflash_mbpp_greedy}
\small
\setlength{\tabcolsep}{3pt}
\renewcommand{\arraystretch}{1.08}
\begin{tabularx}{\linewidth}{@{}p{0.61in}l*{6}{>{\raggedleft\arraybackslash}X}@{}}
\toprule
Dataset & Method & \shortstack{AL\\@1024} & B1 & B2 & B4 & B8 & B16 \\
\midrule
\multirow{6}{0.61in}{\raggedright MT-Bench} & 16-bit draft & 3.861 & 350.0 & 644.0 & 1086.0 & 1722.0 & 2306.0 \\
 & Aligned PTQ & 3.423 & 425.0 & 780.0 & 1248.0 & 1863.0 & 2380.0 \\
 & Range-only & 3.624 & 447.0 & 819.0 & 1299.0 & 1956.0 & 2500.0 \\
 & W4A16 GPTQ & 3.793 & 454.0 & 807.0 & 1252.0 & 1783.0 & 2221.0 \\
 & FLASHLight-TV & 3.832 & 468.0 & 855.0 & 1370.0 & 2040.0 & 2582.0 \\
 & \textbf{FLASHLight-QSD} & 3.845 & 470.0 & 860.0 & 1375.0 & 2049.0 & 2596.0 \\
\midrule
\multirow{6}{0.61in}{\raggedright GSM8K} & 16-bit draft & 4.187 & 401.0 & 758.0 & 1311.0 & 2133.0 & 3041.0 \\
 & Aligned PTQ & 3.669 & 480.0 & 902.0 & 1481.0 & 2266.0 & 3129.0 \\
 & Range-only & 3.931 & 509.0 & 959.0 & 1573.0 & 2393.0 & 3297.0 \\
 & W4A16 GPTQ & 4.142 & 526.0 & 953.0 & 1518.0 & 2213.0 & 2951.0 \\
 & FLASHLight-TV & 4.256 & 556.0 & 1039.0 & 1696.0 & 2581.0 & 3550.0 \\
 & \textbf{FLASHLight-QSD} & 4.308 & 563.0 & 1051.0 & 1714.0 & 2607.0 & 3570.0 \\
\midrule
\multirow{6}{0.61in}{\raggedright Human\newline Eval} & 16-bit draft & 5.061 & 487.0 & 876.0 & 1485.0 & 2311.0 & 3137.0 \\
 & Aligned PTQ & 4.286 & 558.0 & 1002.0 & 1621.0 & 2356.0 & 3098.0 \\
 & Range-only & 4.708 & 608.0 & 1088.0 & 1751.0 & 2532.0 & 3284.0 \\
 & W4A16 GPTQ & 5.012 & 631.0 & 1097.0 & 1714.0 & 2380.0 & 3019.0 \\
 & FLASHLight-TV & 4.962 & 644.0 & 1149.0 & 1841.0 & 2669.0 & 3474.0 \\
 & \textbf{FLASHLight-QSD} & 5.001 & 651.0 & 1160.0 & 1856.0 & 2694.0 & 3503.0 \\
\midrule
\multirow{6}{0.61in}{\raggedright ShareGPT} & 16-bit draft & 3.906 & 340.0 & 632.0 & 1094.0 & 1718.0 & 2367.0 \\
 & Aligned PTQ & 3.475 & 417.0 & 771.0 & 1273.0 & 1862.0 & 2481.0 \\
 & Range-only & 3.683 & 437.0 & 808.0 & 1329.0 & 1947.0 & 2566.0 \\
 & W4A16 GPTQ & 3.850 & 444.0 & 800.0 & 1278.0 & 1771.0 & 2274.0 \\
 & FLASHLight-TV & 3.854 & 459.0 & 848.0 & 1389.0 & 2039.0 & 2694.0 \\
 & \textbf{FLASHLight-QSD} & 3.886 & 459.0 & 854.0 & 1400.0 & 2055.0 & 2713.0 \\
\midrule
\multirow{6}{0.61in}{\raggedright MATH-500} & 16-bit draft & 4.657 & 367.0 & 695.0 & 1197.0 & 1986.0 & 2809.0 \\
 & Aligned PTQ & 3.797 & 427.0 & 803.0 & 1318.0 & 2029.0 & 2783.0 \\
 & Range-only & 4.338 & 470.0 & 881.0 & 1439.0 & 2231.0 & 3074.0 \\
 & W4A16 GPTQ & 4.587 & 478.0 & 869.0 & 1388.0 & 2052.0 & 2718.0 \\
 & FLASHLight-TV & 4.637 & 503.0 & 944.0 & 1544.0 & 2384.0 & 3265.0 \\
 & \textbf{FLASHLight-QSD} & 4.679 & 505.0 & 948.0 & 1546.0 & 2399.0 & 3298.0 \\
\midrule
\multirow{6}{0.61in}{\raggedright MBPP} & 16-bit draft & 4.831 & 461.0 & 869.0 & 1516.0 & 2388.0 & 3416.0 \\
 & Aligned PTQ & 4.234 & 549.0 & 1037.0 & 1722.0 & 2574.0 & 3522.0 \\
 & Range-only & 4.534 & 584.0 & 1097.0 & 1814.0 & 2654.0 & 3619.0 \\
 & W4A16 GPTQ & 4.777 & 604.0 & 1092.0 & 1750.0 & 2465.0 & 3292.0 \\
 & FLASHLight-TV & 4.820 & 625.0 & 1168.0 & 1925.0 & 2829.0 & 3909.0 \\
 & \textbf{FLASHLight-QSD} & 4.844 & 630.0 & 1185.0 & 1953.0 & 2888.0 & 3948.0 \\
\bottomrule
\end{tabularx}
\end{table}

\begin{table}[!htbp]
\centering
\caption{DFlash, Stochastic sampling ($T=1$). AL@1024 is reported at batch size one; B1--B16 report throughput in tokens/s. W4A16 GPTQ uses Marlin.}
\label{tab:tps_full_dflash_sampling}
\label{tab:new_dflash_math500_sampling}
\label{tab:new_dflash_mbpp_sampling}
\small
\setlength{\tabcolsep}{3pt}
\renewcommand{\arraystretch}{1.08}
\begin{tabularx}{\linewidth}{@{}p{0.61in}l*{6}{>{\raggedleft\arraybackslash}X}@{}}
\toprule
Dataset & Method & \shortstack{AL\\@1024} & B1 & B2 & B4 & B8 & B16 \\
\midrule
\multirow{6}{0.61in}{\raggedright MT-Bench} & 16-bit draft & 1.797 & 199.0 & 359.0 & 611.0 & 951.0 & 1308.0 \\
 & Aligned PTQ & 1.691 & 247.0 & 441.0 & 725.0 & 1052.0 & 1339.0 \\
 & Range-only & 1.700 & 250.0 & 445.0 & 728.0 & 1079.0 & 1348.0 \\
 & W4A16 GPTQ & 1.799 & 251.0 & 442.0 & 706.0 & 991.0 & 1211.0 \\
 & FLASHLight-TV & 1.722 & 257.0 & 457.0 & 750.0 & 1104.0 & 1392.0 \\
 & \textbf{FLASHLight-QSD} & 1.747 & 261.0 & 469.0 & 767.0 & 1147.0 & 1426.0 \\
\midrule
\multirow{6}{0.61in}{\raggedright GSM8K} & 16-bit draft & 2.028 & 219.0 & 402.0 & 711.0 & 1140.0 & 1571.0 \\
 & Aligned PTQ & 1.892 & 269.0 & 493.0 & 824.0 & 1266.0 & 1690.0 \\
 & Range-only & 1.929 & 279.0 & 509.0 & 851.0 & 1293.0 & 1727.0 \\
 & W4A16 GPTQ & 2.015 & 280.0 & 496.0 & 809.0 & 1174.0 & 1541.0 \\
 & FLASHLight-TV & 1.978 & 288.0 & 522.0 & 876.0 & 1343.0 & 1788.0 \\
 & \textbf{FLASHLight-QSD} & 2.033 & 291.0 & 533.0 & 893.0 & 1373.0 & 1812.0 \\
\midrule
\multirow{6}{0.61in}{\raggedright Human\newline Eval} & 16-bit draft & 2.545 & 283.0 & 524.0 & 902.0 & 1407.0 & 1852.0 \\
 & Aligned PTQ & 2.422 & 342.0 & 619.0 & 1026.0 & 1500.0 & 1933.0 \\
 & Range-only & 2.456 & 359.0 & 640.0 & 1053.0 & 1536.0 & 1946.0 \\
 & W4A16 GPTQ & 2.540 & 366.0 & 640.0 & 1033.0 & 1467.0 & 1843.0 \\
 & FLASHLight-TV & 2.610 & 382.0 & 681.0 & 1120.0 & 1625.0 & 2067.0 \\
 & \textbf{FLASHLight-QSD} & 2.740 & 391.0 & 711.0 & 1167.0 & 1708.0 & 2186.0 \\
\midrule
\multirow{6}{0.61in}{\raggedright ShareGPT} & 16-bit draft & 1.721 & 188.0 & 351.0 & 605.0 & 966.0 & 1293.0 \\
 & Aligned PTQ & 1.614 & 238.0 & 437.0 & 727.0 & 1083.0 & 1402.0 \\
 & Range-only & 1.633 & 241.0 & 439.0 & 726.0 & 1082.0 & 1411.0 \\
 & W4A16 GPTQ & 1.717 & 246.0 & 433.0 & 698.0 & 999.0 & 1231.0 \\
 & FLASHLight-TV & 1.657 & 246.0 & 450.0 & 744.0 & 1115.0 & 1448.0 \\
 & \textbf{FLASHLight-QSD} & 1.682 & 255.0 & 463.0 & 766.0 & 1140.0 & 1480.0 \\
\midrule
\multirow{6}{0.61in}{\raggedright MATH-500} & 16-bit draft & 2.003 & 210.0 & 387.0 & 680.0 & 1082.0 & 1505.0 \\
 & Aligned PTQ & 1.835 & 257.0 & 468.0 & 786.0 & 1195.0 & 1578.0 \\
 & Range-only & 1.889 & 264.0 & 486.0 & 814.0 & 1208.0 & 1571.0 \\
 & W4A16 GPTQ & 1.958 & 270.0 & 475.0 & 774.0 & 1106.0 & 1427.0 \\
 & FLASHLight-TV & 1.899 & 274.0 & 502.0 & 838.0 & 1278.0 & 1643.0 \\
 & \textbf{FLASHLight-QSD} & 1.962 & 283.0 & 516.0 & 860.0 & 1311.0 & 1700.0 \\
\midrule
\multirow{6}{0.61in}{\raggedright MBPP} & 16-bit draft & 2.457 & 270.0 & 496.0 & 876.0 & 1398.0 & 1860.0 \\
 & Aligned PTQ & 2.301 & 328.0 & 601.0 & 1010.0 & 1496.0 & 1856.0 \\
 & Range-only & 2.371 & 340.0 & 628.0 & 1035.0 & 1579.0 & 1985.0 \\
 & W4A16 GPTQ & 2.479 & 350.0 & 628.0 & 1016.0 & 1466.0 & 1724.0 \\
 & FLASHLight-TV & 2.441 & 365.0 & 665.0 & 1097.0 & 1650.0 & 2143.0 \\
 & \textbf{FLASHLight-QSD} & 2.492 & 375.0 & 691.0 & 1144.0 & 1717.0 & 2213.0 \\
\bottomrule
\end{tabularx}
\end{table}

\begin{table}[!htbp]
\centering
\caption{DSpark, Greedy ($T=0$). AL@1024 is reported at batch size one; B1--B16 report throughput in tokens/s. W4A16 GPTQ uses Marlin.}
\label{tab:tps_full_dspark_greedy}
\label{tab:new_dspark_math500_greedy}
\label{tab:new_dspark_mbpp_greedy}
\small
\setlength{\tabcolsep}{3pt}
\renewcommand{\arraystretch}{1.08}
\begin{tabularx}{\linewidth}{@{}p{0.61in}l*{6}{>{\raggedleft\arraybackslash}X}@{}}
\toprule
Dataset & Method & \shortstack{AL\\@1024} & B1 & B2 & B4 & B8 & B16 \\
\midrule
\multirow{6}{0.61in}{\raggedright MT-Bench} & 16-bit draft & 4.866 & 512.0 & 991.0 & 1717.0 & 2703.0 & 3827.0 \\
 & Aligned PTQ & 3.836 & 562.0 & 1035.0 & 1830.0 & 2687.0 & 3533.0 \\
 & Range-only & 4.525 & 650.0 & 1201.0 & 2039.0 & 3069.0 & 4037.0 \\
 & W4A16 GPTQ & 4.824 & 680.0 & 1239.0 & 2085.0 & 3009.0 & 3853.0 \\
 & FLASHLight-TV & 4.757 & 689.0 & 1262.0 & 2187.0 & 3226.0 & 4309.0 \\
 & \textbf{FLASHLight-QSD} & 4.760 & 691.0 & 1267.0 & 2191.0 & 3235.0 & 4310.0 \\
\midrule
\multirow{6}{0.61in}{\raggedright GSM8K} & 16-bit draft & 5.041 & 674.0 & 1322.0 & 2378.0 & 3798.0 & 5678.0 \\
 & Aligned PTQ & 4.106 & 770.0 & 1440.0 & 2585.0 & 3931.0 & 5505.0 \\
 & Range-only & 4.704 & 873.0 & 1629.0 & 2909.0 & 4403.0 & 6137.0 \\
 & W4A16 GPTQ & 5.014 & 905.0 & 1678.0 & 2895.0 & 4270.0 & 5756.0 \\
 & FLASHLight-TV & 5.011 & 930.0 & 1735.0 & 3091.0 & 4665.0 & 6469.0 \\
 & \textbf{FLASHLight-QSD} & 5.055 & 939.0 & 1752.0 & 3118.0 & 4695.0 & 6507.0 \\
\midrule
\multirow{6}{0.61in}{\raggedright Human\newline Eval} & 16-bit draft & 4.813 & 636.0 & 1244.0 & 2226.0 & 3485.0 & 5147.0 \\
 & Aligned PTQ & 3.817 & 685.0 & 1280.0 & 2297.0 & 3408.0 & 4750.0 \\
 & Range-only & 4.486 & 806.0 & 1505.0 & 2674.0 & 3964.0 & 5467.0 \\
 & W4A16 GPTQ & 4.778 & 845.0 & 1566.0 & 2692.0 & 3891.0 & 5190.0 \\
 & FLASHLight-TV & 4.736 & 854.0 & 1592.0 & 2824.0 & 4172.0 & 5739.0 \\
 & \textbf{FLASHLight-QSD} & 4.777 & 856.0 & 1594.0 & 2836.0 & 4185.0 & 5750.0 \\
\midrule
\multirow{6}{0.61in}{\raggedright ShareGPT} & 16-bit draft & 4.635 & 470.0 & 920.0 & 1652.0 & 2627.0 & 3879.0 \\
 & Aligned PTQ & 3.610 & 519.0 & 972.0 & 1739.0 & 2615.0 & 3636.0 \\
 & Range-only & 4.311 & 599.0 & 1120.0 & 1993.0 & 2997.0 & 4107.0 \\
 & W4A16 GPTQ & 4.598 & 631.0 & 1172.0 & 2015.0 & 2954.0 & 3924.0 \\
 & FLASHLight-TV & 4.545 & 638.0 & 1193.0 & 2118.0 & 3198.0 & 4384.0 \\
 & \textbf{FLASHLight-QSD} & 4.563 & 639.0 & 1194.0 & 2120.0 & 3205.0 & 4384.0 \\
\midrule
\multirow{6}{0.61in}{\raggedright MATH-500} & 16-bit draft & 5.115 & 633.0 & 1231.0 & 2209.0 & 3517.0 & 5139.0 \\
 & Aligned PTQ & 4.181 & 745.0 & 1382.0 & 2494.0 & 3735.0 & 5088.0 \\
 & Range-only & 4.797 & 815.0 & 1519.0 & 2713.0 & 4038.0 & 5490.0 \\
 & W4A16 GPTQ & 5.086 & 849.0 & 1573.0 & 2703.0 & 3946.0 & 5195.0 \\
 & FLASHLight-TV & 5.081 & 869.0 & 1619.0 & 2899.0 & 4300.0 & 5777.0 \\
 & \textbf{FLASHLight-QSD} & 5.109 & 874.0 & 1630.0 & 2915.0 & 4368.0 & 5886.0 \\
\midrule
\multirow{6}{0.61in}{\raggedright MBPP} & 16-bit draft & 4.626 & 653.0 & 1279.0 & 2254.0 & 3604.0 & 5092.0 \\
 & Aligned PTQ & 3.724 & 740.0 & 1393.0 & 2440.0 & 3681.0 & 4718.0 \\
 & Range-only & 4.233 & 834.0 & 1564.0 & 2752.0 & 4194.0 & 5539.0 \\
 & W4A16 GPTQ & 4.575 & 878.0 & 1636.0 & 2748.0 & 4056.0 & 5046.0 \\
 & FLASHLight-TV & 4.533 & 890.0 & 1669.0 & 2896.0 & 4329.0 & 5556.0 \\
 & \textbf{FLASHLight-QSD} & 4.550 & 893.0 & 1679.0 & 2939.0 & 4398.0 & 5725.0 \\
\bottomrule
\end{tabularx}
\end{table}

\begin{table}[!htbp]
\centering
\caption{DSpark, Stochastic sampling ($T=1$). AL@1024 is reported at batch size one; B1--B16 report throughput in tokens/s. W4A16 GPTQ uses Marlin.}
\label{tab:tps_full_dspark_sampling}
\label{tab:new_dspark_math500_sampling}
\label{tab:new_dspark_mbpp_sampling}
\small
\setlength{\tabcolsep}{3pt}
\renewcommand{\arraystretch}{1.08}
\begin{tabularx}{\linewidth}{@{}p{0.61in}l*{6}{>{\raggedleft\arraybackslash}X}@{}}
\toprule
Dataset & Method & \shortstack{AL\\@1024} & B1 & B2 & B4 & B8 & B16 \\
\midrule
\multirow{6}{0.61in}{\raggedright MT-Bench} & 16-bit draft & 1.843 & 299.0 & 422.0 & 768.0 & 1279.0 & 1857.0 \\
 & Aligned PTQ & 1.670 & 353.0 & 458.0 & 835.0 & 1334.0 & 1865.0 \\
 & Range-only & 1.729 & 370.0 & 480.0 & 874.0 & 1393.0 & 1936.0 \\
 & W4A16 GPTQ & 1.848 & 381.0 & 497.0 & 886.0 & 1381.0 & 1840.0 \\
 & FLASHLight-TV & 1.817 & 391.0 & 507.0 & 923.0 & 1466.0 & 2038.0 \\
 & \textbf{FLASHLight-QSD} & 1.864 & 400.0 & 520.0 & 950.0 & 1506.0 & 2094.0 \\
\midrule
\multirow{6}{0.61in}{\raggedright GSM8K} & 16-bit draft & 2.269 & 433.0 & 617.0 & 1121.0 & 1950.0 & 2933.0 \\
 & Aligned PTQ & 2.045 & 498.0 & 647.0 & 1203.0 & 1984.0 & 2918.0 \\
 & Range-only & 2.181 & 546.0 & 709.0 & 1317.0 & 2159.0 & 3167.0 \\
 & W4A16 GPTQ & 2.298 & 573.0 & 746.0 & 1318.0 & 2104.0 & 3049.0 \\
 & FLASHLight-TV & 2.262 & 576.0 & 747.0 & 1382.0 & 2265.0 & 3295.0 \\
 & \textbf{FLASHLight-QSD} & 2.334 & 595.0 & 773.0 & 1434.0 & 2349.0 & 3443.0 \\
\midrule
\multirow{6}{0.61in}{\raggedright Human\newline Eval} & 16-bit draft & 2.565 & 446.0 & 637.0 & 1180.0 & 1944.0 & 3022.0 \\
 & Aligned PTQ & 2.213 & 496.0 & 649.0 & 1204.0 & 1934.0 & 2811.0 \\
 & Range-only & 2.396 & 551.0 & 721.0 & 1335.0 & 2142.0 & 3066.0 \\
 & W4A16 GPTQ & 2.537 & 583.0 & 765.0 & 1379.0 & 2165.0 & 3046.0 \\
 & FLASHLight-TV & 2.493 & 585.0 & 764.0 & 1417.0 & 2271.0 & 3292.0 \\
 & \textbf{FLASHLight-QSD} & 2.567 & 602.0 & 787.0 & 1457.0 & 2337.0 & 3382.0 \\
\midrule
\multirow{6}{0.61in}{\raggedright ShareGPT} & 16-bit draft & 1.705 & 270.0 & 384.0 & 711.0 & 1199.0 & 1861.0 \\
 & Aligned PTQ & 1.524 & 328.0 & 426.0 & 785.0 & 1286.0 & 1851.0 \\
 & Range-only & 1.616 & 344.0 & 447.0 & 824.0 & 1337.0 & 1941.0 \\
 & W4A16 GPTQ & 1.691 & 352.0 & 458.0 & 839.0 & 1326.0 & 1892.0 \\
 & FLASHLight-TV & 1.667 & 367.0 & 478.0 & 884.0 & 1428.0 & 2049.0 \\
 & \textbf{FLASHLight-QSD} & 1.731 & 378.0 & 491.0 & 911.0 & 1474.0 & 2123.0 \\
\midrule
\multirow{6}{0.61in}{\raggedright MATH-500} & 16-bit draft & 2.321 & 437.0 & 621.0 & 1144.0 & 1931.0 & 2932.0 \\
 & Aligned PTQ & 2.114 & 514.0 & 670.0 & 1243.0 & 2022.0 & 2950.0 \\
 & Range-only & 2.224 & 551.0 & 716.0 & 1329.0 & 2152.0 & 3122.0 \\
 & W4A16 GPTQ & 2.312 & 573.0 & 747.0 & 1350.0 & 2150.0 & 3079.0 \\
 & FLASHLight-TV & 2.290 & 577.0 & 752.0 & 1391.0 & 2265.0 & 3283.0 \\
 & \textbf{FLASHLight-QSD} & 2.346 & 594.0 & 773.0 & 1430.0 & 2319.0 & 3355.0 \\
\midrule
\multirow{6}{0.61in}{\raggedright MBPP} & 16-bit draft & 2.284 & 456.0 & 644.0 & 1190.0 & 1998.0 & 2936.0 \\
 & Aligned PTQ & 2.054 & 515.0 & 663.0 & 1217.0 & 1971.0 & 2727.0 \\
 & Range-only & 2.112 & 574.0 & 737.0 & 1359.0 & 2156.0 & 2884.0 \\
 & W4A16 GPTQ & 2.297 & 596.0 & 771.0 & 1385.0 & 2174.0 & 2924.0 \\
 & FLASHLight-TV & 2.288 & 593.0 & 767.0 & 1407.0 & 2265.0 & 3064.0 \\
 & \textbf{FLASHLight-QSD} & 2.476 & 618.0 & 801.0 & 1470.0 & 2372.0 & 3238.0 \\
\bottomrule
\end{tabularx}
\end{table}

\FloatBarrier
\section{Ablations and Learning-Signal Controls}
\label{app:ablations}

We first separate the effects of range calibration and rotation
learning, then examine verifier supervision and the objective, and
finally test calibration order. This sequence distinguishes the value
of the full method from QSD's additional contribution over matched TV.
The three-training-seed four-dataset controls follow the data splits,
checkpoints, and reporting conventions in Appendix~\ref{app:setup}.
Evaluation uncertainty is reported as 95\% intervals from a paired
prompt-cluster bootstrap (10{,}000 resamples), with conversations as
clusters for MT-Bench and prompt stems for ShareGPT.
Their training-seed variability is reported separately using $t$ intervals
with 2 degrees of freedom over paired differences across the three seeds.
The five-training-seed objective comparison follows
Appendix~\ref{app:additional_protocol}.
\subsection{Component Ablation}
\label{sec:component_ablation}

Table~\ref{tab:component_ablation} reports the effects of applying source
scaling, clipping, and rotation optimization to Aligned PTQ, individually
or in combination.
Scaling and clipping use FLASHLight's $S^\star,c^\star$ for each
architecture.
DFlash and DSpark clip only the feature-projection input
($c^\star=0.7$ and $0.6$, respectively), whereas EAGLE-3 applies a shared
$c^\star=0.7$ to 8 A4 sites.
Range-only applies $S^\star,c^\star$ at the initial draft basis $R_{D,0}$
without further rotation optimization.
QSD rotation-only optimizes rotations with QSD at $S=I,c=1$ and evaluates
them under the same conditions, corresponding to the training stage of
rotation-first.
It is therefore a component ablation, not a FLASHLight checkpoint with
its range calibration removed.
Re-evaluating DFlash Aligned PTQ in the same harness reproduces the
outputs, cycle counts, and accepted prefixes of all 604 turns from the
run in Table~\ref{tab:al_ablation}.

\begin{table*}[!htbp]
\centering
\small
\setlength{\tabcolsep}{5pt}
\renewcommand{\arraystretch}{1.08}
\caption{Component ablation: Avg.\ AL (recovery relative to the
16-bit draft reference, \%).
Within each architecture, all rows use the same W4A4 target and evaluation
prompts as Tables~\ref{tab:al_ablation} and \ref{tab:eagle3_al}.
$S^\star,c^\star$ are the FLASHLight range settings for that architecture.
$^a$Mean over three training seeds; $^b$exploratory screening with seed 0 only.
The bottom two rows report per-seed Avg.\ AL differences for
FLASHLight $-$ Range-only and their mean with the seed $t$ interval
(2 degrees of freedom).
Bold marks the highest value among W4A4 draft configurations for each
architecture.}
\label{tab:component_ablation}
\resizebox{\textwidth}{!}{%
\begin{tabular}{lcccrrr}
\toprule
Configuration & $S$ & $c$ & Rotation learning & DFlash & EAGLE-3 & DSpark\\
\midrule
W4A4 target / 16-bit draft & -- & -- & -- & 4.257 (100.0) & 5.206 (100.0) & 4.878 (100.0)\\
\midrule
Aligned PTQ & $I$ & 1 & -- & 3.720 (87.4) & 4.342 (83.4) & 3.859 (79.1)\\
Scaling only & $S^\star$ & 1 & -- & 3.974 (93.4) & 4.540 (87.2) & 4.571 (93.7)\\
Clipping only & $I$ & $c^\star$ & -- & 3.813 (89.6) & 4.512 (86.7) & 4.266 (87.5)\\
Range-only & $S^\star$ & $c^\star$ & -- & 4.004 (94.1) & 4.862 (93.4) & 4.609 (94.5)\\
QSD rotation-only & $I$ & 1 & QSD at $S{=}I,c{=}1$ & 3.861 (90.7)$^a$ & 4.728 (90.8)$^b$ & 4.156 (85.2)$^b$\\
FLASHLight (range-first QSD) & $S^\star$ & $c^\star$ & QSD at $S^\star,c^\star$
& \textbf{4.158 (97.7)}$^a$ & \textbf{5.019 (96.4)}$^a$ & \textbf{4.742 (97.2)}$^a$\\
\midrule
FLASHLight $-$ Range-only, seed 0/1/2 & & & & $+0.142$/$+0.161$/$+0.160$ & $+0.191$/$+0.145$/$+0.137$ & $+0.141$/$+0.125$/$+0.133$\\
\quad Mean [seed $t$ interval] & & & & $+0.154$ $[+0.127,+0.181]$ & $+0.158$ $[+0.086,+0.229]$ & $+0.133$ $[+0.114,+0.153]$\\
\bottomrule
\end{tabular}%
}
\end{table*}

For all three architectures, AL point estimates increase from QSD
rotation-only to Range-only to FLASHLight.
Range-only closes 53\%, 60\%, and 74\% of the AL gap between Aligned PTQ
and the 16-bit draft reference on DFlash, EAGLE-3, and DSpark, respectively,
where the fraction closed is
$(\mathrm{AL}-\mathrm{AL}_{\mathrm{PTQ}})/(\mathrm{AL}_{\mathrm{REF}}-\mathrm{AL}_{\mathrm{PTQ}})$.
Optimizing rotations with QSD under the same calibrated range parameters increases these
fractions to 82\%, 78\%, and 87\%.

With the calibrated range parameters fixed, rotation optimization adds $+0.154$ AL on DFlash,
$+0.158$ on EAGLE-3, and $+0.133$ on DSpark.
The increment is positive for every seed in all three architectures,
and each seed $t$ interval excludes zero.
For DSpark, the 95\% paired prompt-cluster bootstrap interval
(10{,}000 resamples) for this increment is $[+0.120,+0.146]$.
FLASHLight's per-seed Avg.\ AL values are 4.750, 4.734, and 4.742
(mean $4.742$, across-seed standard deviation $0.008$).
For DFlash and DSpark, scaling alone yields most of the AL increase
achieved by Range-only (scaling only: 3.974 and 4.571; Range-only: 4.004
and 4.609).
For EAGLE-3, scaling and clipping yield similar improvements when applied
individually (4.540 and 4.512), while their combination reaches 4.862.

\subsection{Greedy Teacher and Representation Controls}
\label{app:original_understanding}
\vspace{-5pt}
\noindent\textbf{Why verifier guidance matters.}
Under matched training conditions with a TV objective, replacing the
16-bit-draft teacher with the deployed W4A4 verifier increases DFlash
Avg.\ AL from 4.085 to 4.135 (paired difference $+0.050$;
Table~\ref{tab:teacher_divergence}).
Only the teacher changes; the initial rotation, range, training prompts,
anchor normalization, and update budget are held fixed.
The corresponding teacher advantage is not observed with KL
(Appendix~\ref{sec:rotation_objective_comparison}).

\noindent\textbf{What the learned representation preserves.}
In the controlled DFlash probe (Section~\ref{sec:position_motivation}),
FLASHLight improves verifier agreement despite moving farther from the
16-bit draft outputs.
For mean-centered logits $\mathbf u$ of the 16-bit draft and $\mathbf w$
of each W4A4 configuration, logit distance is
$\|\mathbf w-\mathbf u\|_2/\|\mathbf u\|_2$.
Relative to Range-only, this distance, averaged over nine positions and
then equally across datasets, increases from 0.302 to 0.314.
At $d=9$, however, soft overlap over the full vocabulary
(Equation~\ref{eq:rotation_training_overlap}) increases from 0.174 to
0.198, top-1 agreement from 0.222 to 0.235, and the sign-flip rate falls
from 0.291 to 0.254 (Figure~\ref{fig:sameprefix_summary}).
These controls show that reconstructing the 16-bit draft is not the right
optimization target: verifier agreement can improve even as reconstruction
worsens.

\noindent\textbf{Other controls.}
With the same QSD objective, range-first yields a DFlash AL gain of
$+0.045$ over rotation-first, which optimizes rotations at $S=I,c=1$
before calibrating the range (Table~\ref{tab:rotation_order_contrasts}).
DSpark shows the same direction, but the difference is not established.
In matched DFlash comparisons, QSD also achieves higher AL than the matched anchor-normalized LK, KL, and CE
objectives, as well as TV/KL objectives that use the 16-bit draft rather than
the verifier as the teacher~\citep{samarin2026lklosses}.
Table~\ref{tab:matched_objectives} reports the complete matched-objective
greedy control, including its smaller QSD--TV difference. The stochastic comparison in
Appendix~\ref{app:qsd_tv_comparison} evaluates the same objective
distinction under full-distribution acceptance and shows additional AL
and TPS gains. Tables~\ref{tab:teacher_divergence} and
\ref{tab:rotation_order_contrasts} report the teacher and ordering
controls separately.

\subsection{QSD versus Matched Position-Wise TV}
\label{app:qsd_tv_comparison}
\label{sec:qsd_practical_value}
The matched position-wise baseline is
{
\begin{equation}
\mathcal L_{\mathrm{TV_{an}}}
=\frac{1}{N}\sum_{i\in\mathcal I_+}\frac{1}{K_i}
\sum_{d=1}^{K_i}(1-a_{i,d}).
\label{eq:matched_tv_main}
\end{equation}
}
Here ``an'' denotes anchor normalization. The baseline shares QSD's
verifier, anchors, normalization, range calibration, trainable rotations,
and training budget, so the comparison isolates the objective's prefix
coupling.

\noindent\textbf{Why compare both acceptance rules?}
Standard stochastic speculative sampling has expected single-token
acceptance $1-\operatorname{TV}(p,q)$ at a common context
\citep{leviathan2023fast,flashlight_zhou2024distillspec}.
Matched TV therefore directly optimizes this local acceptance signal;
the QSD comparison tests the added value of coupling these signals
over prefixes. Greedy verification tests top-1 agreement instead, so
probability changes can affect the two criteria differently.
Mode-dependent benefits of acceptance-oriented training are also
reported by \citet{samarin2026lklosses}; that work compares its hybrid
acceptance objective with KL, whereas our control directly compares
QSD with position-wise TV in the same W4A4 rotation-learning setup.

\noindent\textbf{Acceptance and throughput.}
The comparison covers both decoding modes on all six datasets, with
five training seeds per objective. Mean QSD--TV AL improvements
are positive in all 12 settings under each mode. Sampling gains
range from 1.44 to 8.21\%, compared with 0.05--1.21\% under greedy
decoding, and are larger in all 12 matched architecture--dataset
settings (Table~\ref{tab:al_seed_ci}). The individual intervals
quantify uncertainty in each setting: DFlash/MATH-500 sampling gives
$+3.44\%$ $[+0.40,+6.48]$, whereas DFlash/MT-Bench gives
$+1.44\%$ $[-0.85,+3.73]$. All dataset-level means and intervals are
reported together below. This result identifies where prefix coupling contributes
most clearly beyond position-wise acceptance optimization.
The reported TPS improves by 1.0--5.8\% in all 60 sampling
architecture--dataset--batch conditions
(Appendix~\ref{app:complete_throughput}).

\begin{figure}[!htbp]
\centering
\includegraphics[width=\linewidth]{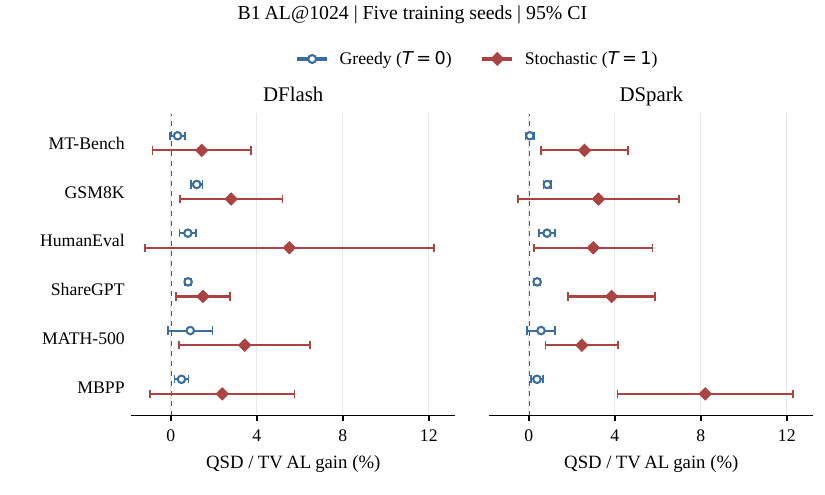}
\caption{Relative AL improvement of FLASHLight-QSD over matched
FLASHLight-TV at B1 with up to 1024 new tokens. Points show the
mean paired relative gain across five training seeds; bars show
individual 95\% confidence intervals. Greedy and stochastic
results are paired by architecture and dataset; these are AL, not TPS,
intervals.}
\label{fig:qsd_tv_seed_al}
\end{figure}

\subsection{Matched AL Values and Training-Seed Intervals}
\label{app:matched_al_intervals}
Table~\ref{tab:sampl_al} reports the aggregate AL values for both
objectives. Table~\ref{tab:al_seed_ci} reports mean paired relative
gains and uncertainty across the five training seeds. The two
summaries are distinct: a mean of ratios need not equal a ratio of
means, and no confidence interval is reconstructed from rounded AL.
\begin{table}[!htbp]
\centering
\caption{Matched FLASHLight-TV and FLASHLight-QSD accepted length (AL@1024, batch size one) across six datasets. TV and QSD denote objectives within the same FLASHLight setup. The corresponding seed-level relative-gain intervals are reported separately in Table~\ref{tab:al_seed_ci}.}
\label{tab:sampl_al}
\small
\setlength{\tabcolsep}{3pt}
\renewcommand{\arraystretch}{1.08}
\begin{tabularx}{\linewidth}{@{}l*{4}{>{\centering\arraybackslash}X}@{}}
\toprule
Dataset & \multicolumn{2}{c}{Greedy ($T=0$)} & \multicolumn{2}{c}{Sampling ($T=1$)} \\
\cmidrule(lr){2-3}\cmidrule(l){4-5}
 & TV & QSD & TV & QSD \\
\midrule
\multicolumn{5}{@{}l}{\textbf{DFlash}} \\
MT-Bench & 3.832 & 3.845 & 1.722 & 1.747 \\
GSM8K & 4.256 & 4.308 & 1.978 & 2.033 \\
HumanEval & 4.962 & 5.001 & 2.610 & 2.740 \\
ShareGPT & 3.854 & 3.886 & 1.657 & 1.682 \\
MATH-500 & 4.637 & 4.679 & 1.899 & 1.962 \\
MBPP & 4.820 & 4.844 & 2.441 & 2.492 \\
\midrule
\multicolumn{5}{@{}l}{\textbf{DSpark}} \\
MT-Bench & 4.757 & 4.760 & 1.817 & 1.864 \\
GSM8K & 5.011 & 5.055 & 2.262 & 2.334 \\
HumanEval & 4.736 & 4.777 & 2.493 & 2.567 \\
ShareGPT & 4.545 & 4.563 & 1.667 & 1.731 \\
MATH-500 & 5.081 & 5.109 & 2.290 & 2.346 \\
MBPP & 4.533 & 4.550 & 2.288 & 2.476 \\
\bottomrule
\end{tabularx}
\end{table}

\begin{table}[!htbp]
\centering
\caption{Mean paired relative AL gain of FLASHLight-QSD over FLASHLight-TV ($100(\mathrm{AL}_{\mathrm{QSD}}/\mathrm{AL}_{\mathrm{TV}}-1)$, in \%) and individual 95\% confidence intervals over five training seeds. This table concerns AL@1024 at batch size one (B1), not TPS. Seed-level relative-gain means need not equal the ratios of rounded aggregate AL values in Table~\ref{tab:sampl_al}.}
\label{tab:al_seed_ci}
\small
\setlength{\tabcolsep}{3pt}
\renewcommand{\arraystretch}{1.08}
\begin{tabularx}{\linewidth}{@{}l*{2}{>{\centering\arraybackslash}X}@{}}
\toprule
Dataset & Greedy ($T=0$) & Sampling ($T=1$) \\
\midrule
\multicolumn{3}{@{}l}{\textbf{DFlash}} \\
MT-Bench & $+0.32\;[-0.04,\,+0.68]$ & $+1.44\;[-0.85,\,+3.73]$ \\
GSM8K & $+1.21\;[+0.94,\,+1.48]$ & $+2.81\;[+0.42,\,+5.20]$ \\
HumanEval & $+0.80\;[+0.41,\,+1.19]$ & $+5.52\;[-1.20,\,+12.24]$ \\
ShareGPT & $+0.81\;[+0.66,\,+0.96]$ & $+1.50\;[+0.25,\,+2.75]$ \\
MATH-500 & $+0.91\;[-0.12,\,+1.94]$ & $+3.44\;[+0.40,\,+6.48]$ \\
MBPP & $+0.50\;[+0.18,\,+0.82]$ & $+2.40\;[-0.95,\,+5.75]$ \\
\midrule
\multicolumn{3}{@{}l}{\textbf{DSpark}} \\
MT-Bench & $+0.05\;[-0.15,\,+0.25]$ & $+2.59\;[+0.58,\,+4.60]$ \\
GSM8K & $+0.86\;[+0.68,\,+1.04]$ & $+3.24\;[-0.50,\,+6.98]$ \\
HumanEval & $+0.85\;[+0.48,\,+1.22]$ & $+3.00\;[+0.25,\,+5.75]$ \\
ShareGPT & $+0.39\;[+0.23,\,+0.55]$ & $+3.85\;[+1.84,\,+5.86]$ \\
MATH-500 & $+0.57\;[-0.08,\,+1.22]$ & $+2.47\;[+0.78,\,+4.16]$ \\
MBPP & $+0.38\;[+0.11,\,+0.65]$ & $+8.21\;[+4.12,\,+12.30]$ \\
\bottomrule
\end{tabularx}
\end{table}

\subsection{Effect of the Rotation Learning Signal}
\label{sec:rotation_objective_comparison}

To compare learning signals without changing the range or training
conditions, we fix the range-first setup on DFlash and vary only the
rotation-learning objective.
All configurations use the same initial basis $R_{D,0}$, source scales
$S^\star$, feature-projection clipping $c^\star=0.7$, training rows and
anchors within each seed, and 400 Adam updates at a learning rate of
$2\times10^{-3}$.
The matched objectives are normalized per anchor, giving valid anchors
equal weight as in QSD.
LK$_{\mathrm{an}}$ ($\gamma=0.8$, 1), TV$_{\mathrm{an}}$,
KL$_{\mathrm{an}}$, and CE$_{\mathrm{an}}$, together with
DTV$_{\mathrm{an}}$ and DKL$_{\mathrm{an}}$, which use the 16-bit draft
distribution $q^{16}$ as teacher, are defined in
Equation~\ref{eq:app_anchor_normalized_objective} of
Appendix~\ref{app:comparison_objectives}.
Overlap and KL are computed over the full vocabulary without
renormalization.
TV$_{\mathrm{an}}$ uses the same anchor weighting and position-wise
overlaps as QSD, but without prefix coupling.
DTV$_{\mathrm{an}}$ and DKL$_{\mathrm{an}}$ use the draft
distribution, rather than verifier distributions or greedy-token labels,
as their supervision target.
Pooled LK ($\gamma=0.8$) from
Equation~\ref{eq:app_masked_depth_loss}, which lacks per-anchor
normalization, is included as a reference row.
LK objectives are used only for comparison, not as FLASHLight's
training objective.

\begin{table*}[!htbp]
\centering
\scriptsize
\setlength{\tabcolsep}{4pt}
\renewcommand{\arraystretch}{1.08}
\caption{Matched objective comparison on DFlash (range-first).
The teacher is the W4A4 verifier distribution ($p$), the verifier's greedy
token ($y$), or the 16-bit draft distribution ($q^{16}$).
$\Delta$ is the three-seed mean of the paired Avg.\ AL difference
(comparison objective minus QSD); intervals are seed $t$ intervals
(2 degrees of freedom), and $n_{>}$ counts seeds with higher AL than QSD.
$S_9$ is the fraction of cycles accepting all 9 draft tokens among those
whose verification horizon is not truncated by EOS or the generation
limit; $\bar A_{7:9}$ is the mean of $\widehat A_7$--$\widehat A_9$.
Both are three-seed means of dataset-macro averages.
Train reports mean training time per run on a single RTX 4090.
Pooled LK is a reference row with different anchor normalization.
Bold marks the maximum in the Mean, Recovery, $S_9$, and $\bar A_{7:9}$
columns.}
\label{tab:matched_objectives}
\resizebox{\textwidth}{!}{%
\begin{tabular}{llrrrrrrlcrrr}
\toprule
Objective & Teacher & Seed 0 & Seed 1 & Seed 2 & Mean & Recovery (\%) & $\Delta$ vs.\ QSD & Seed $t$ interval & $n_{>}$ & $S_9$ & $\bar A_{7:9}$ & Train (min)\\
\midrule
QSD & $p$ & 4.146 & 4.165 & 4.164 & \textbf{4.158} & \textbf{97.7} & -- & -- & -- & \textbf{.089} & .731 & 37.4\\
TV$_{\mathrm{an}}$ & $p$ & 4.132 & 4.127 & 4.147 & 4.135 & 97.1 & $-0.023$ & $[-0.055,+0.009]$ & 0/3 & .088 & \textbf{.733} & 37.4\\
LK$_{\mathrm{an}}$, $\gamma=1$ & $p$ & 4.100 & 4.125 & 4.096 & 4.107 & 96.5 & $-0.051$ & $[-0.088,-0.014]$ & 0/3 & .083 & .722 & 37.4\\
LK$_{\mathrm{an}}$, $\gamma=0.8$ & $p$ & 4.099 & 4.117 & 4.088 & 4.101 & 96.3 & $-0.057$ & $[-0.099,-0.016]$ & 0/3 & .082 & .722 & 37.6\\
KL$_{\mathrm{an}}$ & $p$ & 4.074 & 4.083 & 4.069 & 4.075 & 95.7 & $-0.083$ & $[-0.111,-0.055]$ & 0/3 & .080 & .717 & 37.4\\
CE$_{\mathrm{an}}$ & $y$ & 3.991 & 4.065 & 4.085 & 4.047 & 95.1 & $-0.111$ & $[-0.208,-0.014]$ & 0/3 & .076 & .712 & 37.4\\
DTV$_{\mathrm{an}}$ & $q^{16}$ & 4.090 & 4.082 & 4.082 & 4.085 & 96.0 & $-0.073$ & $[-0.112,-0.035]$ & 0/3 & .081 & .719 & 40.1\\
DKL$_{\mathrm{an}}$ & $q^{16}$ & 4.086 & 4.063 & 4.065 & 4.071 & 95.6 & $-0.087$ & $[-0.146,-0.028]$ & 0/3 & .079 & .715 & 40.2\\
\midrule
Pooled LK, $\gamma=0.8$ (reference) & $p$ & 4.119 & 4.121 & 4.068 & 4.102 & 96.4 & $-0.056$ & $[-0.145,+0.033]$ & 0/3 & .080 & .717 & 37.4\\
\bottomrule
\end{tabular}%
}
\end{table*}

QSD achieves the highest mean AL in the matched comparison
(Table~\ref{tab:matched_objectives}).
LK$_{\mathrm{an}}$ ($\gamma=0.8$, 1), KL$_{\mathrm{an}}$,
CE$_{\mathrm{an}}$, and both 16-bit-draft-teacher objectives yield lower
AL than QSD in all three seeds, with seed $t$ intervals excluding zero.
TV$_{\mathrm{an}}$, which averages individual overlaps without prefix
coupling, also yields lower AL in every seed, but its difference from
QSD ($-0.023$) is not statistically resolved
(Table~\ref{tab:matched_objectives}).

The TV$_{\mathrm{an}}$ minus LK$_{\mathrm{an}}$ ($\gamma=0.8$)
difference of $+0.034$ ($[-0.026,+0.095]$) is likewise not resolved with
three seeds.
At the level of point estimates, this contrast accounts for about 60\%
of the difference between QSD and LK$_{\mathrm{an}}$.
These greedy controls and the stochastic comparison in
Appendix~\ref{app:qsd_tv_comparison} evaluate different acceptance rules.
The latter isolates prefix coupling under full-distribution verification:
QSD improves AL and throughput over TV with the same verifier
supervision and inference backend.

On DFlash, the observed difference due to anchor normalization is small:
LK$_{\mathrm{an}}$ ($\gamma=0.8$) minus pooled LK is $-0.002$
(bootstrap interval $[-0.010,+0.008]$; seed $t$ interval
$[-0.051,+0.048]$).
The additional teacher forward pass in the 16-bit-draft-teacher
configurations increases per-step training time by a factor of about 1.15
(3.08 s vs.\ 2.67 s).
The remaining matched configurations have nearly identical per-run
training times (37.4--37.6 min) and peak memory allocations
(15.1--15.3 GiB).

\noindent\textbf{Verifier teacher versus 16-bit-draft teacher.}
Table~\ref{tab:teacher_divergence} presents a $2\times2$ comparison of
teacher (the W4A4 verifier distribution $p$ or the 16-bit draft distribution
$q^{16}$) and divergence (TV or KL).
Within each seed, the four configurations share training rows, anchors,
and initialization, allowing paired teacher comparisons.
Under TV, the verifier teacher improves Avg.\ AL by $+0.050$ over the
16-bit-draft teacher; the difference is positive in all three seeds and
its seed $t$ interval excludes zero.
Under KL, the teacher-difference estimate is $+0.004$, which is not
statistically resolved.
The difference between the two teacher effects, $+0.046$, is also not
statistically resolved (Table~\ref{tab:teacher_divergence}).
With the verifier teacher, TV exceeds KL by $+0.060$; with the 16-bit-draft
teacher, the difference between divergences is not resolved.
These comparisons support a benefit from verifier supervision under the
overlap-based objective, but do not establish such a benefit under KL.

\begin{table}[!htbp]
\centering
\small
\caption{Teacher $\times$ divergence comparison on DFlash
(range-first, three-seed mean Avg.\ AL).
Differences are means of within-seed paired differences; brackets give
seed $t$ intervals (2 degrees of freedom), and parentheses give the
number of seeds with a positive difference.}
\label{tab:teacher_divergence}
\resizebox{\linewidth}{!}{%
\begin{tabular}{lrrr}
\toprule
Divergence & Verifier teacher $p$ & 16-bit-draft teacher $q^{16}$ & Verifier $-$ 16-bit draft\\
\midrule
TV & 4.135 & 4.085 & $+0.050$ $[+0.018,+0.082]$ (3/3)\\
KL & 4.075 & 4.071 & $+0.004$ $[-0.036,+0.044]$ (2/3)\\
\midrule
TV $-$ KL & $+0.060$ $[+0.019,+0.101]$ (3/3) & $+0.014$ $[-0.007,+0.034]$ (3/3) & $+0.046$ $[-0.001,+0.093]$ (3/3)\\
\bottomrule
\end{tabular}%
}
\end{table}

\noindent\textbf{DSpark and EAGLE-3.}
Table~\ref{tab:rotation_order_contrasts} reports the three-seed
range-first QSD versus LK contrasts for these architectures.
On DSpark, QSD exceeds pooled LK in all three seeds ($+0.035$), but the
seed $t$ interval includes zero.
For EAGLE-3, the comparison uses chain LK, which takes a
$\gamma=0.8$-weighted mean over the 6 positions of each anchor and is
therefore equivalent to LK$_{\mathrm{an}}$ ($\gamma=0.8$).
The three-seed QSD-minus-LK difference is $-0.004$, with no observed QSD
advantage.
The structural difference between EAGLE-3 training and evaluation is
discussed in Appendix~\ref{app:eagle3_results}.

\noindent\textbf{Position-wise analysis.}
Table~\ref{tab:objective_positions} reports first-rejection positions and
later-position conditional acceptance from the matched evaluation.
First-rejection distributions use only cycles whose verification horizon
is not truncated by EOS or the generation-length limit.
Conditional acceptance $\widehat A_k$ is aggregated over actually
verified positions according to
Equation~\ref{eq:empirical_conditional_acceptance}.
At every position, the first-rejection probability differs by less than
0.6 percentage points between QSD and each comparison objective.
Among the matched objectives, QSD has the highest fraction of cycles
accepting all 9 draft tokens, at 8.88\%
(TV$_{\mathrm{an}}$: 8.79\%; LK$_{\mathrm{an}}$, $\gamma=0.8$: 8.19\%),
between Range-only (7.53\%) and the 16-bit draft reference (10.30\%).
QSD's $\bar A_{7:9}$ exceeds that of LK$_{\mathrm{an}}$
($\gamma=0.8$) by $+0.0097$ (bootstrap interval
$[+0.0049,+0.0145]$), but its difference from TV$_{\mathrm{an}}$,
$-0.0017$ ($[-0.0061,+0.0026]$), is not statistically resolved.
These values are macro averages of per-dataset ratios and are not
directly comparable to the cycle-pooled values in
Figure~\ref{fig:conditional_acceptance} and
Table~\ref{tab:dflash_conditional_acceptance}.

\begin{table*}[!htbp]
\centering
\scriptsize
\caption{First-rejection position distribution (\%) and
later-position conditional acceptance for the DFlash matched objectives.
Column $k$ gives the fraction of cycles with an untruncated verification
horizon whose first rejection occurs at the $k$-th draft token;
``None'' gives the fraction accepting all 9 draft tokens.
These are macro averages of per-dataset ratios.
$\bar A_{7:9}$ is the mean of $\widehat A_7,\widehat A_8,\widehat A_9$.
The top three rows are single evaluations; the remaining rows are means
over three training seeds.}
\label{tab:objective_positions}
\resizebox{\textwidth}{!}{%
\begin{tabular}{lrrrrrrrrrrrr}
\toprule
Configuration & $k{=}1$ & $2$ & $3$ & $4$ & $5$ & $6$ & $7$ & $8$ & $9$ & None & $\bar A_{7:9}$ & $\widehat A_9$\\
\midrule
W4A4 target / 16-bit draft & 18.30 & 17.84 & 14.85 & 10.99 & 8.33 & 6.53 & 5.06 & 4.30 & 3.50 & 10.30 & .751 & .732\\
Aligned PTQ & 20.05 & 19.19 & 16.72 & 12.48 & 9.31 & 7.16 & 5.13 & 3.82 & 2.64 & 3.49 & .601 & .557\\
Range-only & 19.71 & 18.58 & 15.64 & 11.38 & 8.32 & 6.70 & 4.89 & 3.94 & 3.30 & 7.53 & .712 & .684\\
\midrule
QSD & 18.56 & 18.35 & 15.10 & 10.96 & 8.65 & 6.65 & 5.17 & 4.11 & 3.57 & 8.88 & .731 & .705\\
TV$_{\mathrm{an}}$ & 18.78 & 18.41 & 15.23 & 11.04 & 8.38 & 6.65 & 5.09 & 4.16 & 3.46 & 8.79 & .733 & .712\\
LK$_{\mathrm{an}}$, $\gamma=1$ & 18.72 & 18.48 & 15.51 & 11.23 & 8.40 & 6.57 & 5.03 & 4.23 & 3.51 & 8.33 & .722 & .695\\
LK$_{\mathrm{an}}$, $\gamma=0.8$ & 18.68 & 18.56 & 15.41 & 11.17 & 8.49 & 6.79 & 5.16 & 4.17 & 3.39 & 8.19 & .722 & .700\\
KL$_{\mathrm{an}}$ & 18.91 & 18.67 & 15.37 & 11.24 & 8.56 & 6.65 & 5.14 & 4.16 & 3.35 & 7.96 & .717 & .694\\
CE$_{\mathrm{an}}$ & 18.96 & 18.74 & 15.62 & 11.19 & 8.49 & 6.84 & 5.17 & 4.07 & 3.28 & 7.65 & .712 & .692\\
DTV$_{\mathrm{an}}$ & 18.93 & 18.46 & 15.54 & 11.14 & 8.46 & 6.64 & 5.25 & 4.11 & 3.39 & 8.08 & .719 & .696\\
DKL$_{\mathrm{an}}$ & 18.99 & 18.58 & 15.42 & 11.27 & 8.35 & 6.83 & 5.13 & 4.09 & 3.42 & 7.92 & .715 & .688\\
Pooled LK, $\gamma=0.8$ (reference) & 18.57 & 18.41 & 15.50 & 11.25 & 8.54 & 6.83 & 5.20 & 4.29 & 3.37 & 8.03 & .717 & .695\\
\bottomrule
\end{tabular}}
\end{table*}

\subsection{Effect of Range Calibration Order}
\label{sec:rotation_range_roles}

Table~\ref{tab:rotation_order_objective} crosses calibration order with
rotation objective.
Range-first selects and fixes $S^\star,c^\star$ at the initial draft
basis before optimizing rotations.
Rotation-first optimizes rotations at $S=I,c=1$, then performs the same
tensor-level range search at the learned basis.
The DFlash and DSpark LK configurations use pooled LK ($\gamma=0.8$)
as defined in Appendix~\ref{app:comparison_objectives}; EAGLE-3 uses
anchor-normalized chain LK.
Rotation-first results here serve only as calibration-order ablations.
Table~\ref{tab:rotation_order_contrasts} reports paired differences
within each seed.

\begin{table*}[!htbp]
\centering
\small
\setlength{\tabcolsep}{7pt}
\renewcommand{\arraystretch}{1.08}
\caption{Calibration-order and rotation-objective ablation:
mean Avg.\ AL over three training seeds (recovery).
Range-first uses scaling--clipping--rotation; rotation-first uses
rotation--scaling--clipping.
LK denotes pooled LK ($\gamma=0.8$) for DFlash and DSpark and
anchor-normalized chain LK for EAGLE-3.
Bold marks the per-architecture maximum at the displayed precision.}
\label{tab:rotation_order_objective}
\begin{tabular}{lrrrr}
\toprule
Architecture
& \shortstack{Rotation-first\\LK}
& \shortstack{Rotation-first\\QSD}
& \shortstack{Range-first\\LK}
& \shortstack{Range-first\\QSD} \\
\midrule
DFlash & 4.086 (96.0\%) & 4.113 (96.6\%) & 4.102 (96.4\%) & \textbf{4.158 (97.7\%)} \\
DSpark & 4.685 (96.0\%) & 4.683 (96.0\%) & 4.708 (96.5\%) & \textbf{4.742 (97.2\%)} \\
EAGLE-3 & 4.985 (95.7\%) & 5.021 (96.4\%) & \textbf{5.023 (96.5\%)} & 5.019 (96.4\%) \\
\bottomrule
\end{tabular}
\end{table*}

\begin{table}[!htbp]
\centering
\small
\caption{Per-seed paired contrasts of calibration order and
objective (Avg.\ AL differences).
Intervals are seed $t$ intervals for the mean over three seeds
(2 degrees of freedom); $n_{>0}$ counts seeds with a positive difference.}
\label{tab:rotation_order_contrasts}
\resizebox{\linewidth}{!}{%
\begin{tabular}{llrrrrlc}
\toprule
Architecture & Contrast & Seed 0 & Seed 1 & Seed 2 & Mean & Seed $t$ interval & $n_{>0}$\\
\midrule
DFlash & QSD: range-first $-$ rotation-first & $+0.029$ & $+0.045$ & $+0.061$ & $+0.045$ & $[+0.005,+0.086]$ & 3/3\\
& LK: range-first $-$ rotation-first & $+0.032$ & $+0.026$ & $-0.010$ & $+0.016$ & $[-0.039,+0.071]$ & 2/3\\
& Range-first: QSD $-$ LK & $+0.027$ & $+0.044$ & $+0.096$ & $+0.056$ & $[-0.033,+0.145]$ & 3/3\\
& Rotation-first: QSD $-$ LK & $+0.030$ & $+0.025$ & $+0.025$ & $+0.027$ & $[+0.019,+0.034]$ & 3/3\\
\midrule
DSpark & QSD: range-first $-$ rotation-first & $+0.085$ & $+0.035$ & $+0.059$ & $+0.060$ & $[-0.003,+0.122]$ & 3/3\\
& LK: range-first $-$ rotation-first & $+0.008$ & $+0.040$ & $+0.021$ & $+0.023$ & $[-0.016,+0.062]$ & 3/3\\
& Range-first: QSD $-$ LK & $+0.054$ & $+0.009$ & $+0.041$ & $+0.035$ & $[-0.023,+0.092]$ & 3/3\\
& Rotation-first: QSD $-$ LK & $-0.023$ & $+0.014$ & $+0.004$ & $-0.002$ & $[-0.049,+0.045]$ & 2/3\\
\midrule
EAGLE-3 & QSD: range-first $-$ rotation-first & $-0.008$ & $+0.041$ & $-0.039$ & $-0.002$ & $[-0.103,+0.099]$ & 1/3\\
& LK: range-first $-$ rotation-first & $+0.014$ & $+0.019$ & $+0.082$ & $+0.038$ & $[-0.057,+0.134]$ & 3/3\\
& Range-first: QSD $-$ LK & $-0.026$ & $+0.052$ & $-0.037$ & $-0.004$ & $[-0.124,+0.117]$ & 1/3\\
& Rotation-first: QSD $-$ LK & $-0.004$ & $+0.029$ & $+0.084$ & $+0.037$ & $[-0.075,+0.148]$ & 2/3\\
\bottomrule
\end{tabular}%
}
\end{table}

With QSD, range-first increases DFlash AL by $+0.045$ over rotation-first.
The difference is positive in all three training seeds and is statistically
resolved (Table~\ref{tab:rotation_order_contrasts}).
DSpark also improves in all three training seeds ($+0.060$), but the
mean difference is not statistically resolved.
No QSD ordering advantage is established for EAGLE-3 ($-0.002$;
positive in 1/3 seeds).
With LK, the ordering contrast has a positive point estimate for every
architecture, but all $t$ intervals include zero.

Under range-first, QSD exceeds pooled LK in every seed for DFlash and
DSpark ($+0.056$ and $+0.035$), but both $t$ intervals include zero.
For EAGLE-3, range-first LK has a higher mean than QSD (5.023 vs.\ 5.019).
The wide DFlash interval reflects the variability of the paired
differences ($+0.027$, $+0.044$, $+0.096$).
By contrast, in the matched comparison that includes these runs
(Table~\ref{tab:matched_objectives}), QSD's contrasts with
anchor-normalized LK have seed $t$ intervals excluding zero.
Range-first QSD has the highest mean AL among the four configurations on
DFlash and DSpark, whereas differences among range-first LK, range-first
QSD, and rotation-first QSD on EAGLE-3 are not resolved by the current
seed comparisons.

The EAGLE-3 rotation-first runs reselect $\alpha^\star$ and $c^\star$
(0.65--0.75) for each seed.
For DSpark, rotation-first selects the same range as range-first in
4 of 6 runs.
The ordering contrasts for these architectures therefore also include
differences in the final range.
For DFlash, however, rotation-first reselects the same $S^\star$ and
$c^\star=0.7$ as range-first for all 16 rotations examined.
In this DFlash comparison, the ordering contrast concerns whether the
calibrated range is present during rotation optimization, rather than a
difference in the final selected range.
This is consistent with the interpretation in
Section~\ref{sec:interface_range} that optimizing rotations using features
and K/V constructed under the deployment range is beneficial, but does
not isolate the causal contribution of individual error sources.

\subsection{Compatibility with Established W4A4 PTQ: FlatQuant}
\label{app:flatquant_extension}
We evaluate whether FLASHLight provides additional verifier-facing benefits
when the draft is quantized using FlatQuant~\citep{sun2025flatquant}, a
peer-reviewed W4A4 post-training quantization method.  Unlike a comparison
that changes the verifier between competing draft configurations, each
matched comparison below keeps the same pretrained draft checkpoint,
W4A4 target, proposal configuration, datasets, and evaluation setup.
We consider two target quantization policies: (i) a FlatQuant W4A4 target
with a FlatQuant W4A4 draft and (ii) the original SpinQuant W4A4 target
with a FlatQuant W4A4 draft. The latter retains the deployed verifier
used in our main experiments. In both settings, FlatQuant is applied to
the \emph{draft}; FLASHLight adds interface range calibration and
verifier-guided QSD optimization to that FlatQuant-quantized draft,
without updating the pretrained target or draft weights.
The additional stochastic-sampling ($T=1$) evaluation covers MT-Bench,
GSM8K, ShareGPT, HumanEval, MATH-500, and MBPP. The AL summary is
aggregated across five training seeds. Results are reported as
AL@1024 at batch size one and end-to-end TPS@256 for batch sizes
$B\in\{1,2,4,8,16\}$.

\begin{table}[!htbp]
\centering
\small
\setlength{\tabcolsep}{4pt}
\renewcommand{\arraystretch}{1.10}
\caption{FlatQuant-quantized drafts under $T=1$ stochastic sampling:
matched AL@1024 across two target quantization policies. Each target
policy uses its own fixed verifier across the draft configurations.
FLASHLight's improvement is calculated relative to the FlatQuant
Aligned PTQ draft in the same architecture and target setting.}
\label{tab:flatquant_sampling_al}
\resizebox{\linewidth}{!}{%
\begin{tabular}{llrrrr}
\toprule
W4A4 target & Architecture & 16-bit draft & FlatQuant Aligned PTQ
& FlatQuant + FLASHLight-QSD & Gain (\%) \\
\midrule
FlatQuant & DFlash & 2.854 & 2.777 & \textbf{2.883} & +3.82 \\
FlatQuant & DSpark & 4.773 & 4.666 & \textbf{4.726} & +1.29 \\
\midrule
SpinQuant & DFlash & 2.097 & 2.043 & \textbf{2.129} & +4.21 \\
SpinQuant & DSpark & 2.150 & 2.122 & \textbf{2.205} & +3.91 \\
\bottomrule
\end{tabular}%
}
\end{table}

\begin{table*}[!htbp]
\centering
\small
\setlength{\tabcolsep}{5pt}
\renewcommand{\arraystretch}{1.08}
\caption{End-to-end throughput (tokens/s) of FlatQuant-quantized drafts
under $T=1$ stochastic sampling, measured with up to 256 generated tokens.
Within each target-policy/architecture group, all methods share the same
W4A4 verifier and evaluation settings. Gains compare FlatQuant + FLASHLight-QSD
against FlatQuant Aligned PTQ using the displayed TPS values.}
\label{tab:flatquant_sampling_tps}
\resizebox{\textwidth}{!}{%
\begin{tabular}{llrrrrr}
\toprule
W4A4 target & Architecture & Batch & 16-bit draft
& FlatQuant Aligned PTQ & FlatQuant + FLASHLight-QSD & Gain (\%) \\
\midrule
FlatQuant & DFlash & 1 & 275 & 344 & \textbf{357} & +3.78 \\
 & & 2 & 506 & 613 & \textbf{635} & +3.59 \\
 & & 4 & 877 & 1029 & \textbf{1065} & +3.50 \\
 & & 8 & 1405 & 1562 & \textbf{1598} & +2.30 \\
 & & 16 & 1935 & 2076 & \textbf{2121} & +2.17 \\
\midrule
FlatQuant & DSpark & 1 & 552 & 684 & \textbf{696} & +1.75 \\
 & & 2 & 798 & 922 & \textbf{939} & +1.84 \\
 & & 4 & 1439 & 1647 & \textbf{1673} & +1.58 \\
 & & 8 & 2408 & 2666 & \textbf{2715} & +1.84 \\
 & & 16 & 3635 & 3796 & \textbf{3848} & +1.37 \\
\midrule
SpinQuant & DFlash & 1 & 232 & 290 & \textbf{301} & +3.79 \\
 & & 2 & 425 & 524 & \textbf{543} & +3.63 \\
 & & 4 & 737 & 874 & \textbf{903} & +3.32 \\
 & & 8 & 1154 & 1302 & \textbf{1346} & +3.38 \\
 & & 16 & 1520 & 1688 & \textbf{1715} & +1.60 \\
\midrule
SpinQuant & DSpark & 1 & 359 & 464 & \textbf{474} & +2.16 \\
 & & 2 & 521 & 623 & \textbf{637} & +2.25 \\
 & & 4 & 979 & 1149 & \textbf{1175} & +2.26 \\
 & & 8 & 1664 & 1897 & \textbf{1942} & +2.37 \\
 & & 16 & 2333 & 2530 & \textbf{2568} & +1.50 \\
\bottomrule
\end{tabular}%
}
\end{table*}

\noindent\textbf{Additional value beyond FlatQuant.}
Across all four matched architecture--target-policy settings, adding
FLASHLight to a FlatQuant W4A4 draft increases stochastic-sampling AL by
1.29--4.21\% (Table~\ref{tab:flatquant_sampling_al}). The gains also
translate into higher end-to-end throughput in all 20 batch-size settings:
1.37--3.78\% with FlatQuant targets and 1.50--3.79\% with the original
SpinQuant targets (Table~\ref{tab:flatquant_sampling_tps}).
Thus, \textbf{FLASHLight complements rather than replaces FlatQuant}:
interface calibration and verifier-guided QSD provide additional accepted
length and deployment throughput on top of an established W4A4 draft
quantization method, including under the original SpinQuant verifier.

\FloatBarrier
\section{Acceptance Diagnostics}
\label{app:conditional_acceptance}

For DFlash and DSpark, the conditional-acceptance gap between the
16-bit draft and Aligned PTQ under the same W4A4 target grows from
1.5 to 18.0 and from 6.1 to 13.3 percentage points, respectively
(Figure~\ref{fig:conditional_acceptance}).

This section reports per-dataset acceptance and diagnoses W4A4 draft
acceptance loss through precision decomposition, position-wise measurements,
controlled precision-site interventions, and proposal-length sensitivity.
\subsection{Four-Dataset Acceptance and Prefix Recovery}
\label{app:original_acceptance_results}
These greedy results use the four-dataset protocol in
Appendix~\ref{app:setup}. The full AL values are already reported in
Table~\ref{tab:al_ablation}; here we interpret the recovery by stage
and draft position.

FLASHLight reaches Avg.\ AL 4.16 and 4.74 on DFlash and DSpark versus
3.72 and 3.86 for Aligned PTQ, corresponding to 11.8\% and 22.8\%
improvements and \textbf{97.68\%} and \textbf{97.21\%} recovery
(Table~\ref{tab:al_ablation}).
It exceeds Aligned PTQ on every dataset; draft variants are compared under
the same W4A4 verifier because target quantization shifts AL differently by
dataset (Appendix~\ref{app:per_dataset_acceptance}).

\noindent\textbf{Range calibration and verifier-guided basis optimization.}
The stages address distinct portions of the W4A4 loss: Range-only closes 53\%
and 74\% of the gap to the 16-bit draft on DFlash and DSpark, while, with
that interface fixed, verifier guidance adds 0.154 and 0.133 AL, respectively,
with positive gains for all three seeds. Thus, range calibration recovers a
large portion of the W4A4 acceptance loss, while verifier guidance further
reduces residual disagreement (Appendix~\ref{sec:component_ablation}).

\noindent\textbf{Recovery at late draft positions.}
FLASHLight also recovers conditional acceptance at the later positions
most affected by suffix decay
(Figure~\ref{fig:conditional_acceptance}).
At the final position, conditional acceptance increases from 0.561 to
0.712 on DFlash and from 0.758 to 0.873 on DSpark, closing 84\% and 87\%
of the respective gaps to the 16-bit draft reference (0.741 and 0.891).
Across positions, the remaining $\Delta A_k$ ranges from 0.2--2.8
percentage points on DFlash and 0.6--1.7 percentage points on DSpark,
with the largest gap still at the final position in both architectures
(based on unrounded pooled values).
In a separate dataset-macro aggregation over DFlash cycles with an
untruncated verification horizon, the fraction accepting all nine draft
tokens increases from 3.49\% for Aligned PTQ to 8.88\%, approaching the
16-bit draft reference of 10.30\% (Table~\ref{tab:objective_positions}).
Most of this late-position recovery comes from range calibration:
Range-only closes 74\% and 83\% of the final-position gap on DFlash and
DSpark, respectively.
On DSpark, the additional improvement from rotation optimization is not
concentrated at later positions
(Appendix~\ref{sec:conditional_acceptance}).
A seed-0 $K$-sweep preserves FLASHLight $>$ Range-only $>$ Aligned PTQ across all tested proposal lengths (Appendix~\ref{app:proposal_length_sweep}).

\subsection{Per-Dataset Acceptance}
\label{app:per_dataset_acceptance}

Table~\ref{tab:al_ablation} reports per-dataset acceptance with target and
draft precision distinguished.
Target quantization affects AL differently across datasets: for DSpark,
AL increases from 3.95 to 4.90 on MT-Bench but decreases from 6.34 to 5.09
on GSM8K.
FLASHLight achieves higher AL than Aligned PTQ on every dataset for both
architectures.

\begin{table*}[!htbp]
\centering
\scriptsize
\setlength{\tabcolsep}{3.5pt}
\renewcommand{\arraystretch}{1.06}
\caption{Per-dataset greedy ($T=0$) acceptance.
Range-only applies FLASHLight's $S^\star,c^\star$ at the initial Aligned
PTQ draft basis $R_{D,0}$ without further rotation optimization.
Avg.\ AL is the equally weighted mean of the four dataset-level AL values;
recovery is the AL ratio relative to the 16-bit draft paired with the same
W4A4 target, expressed as a percentage.
Bold marks FLASHLight's Avg.\ AL and recovery.}
\label{tab:al_ablation}
\resizebox{\textwidth}{!}{%
\begin{tabular}{lrrrrrr}
\toprule
Method
& MT-Bench
& GSM8K
& ShareGPT
& HumanEval
& Avg.\ AL
& Recovery (\%) \\
\midrule
\multicolumn{7}{l}{\textbf{Llama-3.1-8B-Instruct + DFlash}} \\
\midrule
16-bit target / 16-bit draft & 3.92 & 4.24 & 3.82 & 4.89 & 4.22 & -- \\
W4A4 target / 16-bit draft & 3.97 & 4.01 & 3.79 & 5.26 & 4.26 & 100.0 \\
Aligned PTQ & 3.53 & 3.52 & 3.40 & 4.43 & 3.72 & 87.4 \\
Range-only W4A4 & 3.73 & 3.79 & 3.57 & 4.93 & 4.00 & 94.1 \\
FLASHLight & 3.85 & 3.96 & 3.70 & 5.12 & \textbf{4.16} & \textbf{97.7} \\
\midrule
\multicolumn{7}{l}{\textbf{Qwen3-4B + DSpark}} \\
\midrule
16-bit target / 16-bit draft & 3.95 & 6.34 & 3.97 & 5.62 & 4.97 & -- \\
W4A4 target / 16-bit draft & 4.90 & 5.09 & 4.75 & 4.77 & 4.88 & 100.0 \\
Aligned PTQ & 3.88 & 4.10 & 3.69 & 3.76 & 3.86 & 79.1 \\
Range-only W4A4 & 4.65 & 4.83 & 4.48 & 4.48 & 4.61 & 94.5 \\
FLASHLight & 4.76 & 5.02 & 4.60 & 4.59 & \textbf{4.74} & \textbf{97.2} \\
\bottomrule
\end{tabular}%
}
\end{table*}

\subsection{Weight and Activation Precision in the Quantized Draft}
\label{app:precision_decomposition}

We vary draft weight and activation precision separately while pairing
the basis-aligned DFlash draft with the same W4A4 target.
Table~\ref{tab:precision_decomposition} reports acceptance and
feature-projection NMSE.
This experiment diagnoses quantization degradation; it is not a
throughput comparison with native hardware kernels at every precision.
Its W16A16 reference AL is 4.1435, distinct from the reference in the main
acceptance experiment.

\begin{table}[!htbp]
\centering
\small
\caption{Precision decomposition of basis-aligned DFlash.
The target is fixed at W4A4.}
\label{tab:precision_decomposition}
\begin{tabular}{lrrr}
\toprule
Draft precision & Avg.\ AL & Recovery (\%) & Projection NMSE\\
\midrule
W16A16 & 4.1435 & 100.0 & 0\\
W4A16 & 4.0845 & 98.58 & $1.18\times10^{-2}$\\
W16A4 & 3.6017 & 86.93 & $1.67\times10^{-2}$\\
W4A8 & 4.0808 & 98.49 & $1.18\times10^{-2}$\\
W8A8 & 4.1405 & 99.93 & $1.47\times10^{-4}$\\
W4A4 & 3.5182 & 84.91 & $2.83\times10^{-2}$\\
\bottomrule
\end{tabular}
\end{table}

Let $A_{w,a}$ denote AL at each precision setting in this experiment.
Define the activation-only and weight-only reductions as
$\delta_A=A_{16,16}-A_{16,4}$ and $\delta_W=A_{16,16}-A_{4,16}$,
respectively, and the full W4A4 reduction as
$\delta_{WA}=A_{16,16}-A_{4,4}$.
We compare these reductions using
\begin{equation}
r_A=\frac{\delta_A}{\delta_{WA}},
\qquad
r_{A/W}=\frac{\delta_A}{\delta_W}.
\label{eq:precision_degradation_ratios}
\end{equation}

The relative AL reduction is 1.42\% for weight-only W4 and 13.07\% for
activation-only A4.
The ratio $r_A$ is 86.6\% (95\% CI: [84.2\%, 89.0\%]), and
$r_{A/W}$ is 9.19 (95\% CI: [7.56, 11.75]).
These ratios compare AL reductions; they do not provide an additive
attribution satisfying $\delta_A+\delta_W=\delta_{WA}$.
The comparisons with W4A16 and W4A8 associate A4 with the main residual
loss, but do not localize that loss to the feature projection alone or
to a specific draft position.

\subsection{Conditional-Acceptance Measurement and Aggregation}
\label{app:acceptance_measurement}

\noindent\textbf{Definition.}
For a fixed-horizon chain, let $E_d$ denote acceptance of the $d$-th
proposal and $C_{d-1}=E_1\cap\cdots\cap E_{d-1}$ acceptance of all
preceding proposals.
The event $C_0$ includes all cycles.
The population conditional acceptance at each position and its sample
estimator are
\begin{equation}
A_d=\Pr(E_d\mid C_{d-1}),\qquad
\widehat A_d=
\frac{\sum_r\mathbf1[C_{r,d-1}\cap E_{r,d}]}
{\sum_r\mathbf1[C_{r,d-1}]}
\label{eq:app_empirical_conditional_acceptance}
\end{equation}
where $r$ indexes evaluation cycles.
The estimator is undefined at positions with a zero denominator.
For tree drafts, acceptance is aggregated by depth along the same
accepted path.
Dataset aggregation and EOS/output-limit handling follow the rules below.

\noindent\textbf{Measurement and aggregation.}
The following tables and figures use $k$ to index draft positions.
With EOS/output-limit censoring, the count-based form of the estimator in
Equation~\ref{eq:app_empirical_conditional_acceptance} is
\begin{equation}
\widehat A_k =
\frac{N_k^{\mathrm{accept}}}{N_k^{\mathrm{eligible}}},
\label{eq:empirical_conditional_acceptance}
\end{equation}
where $N_k^{\mathrm{eligible}}$ counts cycles in which all preceding
positions are accepted and the $k$-th token is actually verified.
The numerator counts eligible cycles in which that token is also accepted.
For an uncensored, fixed-length verification horizon, the denominator
equals the number of prefixes surviving through length $k-1$.
The position-wise tables (Appendix~\ref{sec:conditional_acceptance}) and
Figure~\ref{fig:conditional_acceptance} pool $N_k^{\mathrm{accept}}$ and
$N_k^{\mathrm{eligible}}$ across all cycles from the 604 test turns,
without separating datasets.
Positions after a committed EOS or beyond the maximum generation length
are excluded from both counts because they cannot contribute to the
output.
An EOS correction token is counted as an observed rejection.
For FLASHLight, we first compute pooled $\widehat A_k$ separately for
each seed, then average the resulting rates over the three seeds.

Under the fixed-horizon chain definition above, let $L$ denote the
accepted draft-prefix length and $K$ the horizon.
Since $\{L\geq j\}=C_j$, the $A_j$ in
Equation~\ref{eq:app_empirical_conditional_acceptance} equals
$\Pr(L\geq j\mid L\geq j-1)$, giving
\begin{equation}
\Pr(L\geq k)=\prod_{j=1}^{k}A_j,
\qquad
\mathbb E[L]=\sum_{k=1}^{K}\prod_{j=1}^{k}A_j.
\label{eq:conditional_acceptance_survival}
\end{equation}
These identities follow from the chain rule of conditional probability
and the tail-sum identity, without assuming independence across positions.
The length $L$ excludes correction and bonus tokens.
If the scheduler shortens verification, unverified positions are not
counted as rejections, and
Equation~\ref{eq:conditional_acceptance_survival} must also account for
each position's probability of being verified.
The main-text DSpark configuration uses fixed-length proposals with
$K=7$, threshold 0, and no pruning (Table~\ref{tab:model_setup}).

The pooled position-wise rates and the main-text Avg.\ AL use different
dataset weightings: Avg.\ AL first computes AL within each dataset and
then averages the four values equally.
For example, for DFlash with W4A4 target / 16-bit draft,
$1+\sum_{k}\prod_{j\leq k}\widehat A_j$ is 4.12, whereas
Table~\ref{tab:al_ablation} reports an Avg.\ AL of 4.26.
The difference arises mainly because pooled counts give greater weight
to datasets with more cycles.
We therefore report AL from cycle-level aggregates rather than
reconstructing it from rounded position-wise ratios.
The correspondence between $\mathbb E[L]+1$ and emitted-token AL also
depends on consistent treatment of correction/bonus token emission and
termination.

\subsection{Recovery across Draft Positions}
\label{sec:conditional_acceptance}

The FLASHLight curves in Figure~\ref{fig:conditional_acceptance} show
recovery of the later-position loss identified in the motivation.
For DFlash, $A_9$ increases from 0.561 under Aligned PTQ to 0.712,
approaching the 16-bit draft reference of 0.741
(Figure~\ref{fig:conditional_acceptance}(a); per-seed values: 0.712,
0.704, and 0.721).
The final-position improvement of 15.1 percentage points exceeds the
first-position improvement of 1.3 percentage points and closes 84\% of
the final-position gap between Aligned PTQ and the reference.
The remaining reference gap ranges from 0.2--2.8 percentage points across
positions and is largest at the final position.
For DSpark, $A_7$ similarly increases from 0.758 to 0.873, approaching the
reference of 0.891 (per-seed values: 0.875, 0.873, and 0.872) and closing
87\% of the final-position gap.
The remaining gaps range from 0.6--1.7 percentage points across positions
(Figure~\ref{fig:conditional_acceptance}(b)).
These improvements extend beyond the first token to the later predictions
needed to sustain long accepted prefixes.

Range calibration accounts for most of this late-position recovery.
Range-only applies $S^\star$ and $c^\star$ without further rotation
optimization and closes 74\% and 83\% of the final-position gap on DFlash
and DSpark, respectively.
With the calibrated range parameters fixed, QSD-trained rotations further increase $A_k$ over
Range-only by 0.5--2.4 percentage points on DFlash and 0.5--1.3 percentage
points on DSpark.
The increment is positive at every position for all three seeds.
For DFlash, the mean increment over the final three positions is
1.8 percentage points, compared with 1.0 over the first three.
For DSpark, the final-position increment is 0.5 percentage points, so the
rotation benefit is not concentrated at later positions.
Because rollout $A_k$ is evaluated on different reached-prefix sets
across configurations, the main-text control in
Section~\ref{sec:position_motivation} and Figure~\ref{fig:sameprefix_summary}
compares proposal distributions under identical prefixes.
Objective and calibration-order comparisons are provided in
Appendix~\ref{app:ablations}.

Tables~\ref{tab:dflash_conditional_acceptance} and
\ref{tab:dspark_conditional_acceptance} include the configurations in
Figure~\ref{fig:conditional_acceptance} and the range-calibration stages
before rotation optimization.
The Source scaling row applies $S^\star$ at the initial draft basis
$R_{D,0}$ with $c=1$.
The Clipping row additionally applies $c^\star$, yielding Range-only:
the same calibrated range parameters as FLASHLight, without further rotation optimization.
The targets follow Table~\ref{tab:al_ablation}; DSpark's W4A4 target
uses SpinQuant.
The 16-bit target / W4A4 draft row is measured in a separate harness
that rotates BF16 target features into the target-rotation basis before
feeding them to the same Aligned PTQ draft.
As a control, position-wise acceptance measured with a 16-bit draft in
this harness differs from the reported 16-bit target / 16-bit draft row
by at most 0.13 percentage points for DFlash and 0.09 for DSpark.
Relative to the 16-bit draft measured in the same harness, the 16-bit
target / W4A4 draft (Aligned PTQ) has first- and final-position gaps of
1.6 and 12.8 percentage points for DFlash, and 7.4 and 11.2 for DSpark.
The quantization-induced gap therefore widens toward later positions
even with a 16-bit target (Section~\ref{sec:position_motivation}).
DFlash's QSD training and calibration settings are given in
Table~\ref{tab:opt_config}.

\begin{table*}[!htbp]
\centering
\scriptsize
\caption{Conditional acceptance of DFlash / Llama-3.1-8B-Instruct
($K=9$, $T=0$).
Values are pooled $\widehat A_k$ computed from counts over all cycles of
the 604 test turns.
All rows from Aligned PTQ downward use the same W4A4 target, with drafts
evaluated at W4A4.
The Source scaling and Clipping rows cumulatively apply range calibration
without further rotation optimization.
Position-wise gaps and recovery ratios in the main text and appendix are
computed from unrounded values and may therefore differ slightly from
values recomputed using the displayed three-decimal values (by at most
0.1 percentage point for position-wise gaps).}
\label{tab:dflash_conditional_acceptance}
\resizebox{\textwidth}{!}{%
\begin{tabular}{lrrrrrrrrr}
\toprule
Configuration & $A_1$ & $A_2$ & $A_3$ & $A_4$ & $A_5$ & $A_6$ & $A_7$ & $A_8$ & $A_9$\\
\midrule
16-bit target / 16-bit draft & .831 & .777 & .758 & .760 & .757 & .756 & .743 & .739 & .720\\
W4A4 target / 16-bit draft & .802 & .768 & .759 & .765 & .771 & .774 & .777 & .756 & .741\\
16-bit target / W4A4 draft (Aligned PTQ) & .815 & .756 & .725 & .716 & .695 & .668 & .639 & .610 & .593\\
\midrule
Aligned PTQ & .787 & .747 & .718 & .710 & .699 & .672 & .655 & .610 & .561\\
\quad + Source scaling ($S^\star$, $c=1$) & .789 & .751 & .736 & .743 & .744 & .742 & .733 & .697 & .685\\
\quad + Clipping ($c^\star$; Range-only) & .788 & .755 & .738 & .741 & .751 & .739 & .748 & .723 & .694\\
FLASHLight (range-first QSD, 3 seeds) & .799 & .760 & .751 & .761 & .758 & .759 & .758 & .747 & .712\\
\bottomrule
\end{tabular}}
\end{table*}

\begin{table*}[!htbp]
\centering
\small
\setlength{\tabcolsep}{6pt}
\caption{Conditional acceptance of DSpark / Qwen3-4B
($K=7$, $T=0$). W4A4-target rows use SpinQuant.
Aggregation, row definitions, and rounding follow
Table~\ref{tab:dflash_conditional_acceptance}.}
\label{tab:dspark_conditional_acceptance}
\begin{tabular}{lrrrrrrr}
\toprule
Configuration & $A_1$ & $A_2$ & $A_3$ & $A_4$ & $A_5$ & $A_6$ & $A_7$\\
\midrule
16-bit target / 16-bit draft & .845 & .835 & .840 & .851 & .859 & .863 & .862\\
W4A4 target / 16-bit draft & .831 & .842 & .855 & .872 & .885 & .887 & .891\\
16-bit target / W4A4 draft (Aligned PTQ) & .771 & .753 & .757 & .760 & .764 & .756 & .750\\
\midrule
Aligned PTQ & .771 & .775 & .778 & .782 & .782 & .767 & .758\\
\quad + Source scaling ($S^\star$, $c=1$) & .814 & .820 & .838 & .851 & .860 & .859 & .858\\
\quad + Clipping ($c^\star$; Range-only) & .815 & .824 & .839 & .856 & .865 & .864 & .869\\
FLASHLight (range-first QSD, 3 seeds) & .822 & .833 & .849 & .862 & .874 & .876 & .873\\
\bottomrule
\end{tabular}
\end{table*}

\subsection{Same-Prefix Probe Protocol}
\label{app:sameprefix_protocol}

We give all DFlash configurations identical W4A4 target features and
prefixes from the target's fixed greedy continuations (up to 512 tokens).
Using prompts 0--31 from each of the original four datasets
(MT-Bench, GSM8K, ShareGPT, and HumanEval), taking first turns and excluding
three continuations shorter than 10 tokens leaves 125 prompts.
Every generated position except the final nine serves as an anchor,
yielding 24{,}799 shared anchors; all nine draft slots are evaluated
without conditioning on earlier proposals or acceptance.
Figure~\ref{fig:sameprefix_summary} reports top-1 agreement over all shared
anchors. Sign flips are measured among strictly positive-margin
16-bit-reference predictions, with exact ties excluded from flips.

\begin{table}[!htbp]
\centering\small
\caption{Selected DFlash same-prefix diagnostics. The sign-flip rate
increases toward later positions under Aligned PTQ; all configurations
receive identical target features and prefixes.}
\label{tab:sameprefix_selected}
\begin{tabular}{lcc}
\toprule
Metric / configuration & Position $d=1$ & Position $d=9$\\
\midrule
Sign-flip rate / Aligned PTQ & 0.048 & 0.467\\
Sign-flip rate / Range-only & --- & 0.291\\
Top-1 agreement / Aligned PTQ & --- & 0.170\\
Top-1 agreement / 16-bit draft & --- & 0.254\\
\bottomrule
\end{tabular}
\end{table}

\subsection{Controlled Precision-Site Analysis of Suffix Decay}
\label{app:qsd_precision_site}

The same-prefix probe in Section~\ref{sec:position_motivation} shows that
Aligned PTQ suffers substantially more top-1 flips at later draft positions
even when every configuration is evaluated on identical target features and
prefixes. We further use controlled precision-site interventions on DFlash to
narrow down the source of this position-dependent degradation. For the
16-bit draft reference, the probability of a positive target-token margin
falls from 0.82 at $d=1$ to 0.24 at $d=9$, indicating that later predictions
are already less separated from their strongest competitors before draft
quantization. However, the magnitude of the W4A4 representation error does
not increase toward the suffix: final hidden-state and mean-centered logit errors
remain approximately flat across positions, and the ratio of final hidden-state
error to interface error changes from 1.76 at $d=1$ to 1.69 at $d=9$.
Thus, the observed suffix degradation is not explained by a larger
representation-error norm or stronger downstream error amplification at
later positions.

We next intervene on the two draft quantization sites while keeping the
same target features, prefixes, and evaluation anchors. ``FP interface +
W4A4 internal'' restores only the target--draft feature-projection interface
to 16-bit while retaining W4A4 quantization inside the draft. Conversely,
``W4A4 interface + FP internal'' keeps the quantized interface while
restoring the remaining draft-internal quantized operations to 16-bit.
Table~\ref{tab:qsd_precision_site} reports the resulting sign-flip rates,
defined as in Figure~\ref{fig:sameprefix_summary}. At $d=9$, Aligned PTQ has
a sign-flip rate of 0.472, whereas restoring only the interface to 16-bit
reduces it to 0.268. Quantizing only the interface yields 0.286. Range-only,
which preserves the W4A4 execution structure and changes only the calibrated
interface range, also reaches 0.286.

\begin{table}[!htbp]
\centering
\small
\caption{Controlled DFlash precision-site intervention in the same-prefix
probe. Sign flip is
$\Pr(m_X<0\mid m_{\text{16-bit draft}}>0)$, with all configurations evaluated on
identical target features and prefixes. The table reports the final draft
position $d=9$. These rates pool shared anchors, whereas
Figure~\ref{fig:sameprefix_summary} reports dataset-macro means, accounting
for the small numerical differences from the main-text probe.}
\label{tab:qsd_precision_site}
\begin{tabular}{lr}
\toprule
Configuration & Sign flip at $d=9$ \\
\midrule
Aligned PTQ & 0.472 \\
FP interface + W4A4 internal & 0.268 \\
W4A4 interface + FP internal & 0.286 \\
Range-only & 0.286 \\
\bottomrule
\end{tabular}
\end{table}

Relative to Aligned PTQ, the 16-bit-interface intervention improves the
$d=9$ flip rate by $0.472-0.268=0.204$. Range-only recovers
$(0.472-0.286)/(0.472-0.268)\approx91\%$ of this intervention gap while
retaining the W4A4 interface. Thus, range calibration recovers most of the
final-position improvement obtained by restoring the interface to 16-bit.
The comparable single-site counterfactual rates do not support attributing the
degradation to the interface alone. The two precision-site interventions should
not be interpreted as an additive attribution of suffix decay: sign-flip probability is
nonlinear, and quantizing the interface alone and the draft internals alone each
produces substantially less degradation than quantizing both simultaneously.

\subsection{Sensitivity to Proposal Length}
\label{app:proposal_length_sweep}

We test whether the acceptance recovery above is specific to the proposal
length used during calibration and rotation optimization. We reuse the same
frozen range parameters and the same seed-0 FLASHLight checkpoint at every
$K$, without recalibration or rotation retraining. DFlash is evaluated on all
604 test turns at $K\in\{2,4,6,9\}$, where $K=9$ is the training horizon.
DSpark is evaluated on a fixed 160-turn subset at
$K\in\{2,4,6,7\}$, where $K=7$ is the training horizon. These are
single-checkpoint sensitivity results; the bootstrap intervals below quantify
evaluation uncertainty only and do not include training-seed variability.

For this analysis, $L$ is the number of consecutively accepted draft proposals
in a cycle and excludes correction and bonus tokens
(Appendix~\ref{app:acceptance_measurement}). We report the equally weighted
macro average of $\mathbb E[L]$ over the four datasets. All confidence
intervals are 95\% paired prompt-cluster bootstrap intervals from 10{,}000
resamples.

\begin{table*}[!htbp]
\centering
\scriptsize
\setlength{\tabcolsep}{3.2pt}
\renewcommand{\arraystretch}{1.06}
\caption{Proposal-length sensitivity of expected accepted draft-prefix length
$\mathbb E[L]$. PTQ denotes Aligned PTQ,
and Range is Range-only. The same W4A4 target and the same frozen range and
seed-0 FLASHLight rotation are used at every $K$. DFlash uses all 604 test
turns; DSpark uses the fixed 160-turn subset. Brackets give 95\% paired
prompt-cluster bootstrap intervals (10{,}000 resamples).}
\label{tab:proposal_length_sweep_el}
\resizebox{\textwidth}{!}{%
\begin{tabular}{llrrrrrrr}
\toprule
Architecture & $K$ & 16-bit draft & PTQ & Range & FLASHLight
& FLASHLight $-$ PTQ & FLASHLight $-$ Range & FL/16-bit draft (\%) \\
\midrule
\multirow{4}{*}{DFlash}
& 2 & 1.523 & 1.452 & 1.487 & 1.504 & $+0.053$ $[0.047,0.058]$ & $+0.017$ $[0.012,0.022]$ & 98.8 \\
& 4 & 2.415 & 2.192 & 2.307 & 2.362 & $+0.170$ $[0.158,0.182]$ & $+0.055$ $[0.045,0.066]$ & 97.8 \\
& 6 & 2.903 & 2.536 & 2.725 & 2.806 & $+0.270$ $[0.250,0.290]$ & $+0.080$ $[0.065,0.096]$ & 96.7 \\
& 9 & 3.241 & 2.706 & 2.989 & 3.130 & $+0.424$ $[0.396,0.455]$ & $+0.141$ $[0.124,0.159]$ & 96.6 \\
\midrule
\multirow{4}{*}{DSpark}
& 2 & 1.595 & 1.325 & 1.527 & 1.562 & $+0.237$ $[0.195,0.294]$ & $+0.035$ $[0.027,0.044]$ & 97.9 \\
& 4 & 2.779 & 2.207 & 2.634 & 2.697 & $+0.490$ $[0.397,0.614]$ & $+0.064$ $[0.047,0.080]$ & 97.1 \\
& 6 & 3.620 & 2.720 & 3.417 & 3.527 & $+0.807$ $[0.675,0.984]$ & $+0.110$ $[0.086,0.134]$ & 97.4 \\
& 7 & 3.894 & 2.816 & 3.612 & 3.770 & $+0.954$ $[0.802,1.149]$ & $+0.159$ $[0.134,0.183]$ & 96.8 \\
\bottomrule
\end{tabular}%
}
\end{table*}

At every tested $K$, FLASHLight has higher $\mathbb E[L]$ than both Aligned
PTQ and Range-only, and the paired intervals for both differences exclude
zero. As $K$ increases from 2 to the native training horizon, Aligned PTQ's
retention relative to the 16-bit draft falls from 95.3\% to 83.5\% on DFlash and from
83.1\% to 72.3\% on DSpark. FLASHLight remains at 98.8--96.6\% and
97.9--96.8\%, respectively. Equivalently, FLASHLight recovers 73.5--79.3\%
of the PTQ loss in $\mathbb E[L]$ across the DFlash sweep and 85.7--89.7\%
across the DSpark sweep. The absolute FLASHLight gains over both PTQ and
Range-only also increase monotonically over the tested horizons for this
seed-0 checkpoint. This K-sweep evaluates proposal-length robustness of
the fixed learned representation; it does not isolate prefix coupling
or establish the throughput-optimal horizon. The matched-TV sampling
comparison in Appendix~\ref{app:qsd_tv_comparison} assesses the
objective's additional practical value separately.

\begin{table*}[!htbp]
\centering
\scriptsize
\setlength{\tabcolsep}{3.6pt}
\renewcommand{\arraystretch}{1.06}
\caption{Probability of accepting all $K$ draft proposals in the proposal-length
sweep. Population and uncertainty follow
Table~\ref{tab:proposal_length_sweep_el}.}
\label{tab:proposal_length_sweep_complete}
\resizebox{\textwidth}{!}{%
\begin{tabular}{llrrrrrr}
\toprule
Architecture & $K$ & 16-bit draft & PTQ & Range & FLASHLight
& FLASHLight $-$ PTQ & FLASHLight $-$ Range \\
\midrule
\multirow{4}{*}{DFlash}
& 2 & .679 & .632 & .657 & .668 & $+.036$ $[.032,.039]$ & $+.011$ $[.008,.014]$ \\
& 4 & .407 & .320 & .368 & .387 & $+.067$ $[.062,.073]$ & $+.019$ $[.015,.022]$ \\
& 6 & .238 & .144 & .200 & .217 & $+.073$ $[.066,.081]$ & $+.017$ $[.014,.020]$ \\
& 9 & .101 & .034 & .074 & .087 & $+.053$ $[.044,.062]$ & $+.013$ $[.010,.016]$ \\
\midrule
\multirow{4}{*}{DSpark}
& 2 & .742 & .581 & .702 & .721 & $+.140$ $[.118,.168]$ & $+.019$ $[.014,.024]$ \\
& 4 & .566 & .375 & .516 & .538 & $+.162$ $[.139,.190]$ & $+.022$ $[.017,.027]$ \\
& 6 & .435 & .226 & .388 & .412 & $+.185$ $[.162,.212]$ & $+.024$ $[.019,.029]$ \\
& 7 & .373 & .167 & .322 & .348 & $+.181$ $[.156,.209]$ & $+.027$ $[.022,.031]$ \\
\bottomrule
\end{tabular}%
}
\end{table*}

The complete-prefix statistic shows the same pattern. At the native horizon,
FLASHLight raises the probability of accepting the entire proposal block from
0.034 to 0.087 on DFlash ($K=9$), compared with 0.101 for the 16-bit draft and 0.074 for
Range-only. On the DSpark subset at $K=7$, it raises the probability from
0.167 to 0.348, compared with 0.373 for the 16-bit draft and 0.322 for Range-only.
Thus, the gain in $\mathbb E[L]$ is accompanied by a substantially higher
probability of preserving the longest available accepted prefix.

\FloatBarrier
\section{Full-Precision Equivalence and Fusion}
\label{app:alignment}
\label{app:rotation_fusion}
\label{app:architectures}

This section derives the full-precision equivalence of the basis
transformations in Section~\ref{sec:reparameterization}, accounting for
RMSNorm affine scales and weight fusion along each feature path.
We then describe the architecture-specific fusion paths and report
numerical checks.

\subsection{Why Unaligned PTQ Fails}

Unaligned PTQ applies the original projection $W_c$ directly to the
target-provided feature
$\widetilde{\mathbf{H}}=\mathbf{H}\overline{R}_T$.
The resulting error relative to the original projection output is
\begin{equation}
\widetilde{\mathbf{H}}W_c-\mathbf{H}W_c
=\mathbf{H}(\overline{R}_T-I)W_c
\label{eq:app_unaligned_error}
\end{equation}
which is generally nonzero even in full precision.
Unaligned PTQ therefore does not isolate rounding error.
When target features and recurrent draft features use different bases,
each path must incorporate its corresponding transformation.
The derivations below apply to Aligned PTQ, which satisfies this condition.

\subsection{RMSNorm Affine-Scale Reparameterization}
\label{app:affine_scale}

Let $\mathbf{x}$ be the $d$-dimensional row-vector output of the
projection. We write RMSNorm \citep{zhang2019rmsnorm} as
\begin{equation}
\begin{aligned}
\operatorname{RMSNorm}(\mathbf{x})
&=\mathcal{N}(\mathbf{x})\Gamma,
\qquad
\Gamma=\operatorname{diag}(\boldsymbol{\gamma}_{\mathrm{rms}}),\\
\mathcal{N}(\mathbf{x})
&=\frac{\mathbf{x}}
{\sqrt{\|\mathbf{x}\|_2^2/d+\epsilon_{\mathrm{rms}}}}.
\end{aligned}
\label{eq:app_rms_definition}
\end{equation}

Because $\Gamma R_D\neq R_D\Gamma$ in general, we handle the affine
scale separately.
Let $W_{\mathrm{next}}$ be the downstream weight applied to the rotated
feature $\mathcal{N}(\mathbf{x})\Gamma R_D$.
The following reparameterization preserves the downstream output:
\begin{equation}
\begin{aligned}
W_{\mathrm{next}}^{\Gamma}
&=R_D^\top\Gamma R_DW_{\mathrm{next}},\\
\bigl(\mathcal{N}(\mathbf{x})\Gamma R_D\bigr)W_{\mathrm{next}}
&=\bigl(\mathcal{N}(\mathbf{x})R_D\bigr)W_{\mathrm{next}}^{\Gamma}.
\end{aligned}
\label{eq:rms_affine_absorption}
\end{equation}

Let $W_{\mathrm{next}}^0$ denote the original weight applied to the
input in its original basis.
Since $W_{\mathrm{next}}=R_D^\top W_{\mathrm{next}}^0$,
Equation~\ref{eq:rms_affine_absorption} can also be written as
$W_{\mathrm{next}}^{\Gamma}=R_D^\top\Gamma W_{\mathrm{next}}^0$.
Thus, the affine scale is absorbed into the downstream weight.

In DFlash, the hidden RMSNorm affine scale is absorbed into the
context-side weights of the K/V projections.
When an original weight is shared with the draft-token path, we construct
the equivalent weight required by each path.
The interface sources, fusion locations, and corresponding weight blocks
for EAGLE-3 are specified in Appendix~\ref{app:eagle3_architecture}.

\subsection{Exchanging RMS Normalization and Rotation}
\label{app:rms_commutation}

After the affine scale is absorbed into downstream weights, orthogonality
gives
$\|\mathbf{x}R_D\|_2=\|\mathbf{x}\|_2$, so
\begin{equation}
\begin{aligned}
\underbrace{\mathcal{N}(\mathbf{x})R_D}
_{\text{RMSNorm}\,\rightarrow\,R_D}
&=\frac{\mathbf{x}R_D}
{\sqrt{\|\mathbf{x}\|_2^2/d+\epsilon_{\mathrm{rms}}}}\\
&=\frac{\mathbf{x}R_D}
{\sqrt{\|\mathbf{x}R_D\|_2^2/d+\epsilon_{\mathrm{rms}}}}\\
&=\underbrace{\mathcal{N}(\mathbf{x}R_D)}
_{R_D\,\rightarrow\,\text{RMSNorm}}.
\end{aligned}
\label{eq:rms_rotation_commutation}
\end{equation}

Thus, $R_D$ can be moved before the affine-free normalization and fused
into the preceding projection as $W_cR_D$.

\subsection{Fusing Independent Draft Rotation into Existing Projections}
\label{app:fused_path}

Consider the \emph{reparameterized full-precision graph} with affine
scales absorbed into downstream weights.
Let $\mathbf{Z}_{\mathrm{run}}$ and $\mathbf{Z}_{\mathrm{fuse}}$ denote
the interface outputs of the explicit runtime-rotation and fused paths,
respectively.
The concatenated input dimension is $d_{\mathrm{in}}=\sum_i d_i$, and
the draft residual dimension is $d_D$.
The block-diagonal matrix of per-source target rotations is
$\overline{R}_T\in\mathbb{R}^{d_{\mathrm{in}}\times d_{\mathrm{in}}}$,
with $W_c\in\mathbb{R}^{d_{\mathrm{in}}\times d_D}$ and
$R_D\in\mathbb{R}^{d_D\times d_D}$.
Writing the weight in Equation~\ref{eq:independent_draft_fusion} as
$W_c^{\mathrm{base}}=\overline{R}_T^\top W_cR_D$, we obtain
\begin{equation}
\begin{aligned}
\mathbf{Z}_{\mathrm{run}}
&=\mathcal{N}\!\left(
(\widetilde{\mathbf{H}}\overline{R}_T^\top)W_c
\right)R_D\\
&=\mathcal{N}\!\left(
(\widetilde{\mathbf{H}}\overline{R}_T^\top)W_cR_D
\right)\\
&=\mathcal{N}\!\left(
\widetilde{\mathbf{H}}W_c^{\mathrm{base}}
\right)
=\mathbf{Z}_{\mathrm{fuse}}.
\end{aligned}
\label{eq:aligned_ptq_fusion}
\end{equation}

Combined with Equation~\ref{eq:rms_affine_absorption}, this fusion also
preserves the original downstream output with the affine scale included.
Source scaling is incorporated through cancellation between $S$ applied
to activations and $S^{-1}$ applied to weights.
These transformations fuse the input and output basis changes into the
existing projection; RMS normalization, activation quantization, and
architecture-specific online Hadamard transforms remain in the execution
path.
The equivalence holds before clipping and quantization. After
quantization, in general,
\begin{equation}
Q_A(xR)Q_W(R^\top W)\neq Q_A(x)Q_W(W).
\label{eq:quantized_interface_nonequivalence}
\end{equation}
The derivation establishes the equivalence of the reparameterized
full-precision computations, not identical low-bit predictions.

\subsection{Basis Consistency under SpinQuant}
\label{app:rotation_families}

The basis mismatch in Equation~\ref{eq:app_unaligned_error} changes the
projection output even before quantization.
All W4A4 draft configurations in this paper therefore start from Aligned
PTQ, which incorporates the target rotation into the feature projection
weight.
Table~\ref{tab:component_ablation} in
Appendix~\ref{sec:component_ablation} reports ablations of source scaling,
clipping, and rotation optimization for the remaining acceptance gap.
These evaluations use the same prompts as
Tables~\ref{tab:al_ablation} and \ref{tab:eagle3_al}.

\subsection{Architecture-Specific Fusion: EAGLE-3}
\label{app:eagle3_architecture}
This subsection and the next describe fusion along the feature paths and
prediction heads of EAGLE-3 and DSpark.
Table~\ref{tab:model_setup} lists the checkpoints, quantizers, data, and
execution settings for all three architectures.

EAGLE-3 concatenates hidden features from three target layers and projects
them to the draft hidden dimension.
The projected target feature and the token embedding are separately
normalized with RMSNorm, then concatenated and passed directly to the
Q/K/V projections.
Let $W_f$ denote the target feature projection, corresponding to $W_c$ in
the main text:
\begin{equation}
\begin{aligned}
\mathbf{H}_E
&=[\mathbf{h}_{\ell_1},\mathbf{h}_{\ell_2},\mathbf{h}_{\ell_3}],\\
\mathbf{f}_T&=\mathbf{H}_E W_f,\\
\mathbf{u}
&=[\operatorname{RMSNorm}_{e}(\mathbf{e}),
   \operatorname{RMSNorm}_{h}(\mathbf{f})].
\end{aligned}
\label{eq:app_eagle3_interface}
\end{equation}

The first forward pass uses the target feature,
$\mathbf{f}=\mathbf{f}_T$; recurrent passes instead use the hidden
feature from the preceding draft forward pass.
The projection $W_f$ that combines the three target features is distinct
from the Q/K/V projections that consume the concatenated embedding and
hidden feature.
Our configuration extracts target features at $h_2,h_{16},h_{29}$.

Let ${\overline{R}_T=\operatorname{blkdiag}(R_T,R_T,R_T)}$ denote the
block-diagonal rotation of the concatenated target features, and let
$S_E=\operatorname{blkdiag}(\alpha_1I,\alpha_2I,\alpha_3I)$ denote their
block-diagonal source scaling.
Writing $\widetilde{\mathbf{H}}_E=\mathbf{H}_E\overline{R}_T$, we apply
\begin{equation}
\begin{aligned}
W_f^{\mathrm{FL}}
&=S_E^{-1}\overline{R}_T^\top W_fR_D,\\
(\widetilde{\mathbf{H}}_E S_E)W_f^{\mathrm{FL}}
&=\mathbf{f}_T R_D
\end{aligned}
\label{eq:app_eagle3_fc_fusion}
\end{equation}
to the target feature projection.
The source scales act on this projection's three feature blocks.
The QSD configuration in Table~\ref{tab:opt_config} uses
$\alpha^\star=(1.5162,1.1204,0.5887)$ ($\prod_j\alpha_j^\star=1$),
selected at the initial Hadamard basis $R_{D,0}$.
A shared clipping ratio $c^\star=0.70$ is applied to the 8 A4 sites:
the feature projection, Q/K/V, O, and gate/up/down.
At the same basis, this grid value minimizes final hidden-state NMSE relative
to the 16-bit draft.
The source scales and clipping ratio are fixed before rotation
optimization and are not reselected afterward.

The embedding and recurrent hidden feature share the draft residual
rotation $R_D$.
Let $\mathbf{u}_0=[\mathcal{N}_e(\mathbf{e}),\mathcal{N}_h(\mathbf{f})]$
denote their concatenation without affine scales, and define
$B_D=\operatorname{blkdiag}(R_D,R_D)$ and
$\Gamma_{eh}=\operatorname{blkdiag}(\Gamma_e,\Gamma_h)$.
The Q/K/V \emph{input-basis transformation} is
\begin{equation}
\begin{aligned}
\widetilde{\mathbf{u}}&=\mathbf{u}_0 B_D,\\
W_j^{\mathrm{in\mbox{-}fuse}}&=B_D^\top\Gamma_{eh}W_j,
\qquad j\in\{Q,K,V\},\\
\widetilde{\mathbf{u}}W_j^{\mathrm{in\mbox{-}fuse}}
&=\mathbf{u}_0\Gamma_{eh}W_j
\end{aligned}
\label{eq:app_eagle3_qkv_fusion}
\end{equation}
and is combined with $R_2$ on V/O and a fixed Hadamard transform at the
MLP down-projection input.
The learned residual rotation $R_D$ is incorporated consistently into the
target feature projection, embedding, first and recurrent paths, and
draft-side weights.

\subsection{Architecture-Specific Fusion: DSpark}
\label{app:dspark_architecture}
\noindent\textbf{Architecture and prediction heads.}
Our DSpark configuration uses Qwen3-4B as the target, with W4A4
quantization and SpinQuant rotations \citep{liu2024spinquant}.
The draft basis is initialized with Adapt Rotation (msModelSlim; \citealp{msmodelslim2026adaptrotation}).
DSpark combines a parallel backbone that consumes target hidden features
with a lightweight sequential head \citep{cheng2026dspark}.
With the Markov head, the draft distribution is
\begin{equation}
q_k(v\mid x_{k-1},H)
=\operatorname{softmax}_{v}\!\left(U_k+B(x_{k-1},\cdot)\right),
\qquad
B(x_{k-1},\cdot)=W_1[x_{k-1}]W_2,
\label{eq:dspark_markov_logits}
\end{equation}
where $U_k$ denotes the backbone's base logits, $H$ the target hidden
feature, $W_1$ and $W_2$ the two factors of the rank-256 Markov head, and
$x_0$ the target-provided anchor.
The confidence head estimates an acceptance score from the backbone
hidden state and the previous token's Markov embedding
\citep{cheng2026dspark}.
This score is distinct from both the QSD distribution overlap $a_{i,d}$
and the empirical conditional acceptance $A_k$ in
Table~\ref{tab:dspark_conditional_acceptance}.
Our main comparison uses fixed-length proposals with threshold 0 and no
confidence-based pruning.

\noindent\textbf{Consistent rotation across draft prediction paths.}
We apply the input and output basis transformations from
Section~\ref{sec:reparameterization} to the target feature projection.
Any additional consumer of the hidden state must account for the same
basis change.
For example, if the confidence score is
$s_k=\sigma(h_k w_h+e_{k-1}w_e)$ and the backbone hidden state is represented
as $h_k'=h_kR_D$, then $w_h'=R_D^\top w_h$ preserves the original score.
The hidden-space rotation is not applied directly to the vocabulary-space
transition bias.
Numerical checks of the target-rotation fold, interface feature
projection, and context K/V fusion for DSpark are reported in
Appendix~\ref{app:fusion_audit}.

\subsection{Numerical Fusion Audit}
\label{app:fusion_audit}

Folding the DSpark target rotation in fp32 yields a logit relative error
of $4.7\times10^{-6}$, top-1 agreement of 1.000, and matching greedy
generations in 8/8 tested cases.
For the interface feature projection and context K/V, fp64 comparisons
that include the initial draft basis $R_{D,0}$ yield a relative error of
at most $3.7\times10^{-14}$.
These checks assess numerical parity between explicit transformations
and fused weights.

For DSpark, rotations, the reciprocal scale $1/S$, and norm gains are
folded offline, and fusion reduces the draft GEMM count from 46 to 26.
The existing online O/down Hadamard transforms are integrated into the
A4 quantization kernel.

For DFlash and EAGLE-3, we fold the seed-0, step-400 rotations learned
with range-first QSD and audit them on CPU.
DFlash stores $R_D$ and its five $R_2$ matrices in fp32.
The orthogonality error $\max|R^\top R-I|$ is $1.1\times10^{-6}$ for
$R_D$ and at most $1.8\times10^{-6}$ for the $R_2$ matrices.
Folding $R_C{=}R_D$ into the output side of $W_c$ agrees with explicitly
applying the rotation after the projection, with an fp64 relative error
of $1.0\times10^{-15}$.
Using the deployment fp32 fold yields an output difference of
$2.2\times10^{-7}$.
Deviations from the original computation due to folding are limited by
the rotation's orthogonality error; across the 45 folds in $W_c$, the
context K/V views, and the draft layers, the fp64 relative error is at
most $1.5\times10^{-6}$.

For EAGLE-3, $R_D$ has $\max|R^\top R-I|=1.4\times10^{-6}$.
The feature-projection fold has an fp64 identity error of
$8.9\times10^{-16}$ and an output error of $2.3\times10^{-4}$ under the
deployment order of fp64 folding followed by fp16 storage.
Across the 11 folds in Q/K/V (embedding and hidden halves), O,
gate/up/down, and the LM head, the fp16 storage error is at most
$2.1\times10^{-4}$, and the fp64 difference from the original computation
is at most $1.6\times10^{-6}$.

These checks validate the numerical consistency of the reported
full-precision transformations and their offline weight fusion.

For both architectures, rotations are folded offline, while
activation-side source scaling and clipping are handled within the
existing A4 quantization kernel.
No kernel launches are added relative to Aligned PTQ: for speculative
cycles with the same workload, the Aligned PTQ/FLASHLight counts are
632/632 for DFlash and 1005/1005 for EAGLE-3.
These counts were measured on an earlier checkpoint.
Rotation and range values are folded into weights or passed as kernel
arguments, so launch counts are determined by the execution graph; the
reported counts also apply to the range-first checkpoint.
The DFlash draft's 46 W4A4 linear operators execute as 26 GEMM launches
per draft step.
Unlike in DSpark, the online $R_4$ Hadamard transform remains in separate
launches, with the same launch count as in Aligned PTQ.

\FloatBarrier
\section{Interface Range Calibration}
\label{app:range_calibration}

This section first examines draft activation outliers before rotation,
motivating draft rotation while highlighting the effects of large-norm
tokens that rotation alone may not resolve.
We then describe the shared A4 grid of the concatenated interface and the
calibration procedures, selected values, and diagnostics for source scaling
and clipping.
FLASHLight selects these range parameters at the initial draft basis and
fixes them before rotation optimization.

\subsection{Activation Outliers in the Quantized Draft}
\label{app:draft_outliers}
\label{sec:draft_outliers}

\begin{figure}[!htbp]
\centering
\IfFileExists{figures/fig8_draft_activation_outliers.pdf}{%
\includegraphics[width=\linewidth]{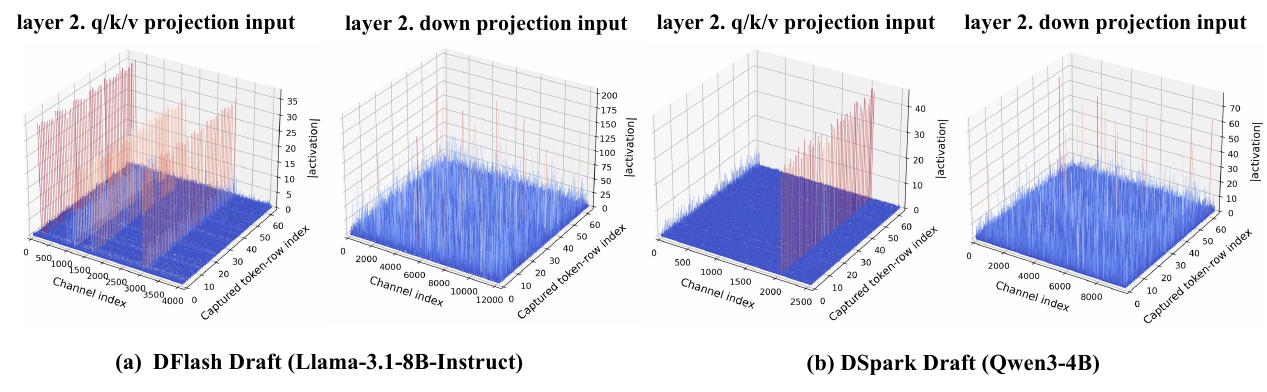}%
}{%
\fbox{\parbox{0.94\linewidth}{\centering
Draft activation distributions before rotation\\
DFlash / DSpark layer 2: Q/K/V and down-projection inputs}}%
}
\caption{Draft activation distributions before rotation.
(a) Q/K/V- and down-projection inputs in layer 2 of the DFlash draft
(Llama-3.1-8B-Instruct).
(b) The corresponding inputs in layer 2 of the DSpark draft (Qwen3-4B).
Both drafts exhibit channel-wise outliers and massive activations,
highlighting the need to address activation distributions for low-bit
quantization.}
\label{fig:draft_activation_outliers}
\vspace{-10pt}
\end{figure}

Like target LLMs, drafts exhibit channel-wise outliers and very large
activations (massive activations)
(Figure~\ref{fig:draft_activation_outliers}).
These values can widen the quantization range and reduce the resolution
available for the remaining values.
Rotation mitigates this effect by redistributing activations concentrated
in individual channels \citep{ashkboos2024quarot,liu2024spinquant}.
However, rotation preserves token norms, so the effects of large-norm
tokens may persist even after channel concentration is reduced.

\subsection{Shared A4 Grid of the Concatenated Interface}
\label{app:interface_grid}

Features from different target layers have heterogeneous ranges, but
per-token A4 quantization assigns the concatenated sources a shared scale
and, for asymmetric quantization, a shared zero point.
For a token $t$ with quantization range $[\ell_t,u_t]$, asymmetric A4
has grid spacing
\begin{equation}
\Delta_t=\frac{u_t-\ell_t}{2^4-1}
\label{eq:motivation_shared_grid}
\end{equation}
whereas DSpark's symmetric A4 uses
$\Delta_t=\max_j|x_{t,j}|/(2^3-1)$, with $x_{t,j}$ denoting the elements
of token $t$.
In both cases, all sources for a token share the same grid.
When a large-range source or a few extreme values determine the overall
range, smaller-range sources occupy only a few quantization levels
(Figure~\ref{fig:concatenated_feature_sensitivity}).

\subsection{Source Scaling: Calibration and Selected Scales}
\label{app:scaling}
\label{app:scaling_calibration}

We select one positive scalar $\alpha_i$ per source, shared across all
tokens.
Table~\ref{tab:app_scaling_parameters} lists the selected $S^\star$ and
the reconstruction objective values recorded for each architecture.
The scales are selected at the initial draft basis $R_{D,0}$ with $c=1$
and fixed during rotation optimization and deployment.
For DFlash and DSpark, $S^\star$ lies on the $2^{\nu/4}$ lattice, with
$\nu=(8,8,6,2,-1)$ and $(13,11,7,6,0)$, respectively.
On the DSpark range-calibration data, per-source RMS values at the feature
projection input span 0.25--9.97, indicating substantial differences
across sources.

\begin{table}[!htbp]
\centering
\small
\caption{Source scales selected by FLASHLight at the initial basis
$R_{D,0}$ and the corresponding reconstruction objectives.
For DFlash and DSpark, $\mathcal J_{\mathrm{proj}}$ in
Equation~\ref{eq:app_scaling_objective} is evaluated on calibration rows
excluding attention-sink positions: positions 0 and 1 for DFlash and
position 0 for DSpark (68{,}990 rows from 178 prompts and 39{,}754 rows
from 96 prompts, respectively).
EAGLE-3 reports feature-projection output NMSE after per-token RMS
normalization and application of the hidden-norm gain, evaluated on
15 validation rows (1{,}882 tokens).
The last column holds $S^\star$ fixed and applies the deployment clipping
ratio $c^\star$; it is not reported for EAGLE-3, whose $c^\star$ is selected
using final hidden-state NMSE.}
\label{tab:app_scaling_parameters}
\begin{tabular}{llrrr}
\toprule
Architecture & Scaling factors $S^\star$ ($\alpha^\star$) & $S=I$ ($\alpha=1$) & $S^\star$ ($\alpha^\star$) & $S^\star,c^\star$\\
\midrule
DFlash & $(4.0000,\,4.0000,\,2.8284,\,1.4142,\,0.8409)$ & 0.0524 & 0.0162 & 0.0122\\
EAGLE-3 & $(1.5162,\,1.1204,\,0.5887)$ & 0.0927 & 0.0388 & --\\
DSpark & $(9.5137,\,6.7272,\,3.3636,\,2.8284,\,1.0000)$ & 0.1803 & 0.0554 & 0.0365\\
\bottomrule
\end{tabular}
\end{table}

Let $X$ denote the calibration activation matrix and
$W_{b,0}=\overline R_T^\top W_cR_{D,0}$ the projection weight at the
initial basis. The scaling objective is
\begin{equation}
\mathcal{J}_{\mathrm{proj}}(S)
=
\frac{
\left\|
Q_A^{(1)}(XS)Q_W(S^{-1}W_{b,0})-XW_{b,0}
\right\|_F^2}
{\|XW_{b,0}\|_F^2+\epsilon_{\mathrm{cal}}}.
\label{eq:app_scaling_objective}
\end{equation}

The reference $XW_{b,0}$ is independent of the candidate, and the objective
jointly captures activation and weight quantization errors.
For candidates evaluated on the same tensor, normalization by the fixed
reference norm leaves the minimizer unchanged relative to tensor-level MSE.
DSpark searches this objective using coordinate descent (2 passes) on the
$2^{\nu/4}$ lattice, starting from $S=I$.
For DFlash, we re-evaluate 160 fixed $S$ candidates on 178 prompts.
These candidates include the result of the same coordinate-descent
procedure on a separate 96-prompt pool and half-octave lattice points.
The deployment choice $S^\star$ has the lowest evaluated objective in
both searches.
EAGLE-3 uses Adam to minimize feature-projection output NMSE after
per-token RMS normalization and application of the hidden-norm gain,
subject to $\prod_i\alpha_i=1$.

Inputs for distribution analysis and calibration are collected at the
corresponding fusion and quantization sites.
For EAGLE-3, $\alpha$ is calibrated using up to 128 tokens from each of
97 rows in the 112-row corpus (12{,}330 tokens) and validated on the
remaining 15 rows (1{,}882 tokens).
The distribution figures use all 112 rows.

\subsection{Source Scaling versus Per-Channel Calibration}
\label{app:scaling_comparison}

At DFlash's initial draft basis $R_{D,0}$, we compare 5-block source scaling with SmoothQuant-style per-channel scaling
\citep{xiao2023smoothquant}.
For feature-projection input channel $j$, the per-channel scale is
$s_j=\max_t|X_{tj}|^{\lambda}/\max_o|(W_{b,0})_{jo}|^{1-\lambda}$,
where $t$ ranges over tokens at position 2 or later and $\lambda$ denotes
the SmoothQuant migration strength.
We multiply activation channel $j$ by $1/s_j$ and row $j$ of $W_{b,0}$
by $s_j$.
Table~\ref{tab:scaling_comparison} reports $\mathcal J_{\mathrm{proj}}$
at $c=1$ on the 96-prompt calibration pool, which is disjoint from the
178-prompt range-search pool.

\begin{table}[!htbp]
\centering
\caption{$\mathcal J_{\mathrm{proj}}$ by scaling parameterization at the
initial draft basis $R_{D,0}$ with $c=1$.
``Sink excluded'' uses 36{,}521 tokens after excluding positions 0 and 1;
``All tokens'' uses all 36{,}713 tokens.
The SmoothQuant-style rows do not benchmark the official SmoothQuant
implementation.}
\label{tab:scaling_comparison}
\begin{tabular}{lrrr}
\toprule
Scaling configuration & Scalars & Sink excluded & All tokens\\
\midrule
None ($S=I$) & -- & 0.0521 & 0.0330\\
SmoothQuant-style per-channel, $\lambda=0.50$ & 20{,}480 & 0.0160 & 0.1092\\
SmoothQuant-style per-channel, $\lambda=0.75$ & 20{,}480 & 0.0154 & 0.1794\\
SmoothQuant-style per-channel, $\lambda=0.85$ & 20{,}480 & 0.0158 & 0.2333\\
Source scaling (5-block, $S^\star$) & 5 & 0.0162 & 0.0454\\
\bottomrule
\end{tabular}
\end{table}

On the sink-excluded selection population, per-channel scaling achieves
an objective 1.1--4.9\% lower than that of $S^\star$; source scaling
therefore does not outperform it on this objective.
Both reduce the objective by 69--70\% relative to $S=I$, with the
5-block parameterization achieving this reduction using only 5 scalars.
When attention-sink tokens are included, however, the per-channel
objective is 2.4--5.1 times that of $S^\star$; both procedures select
scales using sink-excluded tokens.
Because unconstrained per-channel scaling can represent block scaling,
this comparison concerns the transformations selected by the respective
procedures, not the superiority of either parameter space.
We do not measure acceptance for per-channel scaling and therefore draw
no conclusion about the end-to-end superiority of either parameterization
or the effect of verifier-guided rotation from this comparison.

\begin{figure}[!htbp]
\centering
\includegraphics[width=\columnwidth]{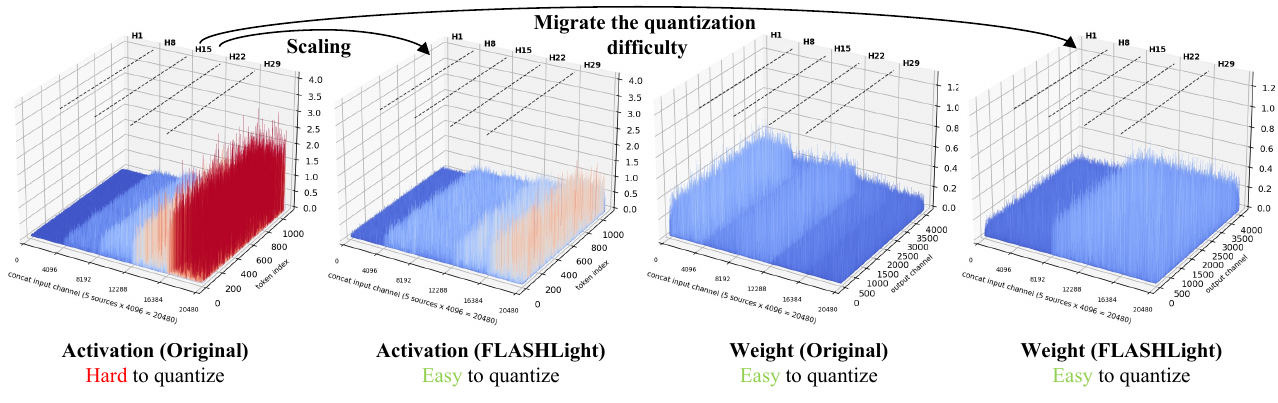}
\caption{
Activation and weight magnitudes at the DFlash feature projection
(Llama-3.1-8B-Instruct), before ($S=I$) and after ($S^\star$) source
scaling at the initial draft basis $R_{D,0}$.
Activations are from positions 2 and later in the 96-prompt calibration
pool; weights are the full-precision inputs to the W4 quantizer.
Source scaling preserves the full-precision projection output while
adjusting range allocation on the low-bit grid shared by heterogeneous
sources.
}
\label{fig:m1_overview}
\end{figure}

\subsection{Before and After Scaling}
\label{app:scaling_distributions}

\begin{figure}[!htbp]
\centering
\includegraphics[width=\columnwidth]{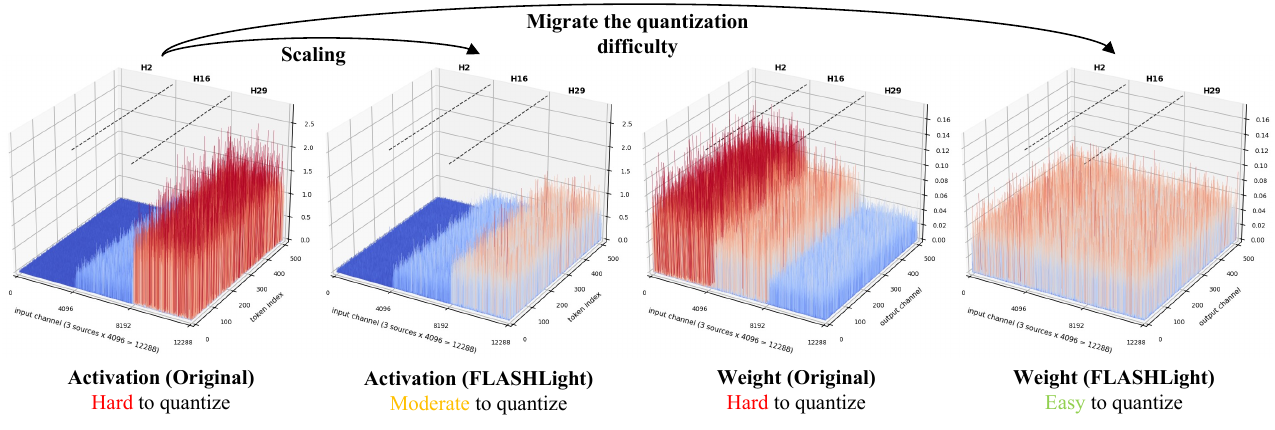}
\caption{
Distributions at the EAGLE-3 feature projection before ($\alpha=1$) and
after ($\alpha^\star$) source scaling at the initial Hadamard draft basis.
Activation magnitudes for the three feature blocks are shown alongside
weights after reciprocal scaling.
Because the block-wise magnitude ordering is reversed between activations
and weights, $\alpha^\star$ reduces the imbalance across blocks on both
sides.
}
\label{fig:app_eagle3_scaling}
\end{figure}

To assess source-wise range allocation, we fix the initial draft basis
$R_{D,0}$ and compare $S=I$ with the deployment choice $S^\star$.
Both conditions use the same activation samples and start from the same
projection weight, without clipping ($c=1$).
Figures~\ref{fig:m1_overview} (DFlash) and
\ref{fig:app_eagle3_scaling} (EAGLE-3) show both the activation
distributions and the weight distributions after reciprocal scaling.

On the data used in these figures, with attention-sink positions
(positions 0 and 1) excluded, source scaling reduces the W4A4-versus-FP
projection NMSE from 0.0521 to 0.0162 for DFlash (36{,}521 tokens) and
from 0.0881 to 0.0365 for EAGLE-3 (13{,}988 tokens).
Including sink positions reverses this trend: the all-token NMSE
increases from 0.0330 to 0.0454 for DFlash and slightly from 0.0109 to
0.0111 for EAGLE-3.
These all-token values are dominated by sink tokens, which account for
less than 2\% of tokens and incur greater error after source scaling.
DFlash and DSpark exclude sink positions from the range-search objective,
so projection errors on sink tokens do not influence the selection of
$S^\star$.

\subsection{Clipping: Per-Token Activation Quantization}
\label{app:clipping_quantizer}

Let $\mathbf{x}=(x_1,\ldots,x_N)$ denote an activation row and
$c\in(0,1]$ the clipping ratio.
We set the token's lower and upper bounds to
\begin{equation}
\ell=c\min\!\left(\min_i x_i,0\right),
\qquad
u=c\max\!\left(\max_i x_i,0\right)
\label{eq:app_clip_bounds}
\end{equation}

The choice $c=1$ retains the original range, whereas $c<1$ moves both
bounds toward the origin.
A single clipping ratio does not impose $\ell=-u$; the quantizer remains
asymmetric.

DFlash and EAGLE-3 use 16 unsigned 4-bit codes, $0,\ldots,15$.
For a row with $u>\ell$, quantization and reconstruction are computed as
\begin{equation}
\begin{aligned}
\Delta&=\frac{u-\ell}{15},
&z&=\operatorname{round}\!\left(-\frac{\ell}{\Delta}\right),\\
q_i&=\operatorname{clip}\!\left(
\operatorname{round}\!\left(\frac{x_i}{\Delta}\right)+z,0,15
\right),
&\widehat{x}_i&=\Delta(q_i-z)
\end{aligned}
\label{eq:app_asymmetric_quantizer}
\end{equation}

All channels in a row share $\Delta,z$.
For an all-zero row, the implementation's zero-range guard returns
reconstructed values of 0.
Rounding the zero point gives actual reconstruction endpoints of
$-\Delta z$ and $\Delta(15-z)$.
Thus, for DFlash and EAGLE-3, $Q_A^{(c)}$ in the main text includes the
integer saturation and dequantization in
Equation~\ref{eq:app_asymmetric_quantizer}.

DSpark uses symmetric per-token quantization for both its W4A4 target
and draft.
With row scale $s=c\max_i|x_i|/7$, it computes
$q_i=\operatorname{clip}(\operatorname{round}(x_i/s),-8,7)$ and
$\widehat{x}_i=sq_i$ using 16 signed codes.
Here too, the clipping ratio scales the range by $c$.

\subsection{Clipping Calibration and Deployment Scope}
\label{app:clipping_calibration}
\label{app:clipping}

Table~\ref{tab:app_clipping_scope} lists the clipping settings selected
at the initial draft basis and fixed for rotation optimization and
deployment.
The subsequent diagnostics use the same settings, and the remaining QSD
training settings follow Table~\ref{tab:opt_config}.
For each architecture, the target clipping settings remain unchanged
whether or not draft clipping is applied.
Projections sharing an activation, such as Q/K/V, reuse the same
quantized activation.

\begin{table}[!htbp]
\centering
\small
\caption{Draft clipping settings for FLASHLight. Sites are counted by
logical linear-operator inputs.}
\label{tab:app_clipping_scope}
\begin{tabular}{lcp{0.58\linewidth}}
\toprule
Architecture & $c^\star$ & Clipped draft inputs\\
\midrule
DFlash & 0.70 & Feature projection input only (the other 45 draft sites use $c=1$)\\
EAGLE-3 & 0.70 & 8 sites: feature projection, Q/K/V, O, and gate/up/down\\
DSpark & 0.60 & Feature projection input only (the other 45 draft sites use $c=1$)\\
\bottomrule
\end{tabular}
\end{table}

With $S^\star$ fixed, DFlash and DSpark select the feature-projection
input ratio $c$ that minimizes $\mathcal J_{\mathrm{proj}}$ over a
10-point grid (1.00--0.60).
For DFlash, $\mathcal J_{\mathrm{proj}}$ decreases from 0.0162 at $c=1$
to 0.0122 at $c=0.70$, then increases to 0.0124 at $c=0.65$.
For DSpark, the best tested value, $c=0.60$ (0.0365), is the grid's lower
bound; smaller values of $c$ were not explored.

EAGLE-3 selects the clipping ratio shared across its 8 sites using the
full draft's final hidden-state NMSE relative to the 16-bit draft.
On the 11-point grid (0.50--1.00), the NMSE values at $c=0.65,0.70,0.75$
are $0.22183,0.20368,0.20616$ on the calibration rows and
$0.21804,0.20008,0.20239$ on the validation rows.
Both sets attain their lowest NMSE at $c=0.70$, which is used during
range-first rotation optimization and deployment.
Clipping is selected by reconstruction error, not by maximizing the code
entropy $H(Q)$ or efficiency $\eta$ defined in
Appendix~\ref{app:code_efficiency}.

\subsection{Code Occupancy, Entropy, and Efficiency}
\label{app:code_efficiency}

We compute the code histogram by quantizing each token with its own
$\Delta,z$ (scale $s$ for DSpark), then pooling the codes of the analyzed
activation elements.
For DSpark, signed codes are reindexed as $k=q+8$, mapping
$q=-8,\ldots,7$ to $k=0,\ldots,15$.
Let $N_{\mathrm{all}}$ denote the total number of elements and $n_k$ the
count for code $k$. Then
\begin{equation}
p_k=\frac{n_k}{N_{\mathrm{all}}}
=\frac{1}{N_{\mathrm{all}}}
\sum_i\mathbf{1}[q_i=k],
\qquad
\sum_{k=0}^{15}p_k=1.
\label{eq:app_code_occupancy}
\end{equation}

Each bar in Figure~\ref{fig:app_clipping_occupancy} represents $p_k$.

The Shannon entropy \citep{shannon1948mathematical} of the code-occupancy
distribution and its normalized efficiency are
\begin{equation}
\begin{aligned}
H(Q)&=-\sum_{k=0}^{15}p_k\log_2p_k,
&0&\leq H(Q)\leq4,\\
\eta&=\frac{H(Q)}{\log_2 16}=\frac{H(Q)}{4},
&\eta(\%)&=100\frac{H(Q)}{4}
\end{aligned}
\label{eq:app_entropy_efficiency}
\end{equation}

We use $0\log_2 0=0$.
If all activations map to one code, $H=0$; uniform use of all 16 codes
gives $H=4$ and $\eta=1$.
For a general $b$-bit quantizer, $\eta=H/b$.

The \emph{effective number of codes}, corresponding to a uniform
distribution with the same entropy, is
\begin{equation}
N_{\mathrm{eff}}=2^{H(Q)}
\label{eq:app_effective_codes}
\end{equation}

This differs from the number of nonempty codes.
For the uniform distribution $U_k=1/16$, we also have
\begin{equation}
D_{\mathrm{KL}}^{(2)}(p\|U)=4-H(Q),
\qquad
\eta=1-\frac{D_{\mathrm{KL}}^{(2)}(p\|U)}{4},
\label{eq:app_entropy_uniform_kl}
\end{equation}
where $D_{\mathrm{KL}}^{(2)}$ uses base-2 logarithms.
A higher $\eta$ indicates more uniform code usage.
Because quantization parameters vary across rows ($\Delta,z$ for the
asymmetric quantizer), pooled entropy is not interpreted as the amount of
preserved feature information.

\subsection{Observed Code-Utilization Changes}
\label{app:clipping_results}

\begin{figure}[!htbp]
\centering
\includegraphics[width=\linewidth]{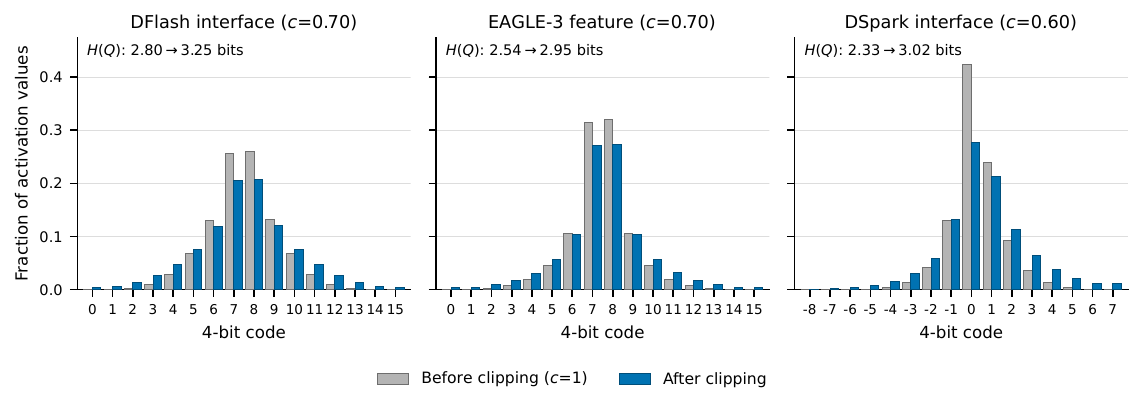}
\caption{
Pooled code occupancy under controlled clipping.
Each panel compares the 16-code proportions obtained from identical
activation samples with $c=1$ (gray) and the deployment ratio $c^\star$
(blue), at the initial draft basis and deployment source scales
($S^\star$; $\alpha^\star$ for EAGLE-3).
Attention-sink rows are excluded.
DFlash and EAGLE-3 show asymmetric per-token codes $0,\ldots,15$;
DSpark shows symmetric per-token codes $-8,\ldots,7$.
}
\label{fig:app_clipping_occupancy}
\end{figure}

Table~\ref{tab:app_code_efficiency} reports the effect of changing only
the clipping ratio from $c=1$ to its deployment value $c^\star$.
The initial draft basis $R_{D,0}$, deployment scales $S^\star$, input
samples, and W4 weights are fixed.
Figure~\ref{fig:app_clipping_occupancy} shows the corresponding
proportions of the 16 codes.
For each architecture, we collect 8{,}192 feature-projection input rows
(2{,}048 per dataset) from the first 40 prompts of each of the four
evaluation datasets, pooling prompt-ingestion and decode events.
These captures are used only for diagnostics, not for range calibration.
Attention-sink rows are excluded: positions 0 and 1 of each prompt-turn
for DFlash, the first row of each prompt-turn for EAGLE-3, and position 0
for DSpark (74, 35, and 36 rows, respectively).
Sites and ratios are specified in Appendix~\ref{app:clipping_calibration}.

\begin{table}[!htbp]
\centering
\small
\caption{
Code utilization before and after clipping on identical activation
samples. Arrows indicate changes from $c=1$ to the listed deployment
ratio $c^\star$; attention-sink rows are excluded.
}
\label{tab:app_code_efficiency}
\begin{tabular}{lcccc}
\toprule
Projection & $c^\star$ & $H(Q)$ (bits) & $\eta$ (\%) & $N_{\mathrm{eff}}$\\
\midrule
DFlash interface & 0.70 & $2.8009\to3.2511$ & $70.0\to81.3$ & $6.97\to9.52$\\
EAGLE-3 interface & 0.70 & $2.5437\to2.9492$ & $63.6\to73.7$ & $5.83\to7.72$\\
DSpark interface & 0.60 & $2.3310\to3.0202$ & $58.3\to75.5$ & $5.03\to8.11$\\
\bottomrule
\end{tabular}
\end{table}

Normalized efficiency increases by 11.3, 10.1, and 17.2 percentage
points for DFlash, EAGLE-3, and DSpark, respectively.
Entropy increases by approximately 0.41--0.45 bits for DFlash and
EAGLE-3 and by 0.69 bits for DSpark.
Only 0.42\%, 0.48\%, and 0.89\% of activations are clipped in DFlash,
EAGLE-3, and DSpark, respectively, all below 1\%.
These observations are consistent with allowing saturation in a small
fraction of the tails to improve resolution in the central region.

\subsection{Reconstruction Quality under Controlled Clipping}
\label{app:clipping_error}

The clipping rate is
$N_{\mathrm{all}}^{-1}\sum_i\mathbf{1}[x_i<\ell_i\ \text{or}\ x_i>u_i]$,
whereas the boundary-code rate is $p_0+p_{15}$ (the combined proportion
of codes $-8$ and $7$ for DSpark).
Both are distinct from entropy.
Stronger clipping can improve code utilization while increasing tail
saturation error, so reconstruction error and AL are evaluated separately.

To isolate clipping's effect on the projection output, we fix the
deployment scales $S^\star$ and initial draft basis $R_{D,0}$.
Within this subsection, let $X=\widetilde{\mathbf H}S^\star$ denote the
scaled input and
$W_c^{\mathrm{range}}=(S^\star)^{-1}\overline R_T^\top W_cR_{D,0}$ the
corresponding weight.
Holding $\overline W=Q_W(W_c^{\mathrm{range}})$ fixed in both conditions,
we compute
\begin{equation}
\begin{aligned}
\operatorname{NMSE}_A(c)
&=\frac{\|Q_A^{(c)}(X)-X\|_F^2}
{\|X\|_F^2+\epsilon_{\mathrm{cal}}},\\
\operatorname{NMSE}_{\mathrm{proj}\mid W4}(c)
&=\frac{\|
Q_A^{(c)}(X)\overline W-X\overline W
\|_F^2}
{\|X\overline W\|_F^2+\epsilon_{\mathrm{cal}}}
\end{aligned}
\label{eq:app_clipping_nmse}
\end{equation}

The second metric uses full-precision activations passed through the
same W4 weight as its reference, isolating the effect of activation
quantization with the quantized weight fixed.
By contrast, the reference for the full W4A4 error is
$XW_c^{\mathrm{range}}$.

\begin{table}[!htbp]
\centering
\small
\caption{
Activation and projection NMSE before and after clipping
(Equation~\ref{eq:app_clipping_nmse}).
All three rows are clip-only comparisons with the initial draft basis and
deployment scales $S^\star$ fixed; only $c$ changes from $1$ to $c^\star$.
Attention-sink rows are excluded.
Reduction denotes the relative decrease in
$\operatorname{NMSE}_{\mathrm{proj}\mid W4}$.
}
\label{tab:app_clipping_nmse}
\begin{tabular}{lcccr}
\toprule
Projection & $c^\star$ & $\operatorname{NMSE}_A$ & $\operatorname{NMSE}_{\mathrm{proj}\mid W4}$ & Reduction (\%)\\
\midrule
DFlash interface & 0.70 & $0.03182\to0.01709$ & $0.009559\to0.005355$ & 44.0\\
EAGLE-3 interface & 0.70 & $0.03702\to0.02203$ & $0.032345\to0.017188$ & 46.9\\
DSpark interface & 0.60 & $0.04673\to0.02041$ & $0.034523\to0.016791$ & 51.4\\
\bottomrule
\end{tabular}
\end{table}

All three rows vary only clipping.
Including attention-sink rows substantially changes the absolute values
of $\operatorname{NMSE}_{\mathrm{proj}\mid W4}$
(DFlash $0.030695\to0.017090$, EAGLE-3 $0.009077\to0.005067$, and
DSpark $0.131448\to0.048726$), but the relative reductions remain in
the same direction at 44.3\%, 44.2\%, and 62.9\%, respectively.
Because the prompt/decode mix and sample population differ across rows,
we do not directly compare their absolute NMSE values.

\FloatBarrier
\section{Verifier-Guided Rotation Optimization}
\label{app:rotation_learning}

This section specifies the distributions, gradients, and implementation of
the quantization-induced suffix decay (QSD) loss.
Matched comparisons that vary only the objective under the same range-first
conditions are reported in Appendix~\ref{app:ablations}; calibration-order
ablations are reported in Table~\ref{tab:rotation_order_objective}.

\subsection{Trainable Parameters and Quantized Forward}
\label{app:rotation_parameters}

Let $\Theta_T$ and $R_T$ denote the original target weights and rotation,
and $\Theta_D$ the original draft weights.
Range-first calibration selects source scaling and clipping at the initial
draft rotation.
With $S^\star,c^\star$ and $\Theta_T,R_T,\Theta_D$ fixed, we optimize only
the orthogonal draft rotations
$\mathcal{R}_D=\{R_r\}_{r\in\mathcal{I}}$.
The residual rotation $R_D$ is parameterized as
\begin{equation}
R_D=R_{D,0}D,
\qquad
D=\operatorname{Cayley}(A),\quad A^\top=-A
\label{eq:rotation_param}
\end{equation}
Depending on the architecture, we also optimize $R_2$ over the
attention-head dimension.
Writing the rotation-dependent effective weight as
\begin{equation}
W_{\mathrm{eff}}(\mathcal{R}_D)
=\operatorname{Fuse}
\bigl(\Theta_D,R_T,S^\star,\mathcal{R}_D\bigr)
\label{eq:app_effective_weight}
\end{equation}
we quantize both the current effective weight and the activations using
the deployment quantization rules in every forward pass, then compute the
draft distribution.
The range parameters remain fixed, but the W4 weight errors and the A4
errors of draft-internal activations can change as the rotations are updated.

We also apply $S^\star,c^\star$ along the path from target features to the
draft context or K/V, so that rotation optimization accounts for the
prediction effects of residual input error after calibration.
Frozen target features and logits can be cached for their corresponding
prefixes.
In contrast, draft context and K/V depend on the rotations being optimized
and must be computed using the current rotations.
Reusing draft K/V from a fixed earlier rotation would not implement the
same forward computation.

\subsection{Target--Draft Distributions at Anchor Positions}
\label{app:rotation_distributions}

Let $i$ index the prediction block and $d$ the draft position within it.
Multiple anchors may be selected from a single dataset row.
DFlash uses the token at sequence position $a_i$ as the anchor in slot 0
and predicts $K=9$ mask slots; slot 0 is excluded from the loss.
Let $\mathbf{l}_{T,i,d}$ and $\mathbf{l}_{D,i,d}(\mathcal{R}_D)$ denote
the verifier and draft logits at the compared position. Then
\begin{equation}
p_{i,d}=\operatorname{sg}\!\left[
\operatorname{softmax}(\mathbf{l}_{T,i,d})
\right],
\qquad
q_{i,d}(\mathcal{R}_D)
=\operatorname{softmax}\!\left(
\mathbf{l}_{D,i,d}(\mathcal{R}_D)
\right)
\label{eq:app_teacher_student}
\end{equation}
where $\operatorname{sg}$ denotes stop-gradient and the teacher is the
deployed quantized verifier.
Cached features and logits correspond to the prefixes used to generate them.

For DFlash, we obtain $p_{i,d}$ in
Equation~\ref{eq:app_teacher_student} by teacher-forcing the target's
greedy continuation.
The draft computes $q_{i,d}$ in parallel from the anchor, mask block, and
target features; preceding draft proposals are not provided as token inputs.
When using an autoregressive draft's own proposal path, we compare against
the distributions assigned by the verifier along that path.
In our EAGLE-3 setup, the current quantized draft generates a 6-node greedy
chain at each update using the current rotation and $S^\star,c^\star$.
At each node, the teacher is the W4A4 verifier distribution conditioned on
that path.

The overlap and TV over the common vocabulary are
\begin{equation}
\begin{aligned}
a_{i,d}
&=\sum_{v\in\mathcal V}
\min\!\left(p_{i,d}(v),q_{i,d}(v)\right),\\
\operatorname{TV}(p_{i,d},q_{i,d})
&=\frac12\sum_{v\in\mathcal V}
\left|p_{i,d}(v)-q_{i,d}(v)\right|
=1-a_{i,d}
\end{aligned}
\label{eq:app_overlap}
\end{equation}
For a reduced draft vocabulary, we map token IDs to the target vocabulary
and assign zero draft probability to unsupported tokens.
This zero extension differs from renormalizing the verifier distribution
within the draft subset.
Zero-support tokens can make full-vocabulary $\operatorname{KL}(p\|q)$
diverge, so KL-based comparisons must specify how support is handled.

\subsection{QSD Loss: Prefix Products and Shared Gradients}
\label{app:prefix_survival_objective}

At each anchor, the QSD loss in Equation~\ref{eq:qsd_loss} sums the prefix
products $P_{i,k}=\prod_{d=1}^{k}a_{i,d}$ and normalizes by the valid
length $K_i$.
The same overlap prefix-product structure is used in end-to-end TV
loss \citep{li2026breakingentropy}.
When all anchors have the same valid length $K$, QSD and end-to-end TV
loss normalized by draft length differ only by a rotation-independent
constant.
We use this objective to optimize rotations of a quantized draft while
keeping its original weights frozen.
Products are computed within each anchor and then averaged, without a
fixed per-position discount.

\noindent\textbf{Numerical computation and masks.}
Each anchor's valid mask $m_{i,d}$ forms a contiguous prefix.
Anchor/seed slots, padding, and positions outside the valid continuation
are excluded.
Let $\mathcal I_+$ denote the anchors with $K_i=\sum_d m_{i,d}>0$, and
let $N=|\mathcal I_+|$.
Verifier and draft probabilities and their overlaps are computed in fp32.
To reduce underflow, we compute prefix products as
\begin{equation}
P_{i,k}
=\exp\!\left(\sum_{d=1}^{k}\log\max(a_{i,d},10^{-30})\right)
\label{eq:survival_stable_product}
\end{equation}
and aggregate only terms with $k\leq K_i$.
A greedy mismatch does not trigger hard masking of subsequent positions:
the objective operates on soft overlaps.
Anchors of length 0 are excluded, and every remaining anchor has weight
$1/N$, regardless of its length.

\noindent\textbf{Dependence on the preceding prefix.}
For positive overlaps, let $\ell_{i,d}=-\log a_{i,d}$ and consider the
regime in which the numerical clamp is inactive.
The derivative of QSD with respect to the negative log-overlap is
\begin{equation}
\frac{\partial\mathcal L_{\mathrm{QSD}}}{\partial\ell_{i,d}}
=\underbrace{\frac1{N K_i}\sum_{k=d}^{K_i}P_{i,k}}_{b_{i,d}}
\label{eq:survival_log_gradient}
\end{equation}
An overlap contributes to every prefix term containing its position, so
$b_{i,d}$ depends on both the position and the overlap profile within the
anchor.
The derivative with respect to the overlap itself is
\begin{equation}
-\frac{\partial\mathcal L_{\mathrm{QSD}}}{\partial a_{i,d}}
=\frac1{N K_i}\left(\prod_{j<d}a_{i,j}\right)
\left(1+\sum_{k=d+1}^{K_i}\prod_{j=d+1}^{k}a_{i,j}\right)
\label{eq:survival_overlap_gradient}
\end{equation}
where an empty product equals 1.
Small preceding overlaps reduce the reward for the same improvement in a
later overlap.
This differs from assigning independent, fixed weights to later-position
losses.

Collecting all rotation generators into $\theta$, we obtain
\begin{equation}
\nabla_\theta\mathcal L_{\mathrm{QSD}}
=\sum_{i\in\mathcal I_+}\sum_{d=1}^{K_i}
b_{i,d}\,\nabla_\theta\ell_{i,d}
\label{eq:survival_shared_gradient}
\end{equation}
Gradients from different anchors and positions update the same rotation set.
For positive overlaps, $b_{i,d}$ is nonincreasing in $d$.
These coefficients therefore do not uniformly upweight later-position
negative-log-overlap terms.
Instead, QSD couples improvement at a later position to the overlaps along
the preceding prefix.
This derivative characterizes the weighting structure; its practical
effect is assessed under both greedy and stochastic acceptance rules
in Appendix~\ref{app:qsd_tv_comparison}. QSD yields its clearest
additional AL and TPS gains under full-distribution sampling on the
evaluated workloads. TV$_{\mathrm{an}}$ omits prefix coupling while
retaining the same anchor normalization
(Appendix~\ref{app:comparison_objectives}).

\noindent\textbf{Relation to measured acceptance.}
The identity between $1-\operatorname{TV}(p,q)$ and expected single-token
acceptance requires $p,q$ to be the verifier and actual proposal
distributions conditioned on the same prefix, with acceptance rule
$\min(1,p(v)/q(v))$.
The teacher-forced overlap $a_{i,d}$ used here does not generally equal
the overlap along such stochastic proposal paths or the empirical
conditional acceptance $A_d$ measured by greedy argmax agreement
(Equation~\ref{eq:app_empirical_conditional_acceptance} in
Appendix~\ref{app:conditional_acceptance}).
QSD is therefore used as a training surrogate for prefix acceptance.
We do not use the mean or product of overlaps as measured AL or as an
unbiased estimator of it.
We assess later-position acceptance recovery and overall performance
through actual decoding.

\subsection{LK Objectives as Comparison Baselines}
\label{app:lk_objectives}

We use LK Losses \citep{samarin2026lklosses} as objective baselines.
Matched comparisons with QSD use LK$_{\mathrm{an}}$, which is normalized
per anchor as in QSD (Appendix~\ref{app:comparison_objectives}).
Pooled LK, which lacks per-anchor normalization
(Equation~\ref{eq:app_masked_depth_loss}), is included as a reference row
in the matched comparison and is used by the DFlash and DSpark LK arms
of the calibration-order ablation.
At a single position, LK-$\alpha$ and the KL/TV family are
\begin{equation}
\begin{aligned}
\mathcal{L}_{\alpha}
&=-\log(a_d+\epsilon),\\
\mathcal{L}_{\lambda}
&=\lambda\,\operatorname{KL}(p_d\|q_d)
+(1-\lambda)\operatorname{TV}(p_d,q_d)
\end{aligned}
\label{eq:lk_losses}
\end{equation}
The LK-$\alpha$ comparison uses
\begin{equation}
\mathcal L_{\alpha}^{(i,d)}
=-\log(a_{i,d}+\epsilon),\qquad \epsilon=10^{-6}
\label{eq:app_lk_alpha}
\end{equation}
For fixed $p$, the gradient is
\begin{equation}
\nabla_\theta\mathcal L_{\alpha}
=\frac{1}{a+\epsilon}
\nabla_\theta\operatorname{TV}(p,q_\theta)
\label{eq:app_lk_alpha_gradient}
\end{equation}
Thus, LK-$\alpha$ follows the TV gradient direction while increasing the
weight of gradients at positions with smaller overlap.
At points where $q(v)\neq p(v)$, let
$\mathcal U=\{v:q(v)<p(v)\}$ and
$s_{\mathcal U}=\sum_{v\in\mathcal U}q(v)$. Then
\begin{equation}
\frac{\partial\mathcal L_{\alpha}}{\partial l_D(v)}
=-\frac{q(v)}{a+\epsilon}
\left(\mathbf{1}[v\in\mathcal U]-s_{\mathcal U}\right)
\label{eq:app_lk_logit_gradient}
\end{equation}
At $q(v)=p(v)$, we use the subgradient selected by automatic
differentiation.

\subsection{Pooled and Anchor-Normalized Comparison Objectives}
\label{app:comparison_objectives}

The DFlash and DSpark LK arms of the calibration-order ablation use the
pooled normalization
\begin{equation}
\mathcal L_{\mathrm{LK}}
=\frac{\displaystyle
\sum_i\sum_{d=1}^{K}m_{i,d}\gamma^{d-1}\mathcal L^{(i,d)}}
{\displaystyle\sum_i\sum_{d=1}^{K}m_{i,d}\gamma^{d-1}}
\label{eq:app_masked_depth_loss}
\end{equation}
with $\gamma=0.8$, where $\mathcal L^{(i,d)}$ is the LK-$\alpha$ loss
in Equation~\ref{eq:app_lk_alpha}.
Each anchor's total weight is proportional to the sum of its valid depth
weights.
QSD instead normalizes by $K_i$ within each anchor, so comparisons with
pooled LK differ in both prefix coupling and anchor normalization.

To control for anchor weighting, all matched comparison objectives give
valid anchors equal weight, as QSD does.
For a generic per-position loss $\ell_{i,d}$, the anchor-normalized objective is
\begin{equation}
\mathcal L_{\mathrm{an}}[\ell;\gamma]
=\frac1N\sum_{i\in\mathcal I_+}
\frac{\sum_{d=1}^{K_i}\gamma^{d-1}\ell_{i,d}}{\sum_{d=1}^{K_i}\gamma^{d-1}}
\label{eq:app_anchor_normalized_objective}
\end{equation}
This computes a weighted mean over each anchor's valid positions and then
an equally weighted mean over valid anchors.
The set $\mathcal I_+$ and count $N$ are defined as in
Equation~\ref{eq:qsd_loss}.
LK$_{\mathrm{an}}$ uses $\ell_{i,d}=-\log(a_{i,d}+\epsilon)$ with
$\gamma=0.8$ or $\gamma=1$.
The remaining objectives use $\gamma=1$:
TV$_{\mathrm{an}}$ uses $\ell_{i,d}=1-a_{i,d}$,
KL$_{\mathrm{an}}$ uses $\ell_{i,d}=\operatorname{KL}(p_{i,d}\|q_{i,d})$
over the full vocabulary, and CE$_{\mathrm{an}}$ uses
$\ell_{i,d}=-\log q_{i,d}(y_{i,d})$ for the W4A4 target's greedy token
$y_{i,d}$.
DTV$_{\mathrm{an}}$ and DKL$_{\mathrm{an}}$ replace the teacher $p$ with
$\operatorname{sg}(q^{16})$, the 16-bit distribution of the same draft
with quantizers and feature-projection clipping disabled.

Up to an additive constant, TV$_{\mathrm{an}}$ is obtained by replacing
QSD's prefix products with individual overlaps.
The QSD--TV$_{\mathrm{an}}$ comparison therefore targets prefix coupling,
whereas TV$_{\mathrm{an}}$ versus LK$_{\mathrm{an}}$ ($\gamma=1$)
compares linear and logarithmic overlap losses.
The EAGLE-3 LK comparison is normalized per anchor and is identical to
LK$_{\mathrm{an}}$ ($\gamma=0.8$).
All anchor-normalized comparisons use the same initial rotation, range,
rows, anchors, 400 updates, and final step-400 checkpoint as QSD.
QSD itself does not use $\gamma$.

\subsection{Cayley Parameterization and Quantization Gradients}
\label{app:cayley}

For each trainable rotation $R_r$, we introduce an unconstrained matrix
$B_r$ and parameterize
\begin{equation}
\begin{aligned}
L_r&=\operatorname{tril}(B_r,-1),&
A_r&=L_r-L_r^\top,\\
D_r&=\left(I-\frac12A_r\right)^{-1}
     \left(I+\frac12A_r\right),&
R_r&=R_{r,0}D_r
\end{aligned}
\label{eq:app_cayley}
\end{equation}
Since $A_r^\top=-A_r$, we have $D_r^\top D_r=I$; $R_r$ is therefore
orthogonal whenever $R_{r,0}$ is orthogonal.
Setting $B_r=0$ gives $D_r=I$, so the step-0 rotation matches the
initial Aligned PTQ rotation.
The Cayley map can be implemented with a linear solve rather than an
explicit inverse.
With $P_r=I-A_r/2$, its differential is
\begin{equation}
\mathrm{d}D_r
=\frac12P_r^{-1}(\mathrm{d}A_r)(D_r+I)
=P_r^{-1}(\mathrm{d}A_r)P_r^{-1}
\label{eq:app_cayley_differential}
\end{equation}
Gradients propagate through $R_r,D_r,A_r$ to $B_r$.
Adam \citep{kingma2015adam} updates the generators, while the Cayley map
maintains orthogonality in each forward pass.

We use the straight-through estimator (STE) for forward passes involving
low-bit rounding.
For a quantize--dequantize operator $Q$, the STE
\begin{equation}
Q_{\mathrm{STE}}(X)
=X+\operatorname{sg}\!\left[Q(X)-X\right]
\label{eq:app_quantization_ste}
\end{equation}
uses quantized values in the forward pass and the identity gradient in the
backward pass.
W4 scales are computed from the current rotated weights using the run's
quantization rules, but scale/zero-point search and integer rounding are
not differentiated.

\subsection{Range-First Optimization Procedure}
\label{app:rotation_procedure}

Algorithm~\ref{alg:app_rotation_learning} performs tensor-level
MSE-based range search followed by QSD rotation optimization.

\begin{algorithm}[!htbp]
\caption{Range-first FLASHLight with QSD rotation optimization}
\label{alg:app_rotation_learning}
\small
\begin{algorithmic}[1]
\Require Frozen $\Theta_T,\Theta_D,R_T$; initial draft rotations $\mathcal R_{D,0}$
\Require Range-calibration data $\mathcal D_{\mathrm{cal}}$ and rotation-training data $\mathcal D_{\mathrm{rot}}$, disjoint from test data;
valid horizon $K$, update budget $T_{\mathrm{upd}}$, learning rate $\eta$
\Require Deployment quantizer $Q_{\mathrm{dep}}$
\Ensure Packed draft $\widehat\Theta_D$ and range $S^\star,c^\star$
\State $\mathcal B\gets0$
\State $S^\star\gets\Call{SearchScalingMSE}{\mathcal R_{D,0},c=1,\mathcal D_{\mathrm{cal}}}$
\State $c^\star\gets\Call{SearchClippingMSE}{\mathcal R_{D,0},S^\star,\mathcal D_{\mathrm{cal}}}$
\State Freeze $S^\star,c^\star$ throughout rotation learning
\For{$t=1,\ldots,T_{\mathrm{upd}}$}
  \State $\mathcal R_D\gets\Call{CayleyRotations}{\mathcal B,\mathcal R_{D,0}}$
  \State $(\mathcal X,m)\gets\Call{SamplePrefixes}{\mathcal D_{\mathrm{rot}},K;\mathcal R_D,S^\star,c^\star}$ \Comment{EAGLE-3: self-rollout}
  \State $(p,\mathcal H)\gets\operatorname{sg}(F_T(\mathcal X;\Theta_T,R_T))$
  \State $W_{\mathrm{eff}}\gets\Call{Fuse}{\Theta_D,R_T,S^\star,\mathcal R_D}$
  \State $q\gets F_D^{\mathrm{STE}}(\mathcal X,\mathcal H;W_{\mathrm{eff}},S^\star,c^\star)$
  \State $\mathcal L\gets\Call{QSDLoss}{p,q,m}$ \Comment{Eq.~\ref{eq:qsd_loss}}
  \State $\mathcal B\gets\Call{AdamUpdate}{\mathcal B,\nabla_{\mathcal B}\mathcal L,\eta}$
\EndFor
\State $\mathcal R_D^\star\gets\Call{CayleyRotations}{\mathcal B,\mathcal R_{D,0}}$; freeze $\mathcal R_D^\star$ \Comment{final step-$T_{\mathrm{upd}}$ checkpoint}
\State $\widehat\Theta_D\gets\Call{FuseAndQuantize}{\Theta_D,R_T,\mathcal R_D^\star,S^\star,c^\star,Q_{\mathrm{dep}}}$
\State \Return $(\widehat\Theta_D,S^\star,c^\star)$
\end{algorithmic}
\end{algorithm}

The function $\mathsf{SamplePrefixes}$ returns architecture-specific token
prefixes $\mathcal X$ and valid mask $m$.
DFlash and DSpark use teacher forcing on W4A4-target greedy continuations,
so their prefixes do not depend on the rotations.
EAGLE-3 instead uses greedy chains generated by the quantized draft under
the current $\mathcal R_D$ and $S^\star,c^\star$; its prefixes therefore
depend on the rotations and are regenerated at each update.
Discrete proposal selection is not differentiated.

$F_T$ returns quantized target distributions and features for the given
prefixes.
$\mathsf{CayleyRotations}$ and $F_D^{\mathrm{STE}}$ use
Equations~\ref{eq:app_cayley} and \ref{eq:app_quantization_ste},
respectively.
$\mathsf{Fuse}$ incorporates the rotations into the weights through
differentiable operations.
$F_D^{\mathrm{STE}}$ includes the draft context/K/V path with the
calibrated range, and draft tensors that depend on the current rotations
are recomputed in that forward pass.

Both range searches use tensor-level reconstruction error at the initial
rotation $\mathcal R_{D,0}$, selecting source scales before evaluating
clipping candidates.
DFlash and DSpark use coordinate descent (2 passes) on the $2^{\nu/4}$
lattice, starting from $S=I$.
DFlash additionally re-evaluates 160 fixed candidates, including the
coordinate-descent result, on a separate set of 178 prompts; the same
$S^\star$ has the lowest objective among these candidates.
EAGLE-3 selects $\alpha$ by minimizing RMS-normalized feature-projection
output NMSE with Adam.
Effective weights are re-quantized for every candidate and rotation update,
but $S^\star,c^\star$ are not recalibrated after rotation optimization.
For the four-dataset controls in Table~\ref{tab:opt_config}, we evaluate
the final checkpoint after update $T_{\mathrm{upd}}=400$.

\FloatBarrier
\section{System Implementation and Runtime Analysis}
\label{app:runtime}

This section describes draft cost, acceptance, native INT4 execution,
roofline accounting, and optimized deployment throughput. Expanded
six-dataset measurements appear in Appendix~\ref{app:complete_throughput},
and the fixed-checkpoint split-K A/B follows the controlled protocol in
Appendix~\ref{app:runtime_protocol}. The earlier DFlash peak-memory
comparison is retained in Table~\ref{tab:dflash_marlin_memory}.

\subsection{Draft Cost, Acceptance, and Acceleration Limits}
\label{app:amdahl_analysis}

\noindent\textbf{Measured phase shares and throughput opportunity.}
The core latencies in Figure~\ref{fig:draft_latency_breakdown} are measured
on an RTX 4090 with the Llama-3.1-8B-Instruct target in 16-bit, W8A8
SmoothQuant \citep{xiao2023smoothquant}, or W4A4 SpinQuant, while keeping
the draft in 16-bit.
Each phase share is computed relative to the sum of the drafting and
verification latencies.
Figure~\ref{fig:ideal_ptq_throughput} reports decode-phase throughput at
batch size 1, aggregated over repeated measurements on 352 requests:
both turns of the 80 MT-Bench questions and 64 prompts each from GSM8K,
ShareGPT, and HumanEval, with at most 128 generated tokens per request.
DFlash and EAGLE-3 use Llama-3.1-8B-Instruct as the target, whereas DSpark
uses Qwen3-4B.
This workload and aggregation differ from the six-dataset
TPS evaluation in Table~\ref{tab:tps_main_summary}.
Ideal PTQ (T-4, D-4) is an estimate that combines the Aligned PTQ execution
cost with the 16-bit draft's AL from the same measurement setting.
It represents retaining the 16-bit draft's AL at W4A4 draft execution
cost under the same W4A4 target.

\noindent\textbf{Latency model.}
We derive upper bounds on further acceleration from the W4A4-target,
16-bit-draft configuration in
Figure~\ref{fig:draft_latency_breakdown}.
The workload and speculative configuration are fixed, and draft generation
and target verification are assumed to execute sequentially.
Let \(T_D\) and \(T_V\) denote their respective mean latencies per cycle.
The core latency and the draft's share of it are
\begin{equation}
T_{\mathrm{core}}=T_D+T_V,
\qquad
\rho_D=\frac{T_D}{T_D+T_V}
\label{eq:app_amdahl_latency}
\end{equation}

The measured \((T_D,T_V)\) are \((5.92,7.58)\,\mathrm{ms}\) for EAGLE-3
and \((3.85,6.46)\,\mathrm{ms}\) for DFlash, giving \(\rho_D\) of
approximately \(43.9\%\) and \(37.3\%\), respectively.
These workload-specific phase shares also reflect differences in
verification budget (60 and 10) and drafting strategy (sequential
autoregressive versus parallel diffusion).
We first derive bounds with AL held fixed.

\noindent\textbf{Target-only acceleration.}
If only target verification is accelerated by a factor of \(s_T\geq1\),
with draft cost and AL fixed, the core-latency speedup is
\begin{equation}
\begin{aligned}
S_T(s_T)
&=\frac{T_D+T_V}{T_D+T_V/s_T}
=\frac{1}{\rho_D+(1-\rho_D)/s_T},\\
S_T^{\max}
&=\lim_{s_T\to\infty}S_T(s_T)
=\frac{1}{\rho_D}.
\end{aligned}
\label{eq:app_amdahl_target}
\end{equation}

The remaining draft cost determines the target-only acceleration limit.

\noindent\textbf{Draft optimization opportunity.}
Keeping the same W4A4 target and accelerating draft generation by a factor
of \(s_D\geq1\) gives
\begin{equation}
\begin{aligned}
S_D(s_D)
&=\frac{T_D+T_V}{T_D/s_D+T_V}
=\frac{1}{\rho_D/s_D+(1-\rho_D)},\\
S_D^{\max}
&=\lim_{s_D\to\infty}S_D(s_D)
=\frac{1}{1-\rho_D}.
\end{aligned}
\label{eq:app_amdahl_draft}
\end{equation}

Here, \(s_D\) is the speedup of the entire draft-generation phase.
Table~\ref{tab:app_amdahl_ceiling} reports both limits and an illustrative
case with \(s_D=2\).

\begin{table}[!htbp]
\centering
\small
\caption{Theoretical headroom for further acceleration from the current
W4A4-target, 16-bit-draft configuration, with AL fixed and only drafting
and verification latency included.
\(S_D(2)\) assumes a twofold acceleration of draft generation; it is not
a measured quantization speedup.}
\label{tab:app_amdahl_ceiling}
\begin{tabular}{lrrrr}
\toprule
Architecture & \(\rho_D\) & \(S_T^{\max}\) & \(S_D(2)\) & \(S_D^{\max}\)\\
\midrule
EAGLE-3 & \(43.9\%\) & \(2.28\times\) & \(1.28\times\) & \(1.78\times\)\\
DFlash  & \(37.3\%\) & \(2.68\times\) & \(1.23\times\) & \(1.60\times\)\\
\bottomrule
\end{tabular}
\end{table}

\noindent\textbf{Break-even condition.}
For the same target, let $r$ denote the 16-bit-draft configuration and $q$
the quantized-draft configuration.
Define $\rho=\mathrm{AL}_q/\mathrm{AL}_r$ and
$\tau=T_{\mathrm{cycle},q}/T_{\mathrm{cycle},r}$, and let TPS denote
output tokens per second.
Under the cycle-cost approximation,
\begin{equation}
\frac{\mathrm{TPS}_q}{\mathrm{TPS}_r}\approx\frac{\rho}{\tau},
\qquad \mathrm{TPS}_q>\mathrm{TPS}_r\ \Longleftrightarrow\ \rho>\tau
\label{eq:w4a4_break_even}
\end{equation}
Draft quantization therefore accelerates decoding only when the relative
reduction in cycle cost exceeds the relative reduction in output tokens
per cycle.
This relation applies at batch size 1 when each configuration's cycle time
and AL are aggregated from the same run over the same set of cycles.

\noindent\textbf{Acceptance and remaining overhead.}
Let \(r_{\mathrm{AL}}=\mathrm{AL}_{q}/\mathrm{AL}_{16}\) denote the
quantized-draft AL relative to the 16-bit draft, equal to \(\rho\) in
Equation~\ref{eq:w4a4_break_even}.
Let \(T_O\geq0\) be the remaining cycle latency, neither included in nor
overlapping with drafting and verification, and let
\(f_D=T_D/(T_D+T_V+T_O)\) denote the draft's share of the full cycle.
Assuming verification latency and \(T_O\) remain unchanged, the
throughput ratio in terms of output tokens per cycle (AL) is
\begin{equation}
\begin{aligned}
S_{\mathrm{decode}}
&=
\frac{\mathrm{AL}_{q}/(T_D/s_D+T_V+T_O)}
     {\mathrm{AL}_{16}/(T_D+T_V+T_O)}\\
&=
\frac{r_{\mathrm{AL}}}{f_D/s_D+(1-f_D)}.
\end{aligned}
\label{eq:app_amdahl_acceptance}
\end{equation}

The break-even condition is therefore
\begin{equation}
r_{\mathrm{AL}}>
\frac{f_D}{s_D}+(1-f_D)
\label{eq:app_amdahl_break_even}
\end{equation}

If \(T_O>0\), then \(f_D<\rho_D\), reducing the acceleration headroom
relative to the core-latency-only model.
AL and cycle latency must be aggregated from the same runtime workload.
If changes in proposal count, sequence length, or scheduling alter
\(T_V\) and \(T_O\), the comparison must use the actual cycle latency
rather than assume fixed costs.

\noindent\textbf{Hardware opportunity depends on phase and batch.}
Phase-level arithmetic intensity is the ratio of total operations to total
logical bytes.
The corresponding roofline is an upper-bound analysis that depends on
GEMM shape and batch size, not a measurement incorporating actual memory
traffic, kernel launches, attention, or normalization costs.
For native INT4 GEMMs, the analysis uses the corresponding backend's
INT4 Tensor Core compute roof.

\subsection{Native INT4 Custom Backend}
\label{app:native_int4_backend}

DFlash, EAGLE-3, and DSpark use a native INT4 custom backend for W4A4
execution.
This subsection describes how asymmetric A4 operations are executed with
signed-INT4 GEMMs and how operands are packed.
The numerical parity, kernel-tuning, and SASS results reported here come
from backend audits for DFlash and EAGLE-3.
DSpark execution settings are listed in Table~\ref{tab:model_setup}, and
the runtime measurement protocol for all three architectures is provided
in Appendix~\ref{app:runtime_protocol}.

DFlash and EAGLE-3 use asymmetric unsigned A4 activation quantization
with per-token scales and integer zero points, whereas the deployed
Tensor Core GEMM accepts signed s4 operands.
Rather than replace the quantizer with a symmetric one, the backend uses
integer recentering and zero-point correction to compute the same
quantized linear operation.
DSpark uses symmetric per-token A4, stored as unsigned 4-bit codes with
zero point 8, and therefore uses the same kernel path.
With zero point 8, the correction term in
Equation~\ref{eq:native_int4_recentering} vanishes.
The underlying integer dot-product identity is
\begin{equation}
\sum_k(q_k-z)w_k
=\sum_k(q_k-8)w_k+(8-z)\sum_k w_k.
\label{eq:native_int4_recentering}
\end{equation}

Here, $q_k$ is an unsigned activation code, $z$ the zero point, and $w_k$
a signed weight code.
Multi-row GEMMs use CUTLASS-based native $\mathrm{s4}\times\mathrm{s4}$
MMA with INT32 accumulation, while the single-row path retains specialized
GEMV/\texttt{dp4a} dispatch.

\noindent\textbf{Exact unsigned-to-signed recentering.}
Let $q_{ik}\in\{0,\ldots,15\}$ denote the codes in activation row $i$,
with zero point $z_i$ and scale $s_{a,i}$.
Let $w_{jk}$ denote output-major weight codes, $s_{w,j},b_j$ the scale
and bias for output channel $j$, and $K_{\mathrm{in}}$ the input
dimension.
The original asymmetric integer dot product is
\begin{equation}
a_{ij}=\sum_{k=1}^{K_{\mathrm{in}}}(q_{ik}-z_i)w_{jk}
\label{eq:native_asymmetric_dot}
\end{equation}

Using signed codes $q^s_{ik}=q_{ik}-8\in\{-8,\ldots,7\}$ gives
\begin{equation}
\begin{aligned}
t_{ij}&=\sum_{k=1}^{K_{\mathrm{in}}}q^s_{ik}w_{jk},
&r_j&=\sum_{k=1}^{K_{\mathrm{in}}}w_{jk},\\
a_{ij}&=t_{ij}+(8-z_i)r_j.
\end{aligned}
\label{eq:native_rowsum_correction}
\end{equation}

This identity is exact in the integer domain.
Native s4 MMA computes $t_{ij}$, while $r_j$ is precomputed and stored
as row-sum metadata associated with the packed weights.
Including scales and bias, the multi-row output is
\begin{equation}
y_{ij}
=\Bigl(\bigl[t_{ij}+(8-z_i)r_j\bigr]s_{w,j}\Bigr)s_{a,i}+b_j.
\label{eq:native_scaled_output}
\end{equation}

Thus, the unsigned A4 zero point is accounted for exactly rather than
removed or approximated.
Within the verified input-dimension range, neither integer accumulation
nor correction overflows, and the relevant integer terms converted to
FP32 in the epilogue are exactly representable.
The floating-point scale order is preserved separately to maintain parity.

\noindent\textbf{Packing and fused conversion.}
The existing INT4 weight packing is compatible with the packed operand
layout of the CUTLASS/NVIDIA \texttt{m16n8k64.s4} MMA fragment used here.
Each \texttt{uint32} stores 8 consecutive nibbles along the $k$ dimension,
with lower-order nibbles corresponding to smaller $k$.
The backend therefore requires no separate weight repacking.

Flipping the sign bit of a 4-bit pattern and interpreting the result as a
two's-complement signed value gives
\begin{equation}
\operatorname{s4}\!\left(q\mathbin{\mathrm{XOR}}8\right)=q-8.
\label{eq:native_sign_flip}
\end{equation}

The XOR result is a bit pattern; $\operatorname{s4}$ specifies its signed
4-bit interpretation.
For a byte containing two nibbles, the operation is XOR with \texttt{0x88}.
We fuse this conversion into the signed output path of the
RMSNorm/quantization kernel, producing signed activations without an
additional conversion kernel or launch.
Activation-side scaling and clipping are also applied on the fly in the
same quantization kernel, without separate scaling/clipping launches or
intermediate activation materialization.
Buffer pools are separated by signedness to prevent aliasing between
unsigned and signed execution paths.

\noindent\textbf{Bit-exact scale order.}
The reference kernel applies the two FP32 scales in different orders for
GEMM and GEMV.
Letting $a$ denote the accumulator after integer correction,
\begin{equation}
\begin{aligned}
y_{\mathrm{GEMM}}&=((a\,s_w)\,s_a)+b,\\
y_{\mathrm{GEMV}}&=((a\,s_a)\,s_w)+b.
\end{aligned}
\label{eq:native_scale_order}
\end{equation}

These orders are equivalent in real arithmetic but can differ after FP32
rounding.
Let $M$ denote the number of activation rows.
Using only the GEMM order in the initial CUTLASS epilogue produced a
1-ULP BF16 difference from the $M=1$ reference, leading to mismatches in
6 of 27 speculative-decoding output comparisons.
The final implementation selects the reference scale-multiplication order
according to $M$ and the execution path, restoring bit-exactness in those
parity checks.
These checks concern replacement kernels for the same quantized
computation, not output identity between 16-bit and quantized drafts.

\noindent\textbf{Kernel tuning.}
Kernel selection depends on GEMM shape and batch size. Candidates must
pass the output-equivalence checks before performance selection.
The deployment results in Section~\ref{sec:end_to_end_latency} use
the split-K-optimized native INT4 backend. The controlled DSpark
end-to-end comparison appears in Appendix~\ref{app:splitk_update}.

\noindent\textbf{Native INT4 scope.}
The multi-row GEMM path uses native signed-INT4 MMA
(\texttt{IMMA.16864.S4.S4.SAT}). Specialized single-row GEMV,
16-bit operators, attention, and other pipeline components need not
execute on INT4 Tensor Cores.

\subsection{Additional Split-K Optimization}
\label{app:splitk_update}
We measure the effect of split-K optimization on the native INT4 backend.
A separate DSpark A/B on the original four-dataset workload keeps the
checkpoint fixed and passes output-equivalence checks. The values below
describe this implementation comparison, rather than the expanded six-dataset
sampling experiments.
Each arm is measured in five timing blocks.
This fixed-checkpoint kernel A/B is separate from the six-dataset
end-to-end performance results in Appendix~\ref{app:complete_throughput}.
\begin{table}[!htbp]
\centering\small
\setlength{\tabcolsep}{6pt}
\caption{Controlled DSpark throughput before and after the additional
optimization (tokens/s). Marlin receives the common target-side change.}
\label{tab:splitk_control}
\begin{tabular}{lrrrr}
\toprule
& \multicolumn{2}{c}{B1} & \multicolumn{2}{c}{B16}\\
\cmidrule(lr){2-3}\cmidrule(lr){4-5}
Configuration & Before & After & Before & After\\
\midrule
W4A16 GPTQ Marlin & 710.0 & 772.8 & 4439.0 & 4770.0\\
FLASHLight-QSD & 697.0 & 781.8 & 4735.0 & 5341.0\\
\bottomrule
\end{tabular}
\end{table}

\subsection{Roofline Accounting}
\label{app:roofline_interpretation}

Let $\mathcal G_\phi$ denote the GEMMs in phase $\phi$.
For each GEMM, let $F_g$ be its operation count and $B_g$ its logical
bytes, calculated from tensor sizes and precision.
The phase-level arithmetic intensity and theoretical roofline are
\begin{equation}
I_\phi=
\frac{\sum_{g\in\mathcal G_\phi}F_g}
{\sum_{g\in\mathcal G_\phi}B_g}.
\label{eq:phase_intensity}
\end{equation}
\begin{equation}
P_\phi^{\mathrm{roof}}=
\min\!\left(
P_{\mathrm{peak}},
\,\mathrm{BW}_{\mathrm{peak}}I_\phi
\right).
\label{eq:phase_roofline}
\end{equation}
The roofline estimates an upper bound as the smaller of the compute peak
at the relevant precision and the throughput permitted by peak memory
bandwidth at the modeled arithmetic intensity.
The logical bytes $B_g$ in Equation~\ref{eq:phase_intensity} are computed
from each GEMM's operand and output sizes.
This accounting does not measure cache reuse, device-memory transactions,
or inter-kernel traffic, and excludes attention, quantization, launch,
and synchronization costs.

Figure~\ref{fig:hardware_roofline} uses DFlash / Llama-3.1-8B-Instruct
on an RTX 4090 at batch size 16, prompt length 512, and verification
budget 10.
Native INT4 GEMMs and 16-bit operations use their respective compute roofs.
In this modeled configuration, W4A16 drafting and verification are limited
by the FP16/BF16 compute ceiling, indicating an opportunity to exploit
low-bit arithmetic in addition to reducing weight traffic.
This logical-byte roofline does not represent measured traffic or latency;
actual speedup also depends on GEMM shape, batch size, backend, and
non-GEMM costs.

\subsection{Batch Scaling and Runtime Interpretation}
\label{app:batch_runtime}

\noindent\textbf{Cycle cost and accepted output.}
Let $n_j$ denote the number of tokens actually emitted in cycle $j$ of a
sequence.
The mean time per output token over the same evaluation interval is
\begin{equation}
T_{\rm token}
=\frac{\sum_j\left(T_{{\rm draft},j}+T_{{\rm verification},j}
                         +T_{{\rm other},j}\right)}{\sum_j n_j}
=\frac{\overline T_{\rm cycle}}{\mathrm{AL}},
\qquad
\mathrm{AL}=\frac{\sum_j n_j}{C}.
\label{eq:app_cycle_cost_acceptance}
\end{equation}
Here, $C$ is the number of cycles in that interval; this is the aggregated
form of Equation~\ref{eq:motivation_token_latency}.
In batched execution, emitted tokens and wall time are aggregated over
all active sequences.
Per-sequence AL therefore cannot be substituted directly into a formula
using batch wall time.

\noindent\textbf{Optimized backend results.}
The six-dataset DFlash and DSpark results in
Appendix~\ref{app:complete_throughput} use the optimized native INT4
backend. The updated EAGLE-3 results in
Table~\ref{tab:eagle3_throughput} extend this coverage to a tree-based
drafter: FLASHLight exceeds W4A16 GPTQ (Marlin) by 2.6--7.8\% over
batch sizes 1--16 under the same SpinQuant W4A4 verifier. These
measurements replace the EAGLE-3 throughput comparison from the earlier
backend, without changing its greedy acceptance evaluation
(Table~\ref{tab:eagle3_al}).

\subsection{Peak Memory in the Original DFlash Deployment Study}
\label{app:latency_memory}

Table~\ref{tab:dflash_marlin_memory} retains the DFlash peak allocated
memory results from the original four-dataset study. FLASHLight W4A4
and W4A16 GPTQ differ by only 0.03--0.04 GiB across batch sizes
1--16 (0.15--0.26\% of W4A16 peak memory). These earlier memory
measurements are provided for deployment context and should not be
interpreted as memory measurements from the revised six-dataset TPS
experiment.

\begin{table}[!htbp]
\centering
\small
\caption{DFlash peak allocated memory (GiB) for W4A16 and W4A4
drafting in the original four-dataset deployment study. This is a
historical memory comparison, not a new optimized-backend TPS measurement.}
\label{tab:dflash_marlin_memory}
\begin{tabular*}{\linewidth}{@{\extracolsep{\fill}}lrrrrr@{}}
\toprule
Draft & B1 & B2 & B4 & B8 & B16\\
\midrule
W4A16 GPTQ & 15.22 & 15.52 & 16.12 & 17.34 & 19.76\\
W4A4 FLASHLight & 15.18 & 15.48 & 16.09 & 17.31 & 19.73\\
\bottomrule
\end{tabular*}
\end{table}

\subsection{Quantization Granularity and Mixed-Precision Alternatives}
\label{app:quantization_alternatives}

\noindent\textbf{Group-wise scales.}
Independent source or group scales can mitigate shared-range errors, but
change scale handling along the GEMM reduction dimension. Omitting zero
points and bias, per-token activation and per-output-channel weight
scales can be applied after integer accumulation, whereas independent
group scales generally remain inside the group reduction:
\begin{equation*}
\begin{aligned}
\widehat y_{t,o}^{\mathrm{token}}
&=s_t^A s_o^W\sum_j q^A_{t,j}q^W_{j,o},\\
\widehat y_{t,o}^{\mathrm{group}}
&=\sum_g s^A_{t,g}s^W_{g,o}
  \sum_{j\in\mathcal G_g}q^A_{t,j}q^W_{j,o}.
\end{aligned}
\end{equation*}
Here, $t,o,j$ index tokens, output channels, and input channels, and
$\mathcal G_g$ is a group of input channels.
QServe identifies CUDA-core partial-sum dequantization in the GEMM main
loop as a bottleneck in the group-wise W4A4 implementations it
analyzes~\citep{lin2025qserve}.
This does not preclude efficient group-wise kernels or imply a universal
slowdown.

\noindent\textbf{Fine-grained mixed precision.}
Assigning different precisions within a projection likewise entails
precision-aware execution. MixLLM uses two-step dequantization and
software pipelining~\citep{zheng2026mixllm}, while COMET develops
mixed-precision layouts, W4Ax kernels, and SM
scheduling~\citep{liu2025comet}.
These systems demonstrate that efficient mixed precision is possible
through algorithm--system co-design.

\noindent\textbf{FLASHLight's design scope.}
Our source scales are fixed across tokens, with reciprocal scaling folded
into the weights, rather than independent runtime quantization scales
for each source. Equation~\ref{eq:flashlight_interface} therefore retains
per-token A4 and per-output-channel W4 without group-dependent
partial-sum scaling or mixed-precision partitioning of the projection.
The usual scale and zero-point corrections remain
(Appendix~\ref{app:native_int4_backend}).
Keeping the entire projection at INT8 or 16-bit is a distinct
operator-level alternative; it does not inherently require fine-grained
mixed-precision kernels. Our contribution is acceptance recovery within
the specified W4A4 execution structure, not universal performance
superiority over other granularities or precisions.

\FloatBarrier
\section{Results for Tree-Based Drafting: EAGLE-3}
\label{app:eagle3_results}

The main text focuses on DFlash and DSpark, which use fixed-horizon block
proposals. Here, we evaluate FLASHLight on EAGLE-3~\citep{li2025eagle3},
a tree-based autoregressive drafting architecture.
We retain the range-first procedure but use architecture-specific range
calibration and QSD rollouts, as described below.
The target is the same Llama-3.1-8B-Instruct checkpoint used for DFlash,
quantized with the same W4A4 SpinQuant settings.
Verification uses a tree depth of 5, top-$k$ of 10, and a verification
budget of 60.
Draft activations use asymmetric per-token A4 quantization with a zero point.

At the initial Hadamard basis, we calibrate the source scales $\alpha$
with Adam by minimizing RMS-normalized feature-projection output NMSE.
We select a shared clipping ratio for the 8 A4 sites---the feature
projection, Q/K/V, O, and gate/up/down---by minimizing final hidden-state NMSE
relative to the 16-bit draft
($c^\star=0.70$; Appendices~\ref{app:scaling} and \ref{app:clipping}).

For rotation optimization, QSD is computed along a 6-node greedy chain
generated by the quantized draft under the current rotation and fixed
$S^\star,c^\star$.
Overlap is computed over the 32k-token draft vocabulary without
renormalizing the verifier distribution
(Appendix~\ref{app:rotation_distributions}).
AL is evaluated using PyTorch fake-quant W4A4 (fp16).
Draft-path fusion is described in Appendix~\ref{app:eagle3_architecture};
checkpoints, data, and execution settings are listed in
Table~\ref{tab:model_setup}, and QSD optimization and range-calibration
settings in Table~\ref{tab:opt_config}.

\begin{table}[!htbp]
\centering
\small
\setlength{\tabcolsep}{3.5pt}
\caption{Greedy ($T=0$) acceptance of EAGLE-3 / Llama-3.1-8B-Instruct.
Row definitions and aggregation follow Table~\ref{tab:al_ablation};
Range-only W4A4 uses the FLASHLight range without further rotation optimization.}
\label{tab:eagle3_al}
\resizebox{\linewidth}{!}{%
\begin{tabular}{lrrrrrr}
\toprule
Method & MT-Bench & GSM8K & ShareGPT & HumanEval & Avg.\ AL & Recovery (\%) \\
\midrule
16-bit target / 16-bit draft & 5.36 & 5.43 & 4.99 & 5.66 & 5.36 & -- \\
W4A4 target / 16-bit draft & 5.24 & 5.23 & 5.06 & 5.30 & 5.21 & 100.0 \\
Aligned PTQ & 4.35 & 4.35 & 4.28 & 4.39 & 4.34 & 83.4 \\
Range-only W4A4 & 4.83 & 4.83 & 4.75 & 5.04 & 4.86 & 93.4 \\
FLASHLight & 5.02 & 5.06 & 4.79 & 5.20 & \textbf{5.02} & \textbf{96.4} \\
\bottomrule
\end{tabular}%
}
\end{table}

\noindent\textbf{Acceptance.}
FLASHLight achieves an Avg.\ AL of 5.02, approximately 15.7\% higher
than Aligned PTQ (4.34), and reaches 96.41\% of the AL of the 16-bit
draft paired with the same W4A4 target (Table~\ref{tab:eagle3_al}).
Range-only closes 60\% of the AL gap between Aligned PTQ and the
16-bit draft reference, reaching 93.4\% recovery.
Optimizing rotations with these calibrated range parameters fixed further increases Avg.\ AL
by $+0.158$ (positive in all three training seeds), closing 45.8\%
of the gap remaining after range calibration
(Table~\ref{tab:component_ablation}).

\noindent\textbf{Objective and calibration order.}
The EAGLE-3 comparisons do not establish an advantage of QSD over LK
or a benefit from range-first ordering under QSD.
Under range-first, the Avg.\ AL difference between QSD and
anchor-normalized chain LK ($\gamma=0.8$) is $-0.004$.
For QSD, the range-first minus rotation-first difference is $-0.002$;
each contrast is positive in one of the three training seeds
(Tables~\ref{tab:rotation_order_objective} and
\ref{tab:rotation_order_contrasts}).
Differences among range-first LK, range-first QSD, and rotation-first
QSD are not resolved by these three-seed comparisons.
The ordering contrasts also include differences in the ranges reselected
for each seed (Appendix~\ref{sec:rotation_range_roles}).
QSD is computed along a greedy chain over a reduced draft vocabulary,
whereas AL is evaluated with tree verification.
We do not isolate the effects of these training--evaluation differences
on the objective comparison.

\begin{table}[!htbp]
\centering
\small
\setlength{\tabcolsep}{5pt}
\renewcommand{\arraystretch}{1.08}
\caption{Updated six-dataset end-to-end greedy throughput of EAGLE-3
on a single RTX 4090 (TPS@256, tokens/s), using the optimized native
INT4 backend with the SpinQuant W4A4 target. W4A16 GPTQ uses Marlin. Gains are
relative to W4A16 GPTQ under the same evaluation setting.}
\label{tab:eagle3_throughput}
\begin{tabular}{lrrrrr}
\toprule
Draft configuration & B1 & B2 & B4 & B8 & B16 \\
\midrule
16-bit draft & 382 & 687 & 1112 & 1476 & 1631 \\
W4A16 GPTQ (Marlin) & 499 & 856 & 1319 & 1584 & 1663 \\
\textbf{FLASHLight-QSD W4A4} & \textbf{512} & \textbf{897} & \textbf{1384} & \textbf{1693} & \textbf{1792} \\
Gain vs. W4A16 (\%) & +2.6 & +4.8 & +4.9 & +6.9 & +7.8 \\
\bottomrule
\end{tabular}
\end{table}

\noindent\textbf{Throughput with the optimized backend.}
The updated EAGLE-3 measurement replaces the earlier-backend
throughput table with the optimized native INT4 execution path, while
retaining the original SpinQuant W4A4 verifier.
FLASHLight-QSD reaches 512 tokens/s at $B=1$ and 1792 tokens/s at
$B=16$, outperforming W4A16 GPTQ (Marlin) at every measured batch size
by 2.6--7.8\% (Table~\ref{tab:eagle3_throughput}). This extends the
optimized-backend evaluation beyond DFlash and DSpark to the tree-based
EAGLE-3 drafter, without changing its previously reported greedy AL
comparison (Table~\ref{tab:eagle3_al}).

\FloatBarrier
\section{Draft Retraining as an Alternative}
\label{app:retraining}

Draft retraining absorbs basis mismatch by adapting the draft weights to
transformed target features.
Unlike a function-preserving reparameterization, it relearns draft
predictions rather than preserving the original computation.
However, the constraint imposed by a shared A4 grid remains.
Suppose that $m$ source features are concatenated as
\begin{equation}
\mathbf{H}
=
[\mathbf{H}_1\,|\,\cdots\,|\,\mathbf{H}_m]
\label{eq:app_retraining_concat}
\end{equation}

Under the asymmetric per-token A4 quantization used by DFlash and
EAGLE-3, all source blocks of a token share the same lower and upper
bounds, scale, and zero point.
For a token $t$ with overall range $[\ell_t,u_t]$, the 4-bit grid spacing is
\begin{equation}
\Delta_t
=
\frac{u_t-\ell_t}{2^4-1},
\qquad
\ell_t=\min_i\min \mathbf{H}_{i,t},
\qquad
u_t=\max_i\max \mathbf{H}_{i,t}
\label{eq:app_retraining_shared_range}
\end{equation}

Here, $\mathbf{H}_{i,t}$ denotes the transformed source block presented
to the quantizer, and the expression describes the min--max grid before
clipping.
DSpark's symmetric per-token A4 quantization similarly shares a single
$\Delta_t=\max_i\max|\mathbf{H}_{i,t}|/7$ across sources, without a
zero-point offset.
Retraining does not replace this shared grid with separate per-source
grids.
Adapting the draft to the transformed basis therefore does not guarantee
that the resolution loss of smaller-range sources is eliminated;
low-bit acceptance must still be evaluated for the retrained draft.

Table~\ref{tab:app_retraining_cost} compares optimization costs based on
RTX 4090 measurements.
FLASHLight times sum measured calibration and rotation-optimization costs,
whereas retraining totals are extrapolated from measured step times and
the corresponding training schedules.
Basis alignment in Aligned PTQ fuses given rotations into the weights
without additional iterative optimization, although initial PTQ
calibration and offline transformations still incur cost.
The costs of obtaining the initial draft basis $R_{D,0}$ and the target
rotation are shared with Aligned PTQ and excluded from the FLASHLight
times.
For the four-dataset optimization procedure in Table~\ref{tab:opt_config},
the reported FLASHLight time covers one range search at $R_{D,0}$ and
400-step QSD rotation optimization for one seed.

\begin{table}[!htbp]
\centering
\small
\setlength{\tabcolsep}{5.0pt}
\renewcommand{\arraystretch}{1.10}
\caption{
Optimization costs of draft retraining and the four-dataset FLASHLight
configuration in Table~\ref{tab:opt_config}, based on RTX 4090 measurements.
Retraining updates all draft weights on 8 GPUs; its total wall-clock time
is extrapolated from the measured step time and training-step count.
For EAGLE-3, the range spans the code's 800K-step learning-rate horizon
and the 2.66M steps corresponding to 40 epochs.
FLASHLight performs range calibration and 400-step QSD rotation
optimization for one seed on a single GPU.
Parenthesized times additionally include construction of rotation-training
teacher data for DFlash or the calibration corpus for EAGLE-3, excluding
validation-teacher data used to record learning curves.
Initial draft-basis and target-rotation construction are excluded from
both FLASHLight times as costs shared with Aligned PTQ.
Retraining parameter counts refer to the draft weights being optimized.
For FLASHLight, Optimized params counts the dense entries of the rotation
generators $B_r$; parentheses give the free parameters of the
skew-symmetric generators in Equation~\ref{eq:app_cayley}.
Time ratio is the retraining time divided by the corresponding FLASHLight
time; parenthesized ratios use the parenthesized FLASHLight time.
}
\label{tab:app_retraining_cost}
\resizebox{\linewidth}{!}{%
\begin{tabular}{llrrrr}
\toprule
Architecture & Method & GPUs & Optimized params & Time (h) & Time ratio \\
\midrule
\multirow{2}{*}{DFlash}
& Retraining & 8 & 1048.6M & 134.2 & $71\times$ ($37\times$) \\
& FLASHLight & 1 & 16.9M (8.4M) & 1.90 (3.66) & $1\times$ \\
\midrule
\multirow{2}{*}{EAGLE-3}
& Retraining & 8 & 424.7M & 316.7--1052.9 & $294$--$977\times$ ($264$--$879\times$) \\
& FLASHLight & 1 & 16.8M (8.4M) & 1.08 (1.20) & $1\times$ \\
\bottomrule
\end{tabular}%
}
\end{table}

For DFlash, range calibration includes capturing feature-projection inputs
for 178 prompts (401.3\,s), evaluating 160 scaling candidates
(376.7\,s), and evaluating 10 clipping candidates (44.6\,s).
The deployment choice $S^\star$ is one of these 160 candidates and comes
from a $2^{\nu/4}$ lattice search at the same basis on a separate
96-prompt pool.
We therefore also include feature-projection input capture for that pool
(3{,}228.0\,s) and the lattice search itself (530.6\,s).
For EAGLE-3, range calibration consists of $\alpha$ calibration
(204.6\,s) and shared-clipping selection (2.8\,min, from execution logs).

The per-seed QSD training times are
2{,}240.9/2{,}256.5/2{,}231.4\,s for DFlash and
3{,}461.8/3{,}550.0/3{,}512.0\,s for EAGLE-3.
These wall-clock times include periodic validation (5 times per run),
which is not used for checkpoint selection.
For DFlash, validation accounts for approximately half of the training
time (1{,}117.5\,s averaged over seeds).
Thus, within the stated accounting scope, the reported DFlash time
includes monitoring overhead that is not required for checkpoint
selection.
Under the same accounting convention, obtaining all three-seed results
requires one range search and three training runs, totaling 3.14\,h for
DFlash and 3.03\,h for EAGLE-3.

Parenthesized times additionally include offline teacher-data or
calibration-corpus construction.
For DFlash, constructing quantized-verifier teacher outputs for the
192 rotation-training rows takes 1.76 GPU-h.
Constructing outputs for the 88 validation rows used to record learning
curves takes a further 0.83 GPU-h, which is excluded from these totals.
EAGLE-3 instead executes the target during training without a teacher
cache; constructing its 112-row calibration corpus adds 0.12 GPU-h
(from execution logs).

The GPU counts and optimization objectives differ, so these wall-clock
ratios are not a comparison of the minimum cost required to reach the
same acceptance.

We did not measure retraining cost for DSpark.
Its four-dataset FLASHLight configuration in Table~\ref{tab:opt_config}
requires 94\,s for the $S,c$ search at
$R_{D,0}$ and 35.1/34.7/35.1 min of QSD training for the three seeds.
The three training runs total 1.75 GPU-h, with peak allocated memory of
16.39--16.44 GiB.
Offline data construction adds 1.41 GPU-h for the 192 rotation-training
teacher rows and 0.65 GPU-h for the rows used by the 96 range-search
prompts.
The 88 validation rows used to record learning curves require a further
0.62 GPU-h.

\end{document}